\documentclass[12pt,letterpaper]{article}
\usepackage[margin=1in]{geometry}
\usepackage[T1]{fontenc}
\usepackage{amsmath,amssymb,amsthm}
\usepackage{newtxtext,newtxmath}
\usepackage{bm}
\usepackage{algorithm}
\usepackage{algpseudocode}
\usepackage{placeins}
\usepackage{graphicx}
\usepackage{xcolor}
\usepackage{longtable}
\usepackage{booktabs}
\usepackage{array}
\usepackage{natbib}
\usepackage{xurl}
\usepackage[hidelinks,bookmarksnumbered]{hyperref}

\bibpunct[, ]{(}{)}{,}{a}{}{,}

\providecommand{\BIBand}{and}

\theoremstyle{plain}
\newtheorem{theorem}{Theorem}
\newtheorem{lemma}{Lemma}
\newtheorem{proposition}{Proposition}
\newtheorem{corollary}{Corollary}
\newtheorem{assumption}{Assumption}
\theoremstyle{definition}
\newtheorem{example}{Example}
\newtheorem{remark}{Remark}

\allowdisplaybreaks[1]
\newcommand{\PP}{\mathbb{P}}
\newcommand{\EE}{\mathbb{E}}
\newcommand{\ZZ}{\mathbb{Z}}
\newcommand{\ind}[1]{\mathbf{1}\{#1\}}
\providecommand{\argmax}{\operatorname*{arg\,max}}
\newcommand{\Reg}{\operatorname{Reg}}

\newcolumntype{L}[1]{>{\raggedright\arraybackslash}p{#1}}

\title{\bfseries Queueing-Aware Learning for\\Multi-Price Dynamic Pricing}
\author{
  Xinyun Chen\\[2pt]
  {\small School of Data Science, The Chinese University of Hong Kong, Shenzhen}\\
  {\small\href{mailto:chenxinyun@cuhk.edu.cn}{\nolinkurl{chenxinyun@cuhk.edu.cn}}}
\\[0.9em]
  Guiyu Hong\\[2pt]
  {\small College of Business, Shanghai University of Finance and Economics}\\
  {\small\href{mailto:hongguiyu@sufe.edu.cn}{\nolinkurl{hongguiyu@sufe.edu.cn}}}
\\[0.9em]
  Yunan Liu\\[2pt]
  {\small Supply Chain Optimization Technology, Amazon, New York}\\
  {\small\href{mailto:yunanliu@amazon.com}{\nolinkurl{yunanliu@amazon.com}}}
}
\date{}
\hypersetup{
  pdftitle={Queueing-Aware Learning for Multi-Price Dynamic Pricing},
  pdfauthor={Xinyun Chen, Guiyu Hong, Yunan Liu},
  pdfkeywords={Dynamic pricing, online learning, queues, regenerative cycles, birth--death processes}
}

\begin{document}
\raggedbottom
\maketitle

\begin{abstract}
Many data-driven control problems in stochastic systems involve large policy classes, state-dependent transition dynamics, and observations generated endogenously by past controls. We show how structural knowledge of the underlying model can convert these difficulties into statistical advantages. We study online learning of congestion-dependent pricing policies in a service system where customers respond nonparametrically to both price and delay. Rather than learning each pricing policy separately or estimating every arrival rate uniformly well, our approach learns the shared arrival rates from observations pooled across policies and directs estimation accuracy toward the states that matter for stationary performance. The key point is an alignment induced by the birth–death structure of the queueing model: the resulting error in the estimated objective and the expected visitation frequencies of each state are both tied to the same stationary probabilities. We instantiate this principle in QALIF, a queueing-structured online learning method based on cross-policy data pooling and properly designed upper confidence bounds. QALIF achieves \(O\left(\sqrt{LT}\log(LT)\right)\) regret over \(T\) regenerative cycles, together with an \(\Omega\left(\sqrt{LT}\right)\) minimax lower bound. More broadly, the sensitivity and concentration tools developed here illustrate how birth–death structure can guide the design and analysis of data-driven methods beyond the dynamic pricing setting.
\end{abstract}

\begin{quote}
\footnotesize\setlength{\parindent}{0pt}
\end{quote}

\section{Introduction}
\label{Sec:Introduction}

Dynamic pricing in service systems serves a dual purpose: generating revenue and regulating congestion. When a system is lightly loaded, lower prices can attract demand and improve capacity utilization; when congestion is high, higher prices can moderate arrivals and preserve service reliability. Examples include surge pricing in ride-hailing and busy-area fees in on-demand delivery \citep{UberSurge,UberEatsBusy}. Effective pricing, however, requires understanding how customers respond jointly to price and delay. Delay information is often communicated through estimated pickup, delivery, or waiting times \citep{UberETA,UberEatsFees,AmazonConnectWait}. Because both dimensions affect customers' decisions, a price reduction that attracts demand under short waits may have little effect under severe congestion. Moreover, customers differ in willingness to pay and delay sensitivity, and these preferences may be correlated. Empirical studies document nonlinear queue effects and substantial heterogeneity in customer responses \citep{LuEtAl2013,aksin2013structural}. These features make dynamic pricing challenging in service systems with congestion-dependent demand.

In practice, the design of available price points and the operational decision of when to deploy them are often handled separately. Price menus and pricing guardrails may be established by finance or pricing teams, while operations or marketplace teams determine which approved price to use in response to changing system conditions. Airline revenue management provides a canonical precedent: discrete fare classes are established in advance, while operational decisions determine when to close a fare class and move to a higher available price \citep{talluri2004theory}. Motivated by this separation, we distinguish the strategic design of price points from the operational execution of a dynamic pricing policy. Specifically, we take as given a fixed, ordered price menu
\[
    0<p_1<p_2<\cdots<p_L
\]
and study when each price should be deployed as congestion changes. Following the practical appeal and theoretical support for congestion-monotone pricing \citep{KimRandhawa2018}, we focus on policies that post weakly higher prices as the queue grows. Such a policy is represented by $L-1$ ordered queue-length thresholds. If each threshold is selected from $\{0,\ldots,K\}\cup\{\infty\}$ and thresholds may coincide, the number of admissible policies is
\[
    |\mathcal T_{L,K}|
    =
    \binom{K+L}{L-1}.
\]
Our primary object of study is therefore the dynamic policy governing when to use each approved price, rather than the design of the price menu itself.

Even with the price menu and policy class fixed, customer response is rarely known in advance. Customers who balk are typically unobserved, and specifying a parametric utility model requires assumptions on willingness to pay, delay costs, and their interaction that may be difficult to identify from operational data \citep{InoueRavnerMandjes2023,LuEtAl2013}. We therefore adopt a nonparametric approach. When the queue length is $q$ and price $p_\ell$ is posted, let $\lambda_q^{(\ell)}$ denote the effective arrival rate, which may vary freely across states and prices subject to natural monotonicity and stability conditions. Here, queue length represents the operational congestion state underlying the delay information available to customers; customers need not observe the numerical queue length itself. The provider must learn these demand primitives while operating the system. We formulate this as an online learning problem in which a threshold policy is selected and implemented during each learning cycle, 
with performance measured by regret relative to the optimal threshold policy under known demand.

\subsection{Challenges and Our Solutions}
\label{Sec:Intro_Solution}

The online learning problem presents three intertwined challenges. First, the threshold-policy class can be combinatorially large, making it statistically inefficient to learn the performance of each policy independently. Second, the nonparametric demand model contains a countably infinite collection of unknown state-price arrival rates, making uniform estimation of the entire demand surface infeasible. Third, data collection is endogenous: the selected pricing policies determine which state-price pairs are visited and observed, creating a fundamental tension between learning demand and earning revenue.

A natural non-structural approach treats each threshold vector as a separate bandit arm and learns its stationary revenue directly. Although this avoids estimating the demand surface, it discards information shared across policies and incurs a learning burden associated with the potentially enormous policy class $\mathcal T_{L,K}$. A structural approach can instead exploit the fact that different policies share the same underlying state-price arrival rates. If two policies post the same price $p_\ell$ in state $q$, observations generated under either policy provide information about the same primitive $\lambda_q^{(\ell)}$. Thus, data collected while implementing one policy can be reused to evaluate other policies.

However, exploiting these shared primitives appears to replace one difficulty with another: rather than learning a combinatorially large number of policies, the learner must estimate an infinite-dimensional collection of arrival rates. The key insight of this paper is that the birth--death structure of the underlying queueing system makes this problem statistically tractable. Its stationary distribution determines both how strongly estimation errors at different states affect stationary performance and how frequently those states are observed. Consequently, parameters that matter more for policy evaluation also tend to generate more data. We refer to this correspondence as \emph{importance--frequency alignment}.

Motivated by these observations, we develop \textbf{QALIF} (\textbf{Q}ueueing-\textbf{A}ware \textbf{L}earning via \textbf{I}nformation \textbf{F}usion), an online learning algorithm that exploits the queueing structure to reuse information across pricing policies and guide sequential policy selection. QALIF combines three complementary ingredients: cross-policy information fusion, importance--frequency alignment, and queueing-aware optimism. Together, they address the three learning challenges identified above.

\paragraph{Cross-policy information fusion.}
QALIF aggregates exposure times and arrival counts for each state-price pair $(q,p_\ell)$ across regenerative cycles, regardless of which policies generated the observations. Data collected under one policy therefore inform all other policies that post the same price in the same state. Combining these shared arrival-rate estimates with the product-form stationary distribution enables evaluation of the entire threshold-policy class. Information fusion thus replaces arm-wise learning over $|\mathcal T_{L,K}|$ policies with estimation of shared transition primitives, reducing the effective policy dimension.

\paragraph{Importance--frequency alignment.}
The nonparametric model contains infinitely many arrival rates, making uniform estimation of the demand surface infeasible and unnecessary. We establish a sensitivity result (Proposition \ref{cor:absolute-sensitivity}) showing that the effect of state-specific estimation errors on stationary performance is weighted by stationary probabilities. Crucially, these probabilities also govern, up to local transition-rate factors, how frequently the corresponding states are observed. Thus, parameters that matter more for policy evaluation naturally receive more data. QALIF exploits this importance--frequency alignment to control the effective parameter dimension without requiring uniform estimation accuracy.

\paragraph{Queueing-aware optimism under endogenous data collection.}
Because pricing policies determine which observations are collected, exploration must account for both uncertainty and queueing dynamics. QALIF combines upper confidence bounds with regenerative sampling, using observations pooled across previous policies to construct confidence bounds for state-price arrival rates. A monotonicity result allows optimistic stationary revenue to be computed by evaluating each policy at upper-confidence arrival rates, avoiding a separate optimization over its uncertainty set. Optimism guides policy selection, while regenerative cycles facilitate the analysis of adaptively collected data.

Together, these ingredients turn queueing structure into a statistical advantage. Cross-policy information fusion avoids paying separately for a combinatorial collection of threshold policies, importance--frequency alignment avoids uniformly learning an infinite-dimensional demand surface, and queueing-aware optimism manages exploration under endogenous data collection. Consequently, the statistical complexity of learning is governed primarily by the number of price levels rather than by the much larger number of admissible threshold policies. The formal guarantees are summarized below.

\subsection{Our Contributions}
\label{Sec:Intro_Contributions}

Our contributions are summarized as follows.
\begin{itemize}

    \item \textbf{A nonparametric online-learning formulation for congestion-dependent dynamic pricing.}
    We formulate the problem of learning a dynamic pricing policy in a service queue with a fixed price menu and price-and-delay-sensitive customers. Effective arrival rates may vary nonparametrically with both queue length and price, subject only to natural monotonicity and stability conditions, while general state-dependent service rates accommodate a broad class of service systems. The formulation separates the operational decision of when to deploy each approved price from the strategic design of the price menu.

    \item \textbf{A queueing-aware learning algorithm based on information reuse and importance--frequency alignment.}
    We develop QALIF, which fuses observations of shared state-price arrival rates across pricing policies and exploits birth--death structure to determine where estimation accuracy matters most. Cross-policy information fusion reduces the effective policy dimension, while importance--frequency alignment controls the effective parameter dimension. Together, these properties allow QALIF to learn over a combinatorial threshold-policy class without either treating policies as independent arms or uniformly estimating the infinite-dimensional demand surface.

    \item \textbf{Structural results and near-optimal regret guarantees.}
    We derive a sensitivity bound for stationary expectations of state-dependent birth--death processes that weights perturbations in individual birth rates by their stationary probabilities. We also establish a monotonicity result that converts upper confidence bounds on arrival rates into upper confidence bounds on stationary revenue. Combined with regenerative analysis of adaptively generated data, these results yield cumulative regret
    \(
        O\!\left(\sqrt{TL}\log(TL)\right)
    \)
    over $T$ regenerative cycles under a fixed stable tail envelope, with a constant independent of the threshold-grid size $K$. We further establish an
    \(
        \Omega(\sqrt{TL})
    \)
    minimax lower bound for a state-independent subclass, showing that the leading $\sqrt{TL}$ dependence is unavoidable up to logarithmic factors. The sensitivity result and the associated analytical approach may also be useful for data-driven control of more general state-dependent birth--death processes.

    \item \textbf{Numerical evidence on learning efficiency and price menu design.}
    Numerical experiments demonstrate that QALIF learns substantially faster than arm-wise bandit benchmarks and is much less sensitive to enlargement of the threshold grid. Beyond evaluating algorithmic performance, a large-price-menu case study investigates the managerial implications of learning for price menu design. It illustrates how firms can balance the statistical cost of learning from a richer menu against the approximation loss associated with restricting pricing flexibility.

\end{itemize}

The remainder of the paper is organized as follows. Section~2 reviews the related literature. Section~3 introduces the queueing model and the online learning framework. Section~4 develops structural properties of the underlying birth--death process. Section~5 presents QALIF, and Section~6 establishes its regret guarantees. Section~7 evaluates the algorithm's learning performance, while Section~8 investigates the trade-off between learning efficiency and pricing flexibility through a price menu design case study. Section~9 concludes.

\section{Related Work}\label{sec:related}

This paper relates to two streams of literature.

\paragraph{Dynamic pricing in queues.}

Pricing in queueing systems has a long history
\citep[see, e.g.,][]{naor1969regulation,AfecheMendelson2004,AfechePavlin2016}; see
\citet{Hassin2016} for a comprehensive review. Within this literature, our
paper relates to studies of the structure of state-dependent pricing and the
performance of simple pricing policies. Early studies analyze optimal dynamic
pricing for customers with homogeneous valuations and establish properties
such as demand monotonicity or threshold structure
\citep[see, e.g.,][]{Low1974,Latouche1980,ChenFrank2001,BorgsEtAl2014}.
Our work is most closely related to \citet{KimRandhawa2018}, who show that a
two-price threshold policy is asymptotically optimal as market size grows when
customers' disutility is linear in delay. Motivated by their work, we consider
an observable queue and a threshold policy class, while allowing more general
dependence on delay, including nonlinear disutility. In addition, whereas
these prior studies characterize optimal or near-optimal pricing policies
with known model primitives, we assume that the demand primitives are unknown
and use an online learning framework to address this information gap.

\paragraph{Online learning and control in queues.}
Our work also contributes to the growing literature on online learning and
control in queueing systems. \citet{WaltonXu2021} provide an overview and
distinguish between learning unknown system primitives and exploiting evolving
queue-state information. Prior studies examine learning unknown service rates for scheduling
\citep{KrishnasamyEtAl2021}, task rewards for assignment
\citep{HsuEtAl2022}, arrival and service parameters for admission control
\citep{CohenEtAl2024}, and service and abandonment parameters for many-server
scheduling \citep{ZhongEtAl2025}. More recent studies consider decentralized
learning in bipartite queues \citep{FreundEtAl2024}, dynamic service-mode
control with unknown rewards \citep{XingEtAl2025}, and routing with unknown
customer--server payoffs \citep{VanKempenEtAl2026}.

A closely related stream studies online optimization of service systems
with unknown demand or service primitives. \citet{ChenLiuHong2024} and
\citet{ChenHongLiu2026} develop online gradient methods for pricing and
capacity decisions in queues. Our paper is closely related to \citet{JiaShiShen2024}, who study a discrete price
menu for finite reusable resources, while \citet{JiaShiShen2022} develop a
linear-bandit formulation for a related setting. In a recent study,
\citet{ZhengSunShi2025} study joint learning and dynamic pricing in a
many-server queue, using an explore--cooling--exploit policy guided by fluid
duality. Our work differs from these studies by considering strategic customers
who are sensitive to delay.

The literature on online learning in queues can also be organized by
methodology. One stream uses gradient and stochastic-approximation methods to
update control parameters using local steady-state information
\citep[see, e.g.,][]{LEcuyerGlynn1994,ChenLiuHong2024,LiLiangChenZhang2026,YangYing2026}.
In particular, \citet{CheDongTong2026} develop a general
convergence theory for stochastic gradient descent with policy-dependent
Markovian data. Reinforcement-learning
approaches have also been developed for scheduling and routing in general
queueing networks \citep{LiuXieModiano2019,DaiGluzman2022}. Other studies use fluid or linear-programming
duality and Lyapunov analysis to translate estimation errors into control
performance \citep{ZhengSunShi2025,VanKempenEtAl2026}. Our work is most closely
related to bandit methods that construct confidence bounds for unknown rewards
and update policies based on the UCB indices of candidate policies
\citep{KrishnasamyEtAl2021,CohenEtAl2024,FreundEtAl2024,
XingEtAl2025,VanKempenEtAl2026}. However, rather than treating each decision as
an independent arm, as in most of this literature, we incorporate the
underlying queueing structure into the bandit algorithm and pool data across
different decisions.


\section{\textcolor{black}{Problem Setting and Algorithm Preliminaries}}\label{sec:model}
In Section \ref{subsec:pricing-problem}, we present a queueing model for the dynamic pricing problem with customers who are sensitive to both price and delay.  Section \ref{subsec:assumptions} summarizes the technical assumptions. In Section \ref{subsec:ucb-prelim}, we describe a general framework of UCB-based online learning algorithms and explain the main challenges in algorithm design in the context of the dynamic pricing problem under consideration.
\subsection{A Queueing Model for Dynamic Pricing with \textcolor{black}{Price- and Delay-Sensitive Customers}}\label{subsec:pricing-problem}
\paragraph{\textcolor{black}{State-Dependent System Dynamics.}} We model the service system as
a state-dependent birth--death process, allowing customers to exhibit
general sensitivity to both price and expected delay and allowing
service rates to vary with the system state.

The state of the birth--death process is the queue length, including
customers currently in service. When the queue length is \(q+1\),
service is provided at rate \(\mu_q\), which is the death rate from
state \(q+1\) to state \(q\). We assume that \(\mu_q\) is nondecreasing
in \(q\), and there exist positive constants $\underline{\mu}$ and $\bar{\mu}$ such that $0<\underline{\mu}<\mu_q\leq \bar{\mu}$ for all $q\geq 0$. The service provider posts a price from a fixed, ordered menu
of \(L\) prices,

\[
\boldsymbol{p} \equiv [p_l]\, \quad \text{where} \quad 0<p_1<p_2<\cdots<p_L\leq \bar{p},
\]
for a price upper bound $\bar{p}$.

Customers are sensitive to both price and delay. When the current queue
length is \(q\) and the posted price is \(p_\ell\), the effective
arrival rate is denoted by \(\lambda_q^{(\ell)}\). Let the death-rate
vector be \(\boldsymbol{\mu}\equiv[\mu_q]\) and the collection of birth rates be
\(\boldsymbol{\lambda}\equiv[\lambda_q^{(\ell)}]\). Under any state-dependent pricing
policy, the distribution of the service system is fully characterized by
the pair \((\boldsymbol{\mu},\boldsymbol{\lambda})\).

Throughout the paper, we impose no particular functional relationship
between \(\lambda_q^{(\ell)}\) and \((q,p_\ell)\) beyond the natural
economic monotonicity condition stated formally in Assumption 1 and the
regularity conditions that ensure system stability. This birth--death
framework is therefore flexible enough to encompass a broad range of
queueing models. We highlight \textcolor{black}{three} illustrative examples below.

\begin{example}[Observable-queue utility model]
Suppose potential customers arrive according to a Poisson process with rate
$\Lambda$. Each customer has an independent service value $U$ with cumulative
distribution function $F$. Upon observing the current queue length $q$ and
the posted price $p_\ell$, the customer incurs a generalized cost
$h(p_\ell,q)$ and joins the system if and only if
\[
    U > h(p_\ell,q).
\]
The resulting effective arrival rate is therefore
\[
    \lambda_q^{(\ell)}
    =
    \Lambda \Pr\!\left(U>h(p_\ell,q)\right)
    =
    \Lambda\left[1-F\!\left(h(p_\ell,q)\right)\right].
\]
This specification generalizes classical
observable-queue customer-choice models and their pricing extensions;
	see, e.g., \cite{naor1969regulation,edelson1975congestion,ChenFrank2001,PodorojnyiRavner2026}.
\end{example}
\begin{example}[Multi-server queues]
    Consider an $M/M/S$ queue with $S$ identical servers, each providing
exponential service at rate $\mu$. When there are $n\geq 1$ customers in
the system, $\min\{n,S\}$ servers are busy, so the aggregate service-completion
rate is $\min\{n,S\}\mu$. Under our indexing convention, $\mu_q$ is the death
rate from state $q+1$ to state $q$; hence,
\[
    \mu_q = \min\{q+1,S\}\mu, \qquad q\geq 0.
\]
Thus, the standard $M/M/S$ queue is a special case of our state-dependent
birth--death model.
\end{example}
\begin{example}[\textcolor{black}{Workload-Responsive Service Rates}]
Consider a service system in which service capacity depends on workload.
Such dependence may arise from workload-dependent service speeds in
hospitals \citep{KCTerwiesch2009}, early task initiation and worker rushing
in emergency departments \citep{BattTerwiesch2017}, nursing workload and
staffing \citep{DingEtAl2024}, or speed-up behavior in contact centers
\citep{HasijaEtAl2010}. Under our indexing convention, $\mu_q$ is the
aggregate service-completion rate when the system contains $q+1$ customers.
Thus, allowing $\mu_q$ to vary with $q$ accommodates workload-dependent
service capacity.
\end{example}

\paragraph{Dynamic Pricing Policy Class.} The service provider may choose
from the class of congestion-based pricing policies in which the posted
price is a nondecreasing function of the system state, as measured by
the queue length. For a fixed menu of \(L\) prices, this policy class
can be represented by an extended \((L-1)\)-dimensional threshold vector.
Specifically, a threshold vector has the form

\[
\boldsymbol{\tau}=(\tau_1,\ldots,\tau_{L-1}),\quad  \boldsymbol{\tau} \in\mathcal{T}_{L,K}\equiv \left\{\boldsymbol{\tau}\in (\{0,\cdots,K\}\cup\{\infty\})^{L-1}: \tau_1\leq\tau_2\leq\cdots\leq \tau_{L-1}\right\}
\]
where $K$ is the largest admissible finite threshold, and a threshold of $\infty$ indicates that the corresponding price transition never occurs. Under policy
\(\boldsymbol{\tau}\), the index of the price posted in state \(q\) is

\[
\ell_{\boldsymbol{\tau}}(q)=1+\sum_{j=1}^{L-1}\mathbf{1}\{q\ge \tau_j\}, 
\]
with the convention $\ind{q\geq\infty}=0$. We allow thresholds to coincide, thereby permitting the policy to skip
intermediate prices. Hence, the cardinality of the policy class with \(L\) prices and \(K+2\) candidate thresholds is

\[
|\mathcal{T}_{L,K}|=\binom{K+L}{L-1},
\]
which grows exponentially when $L$ and $K$ increase proportionally.

\paragraph{Service Provider's Objective.} For a given threshold vector
\(\boldsymbol{\tau}\), define

\begin{equation}\label{eq: birth rate tau}
  \lambda_q^{\boldsymbol{\tau}}\equiv\lambda_q^{(\ell_{\boldsymbol{\tau}}(q))}, \text{ for  all }q\geq 0,  
\end{equation}
as the birth rates induced by the corresponding pricing policy. For a
fixed death-rate vector \(\boldsymbol{\mu}\), suppose that the resulting birth--death
process with birth rates \(\lambda_q^{\boldsymbol{\tau}}\) is positive recurrent, and
let \(\boldsymbol{\pi}^{\boldsymbol{\tau}}(\boldsymbol{\lambda})\) denote its stationary distribution. The
long-run average revenue rate is then

\begin{equation}\label{eq:revenue}
R(\boldsymbol{\tau};\boldsymbol{\lambda})=\sum_{q=0}^{\infty}p_{\ell_{\boldsymbol{\tau}}(q)}\lambda_q^{(\ell_{\boldsymbol{\tau}}(q))}\pi_q^{\boldsymbol{\tau}}(\boldsymbol{\lambda}).
\end{equation}
We denote the optimal threshold vector and the corresponding maximal
long-run average (stationary) revenue rate by

\[
\boldsymbol{\tau}^*\in\arg\max_{\boldsymbol{\tau}\in\mathcal{T}_{L,K}}R(\boldsymbol{\tau};\boldsymbol{\lambda}),
\qquad
R^*=\max_{\boldsymbol{\tau}\in\mathcal{T}_{L,K}}R(\boldsymbol{\tau};\boldsymbol{\lambda}).
\]

If all parameters \(\mu_q\) and \(\lambda_q^{(\ell)}\) are known,
Equation (2) can be used to compute \(\boldsymbol{\tau}^*\) numerically. We assume
that the service provider knows \(\mu_q\), because service rates are
largely determined by the supply side. In contrast, the arrival rates
\(\lambda_q^{(\ell)}\) are unknown because they depend on customer
choices. The service provider therefore seeks to maximize collected
revenue while iteratively refining its estimate of the optimal pricing
policy using real-time data generated during system operation.
\subsection{Technical Assumptions}\label{subsec:assumptions}
We impose the following technical assumptions.
\begin{assumption}[Monotone demand]\label{ass:monotone}
The effective arrival rates $\lambda_q^{(\ell)}$ are nonincreasing in price and congestion, i.e.,
\[
\begin{aligned}
\lambda_{q+1}^{(\ell)}&\leq \lambda_q^{(\ell)},\quad q\geq0,\quad \ell=1,\ldots,L,\\
\lambda_q^{(\ell+1)}&\leq \lambda_q^{(\ell)},\quad q\geq0,\quad \ell=1,\ldots,L-1.
\end{aligned} 
\]
Moreover, there exist positive constants $\underline{\lambda}$ and $\Lambda$ such that $0<\underline{\lambda}<\lambda_0^{(\ell)}<\Lambda$ for all $\ell=1,\ldots,L$.

\end{assumption}



\begin{assumption}[System stability]\label{ass:stability}
There exist constants \(H\geq 0\) and \(0<r<1\) such that, for every \(q\geq H\) and \(\ell=1,\ldots,L\), the ratio
$
\lambda_q^{(\ell)}/\mu_q<r.
$
\end{assumption}

\begin{assumption}[Known Tail Stability Margin]\label{ass:prior} There exist a known constant $\bar{r}$ with $0<r<\bar{r}<1$ and a known $H$ such that, for all $q\geq H$ and $\ell=1,\ldots,L$,
$$\lambda_q^{(\ell)}\leq \bar{r}\mu_q.$$

\end{assumption}
For ease of notation, we define the prior tail upper bound $\bar{\lambda}_q^{(\ell)}\equiv \min(\Lambda,\bar{r}\mu_q)$ for $q\geq H$, and set $\bar{\lambda}_q^{(\ell)}\equiv\Lambda$ for $q<H$.

Assumption \ref{ass:monotone} simply states that customers prefer lower prices and shorter waiting times, and is therefore economically natural. It also requires the arrival rates to be uniformly bounded away from zero and infinity when the system is empty ($q=0$). When $q>0$, arrival rates $\lambda_q^{(\ell)}$ are allowed to decrease towards zero as the queue length $q$ grows. Assumption \ref{ass:stability} ensures that the service system remains stable under any pricing policy. In light of the monotonicity of $\lambda_q^{(\ell)}$, Assumption \ref{ass:stability} is also reasonable, since very few customers would choose to enter when the queue becomes sufficiently long. Finally, Assumption \ref{ass:prior} requires the service provider to have some prior knowledge about the tail. Essentially, this assumption requires a known stability margin for sufficiently large queue lengths $q$. 

We emphasize that, in our algorithm design, only Assumption \ref{ass:prior} and $\bar{\lambda}_q^{(\ell)}$ are explicitly employed; specifically, the prior upper bounds are used to stabilize the UCB of the estimated arrival rates. Assumptions \ref{ass:monotone} and \ref{ass:stability} are imposed solely for the theoretical analysis. In Appendix~\ref{subsec:numerics-ablation}, we will relax Assumption \ref{ass:prior} and introduce a more practical variant of our algorithm.


\subsection{A Structural UCB Framework}\label{subsec:ucb-prelim}

The upper confidence bound (UCB) approach is a commonly used technique 
in online learning to balance exploration and exploitation. A 
conventional, non-structural UCB approach treats each pricing policy as 
a distinct arm and constructs an upper confidence bound on its 
stationary revenue rate using only observations collected under that 
policy. Such an approach does not exploit the information shared across 
policies and therefore scales poorly with the size of the policy space 
$\mathcal{T}_{L,K}$. In contrast, we exploit the underlying queueing 
model to learn the shared state-dependent arrival rates rather than 
the revenue rate of each policy separately. Specifically, observations 
of a state-price pair $(q,\ell)$ provide information about the same 
arrival rate $\lambda_q^{(\ell)}$, regardless of which pricing policy 
generates these observations. Equation \eqref{eq:revenue} then allows 
us to translate uncertainty in these shared arrival rates into 
uncertainty in the stationary revenue rates of different policies.

Building on this idea, we propose a structural UCB framework in 
Algorithm \ref{alg:ucb-framework}. The key distinction from conventional 
arm-wise UCB lies in Steps 2 and 3. In Step 2, we pool observations 
across all previously implemented policies to construct a common 
uncertainty set $\Theta_k$ for the arrival rates. In Step 3, following 
the principle of optimism in the face of uncertainty, we evaluate each 
candidate policy by maximizing its stationary revenue rate over 
$\Theta_k$ and select the policy with the highest optimistic revenue 
rate.

\begin{algorithm}
\caption{Structural UCB Algorithm Framework}
\label{alg:ucb-framework}
\begin{algorithmic}[1]
\vskip 1ex
\Statex For $k=1,\cdots,T$
\Statex \textbf{Step 1: Sampling Online Data}
\State Run the service system under policy \(\boldsymbol{\tau}_k\) for \(T_k\) time units and record the customer arrival data
\Statex \textbf{Step 2: Computing the Uncertainty Set}
\State Use all the collected data to compute an uncertainty set \(\Theta_k\) for $[\lambda_q^{(\ell)}]$
\Statex \textbf{Step 3: Solving the UCB Optimization Problem}
\State Update the pricing policy by solving
$\boldsymbol{\tau}_{k+1}
\in
\arg\max_{\boldsymbol{\tau}\in\mathcal T_{L,K}}
\max_{\boldsymbol{\lambda}\in\Theta_k}
R(\boldsymbol{\tau};\boldsymbol{\lambda}).$
\end{algorithmic}
\end{algorithm}

While cross-policy information pooling alleviates the challenge of 
learning over a combinatorially large policy space, fully specifying 
Algorithm \ref{alg:ucb-framework} requires addressing three additional 
design challenges.
In Step 1, we need to choose the sampling period length $T_k$ for every round $k$. Our choice of $T_k$ directly affects whether the resulting sampling procedure can achieve the target estimation accuracy for all arrival rates. Next, based on the sampling strategy, Step 2 requires a careful design of the uncertainty set $\Theta_k$ in the infinite-dimensional space of arrival rates. This set must adequately capture the data uncertainty associated with each arrival rate, while also reflecting its relative importance for policy evaluation and optimization. If the set is too large, policy evaluation becomes overly inaccurate and may lead to poor decisions; if it is too small, the algorithm does not explore sufficiently. Lastly, since the function $R(\boldsymbol{\tau};\boldsymbol{\lambda})$ is derived from a queueing model, its dependence on $\boldsymbol{\lambda}$ and $\boldsymbol{\tau}$ is nontrivial. As a result, in Step 3, a direct solution of the UCB optimization problem on the uncertainty set $\Theta_k$ could also be computationally demanding.

To address these challenges, Section 4 investigates the structural 
properties of the birth--death processes underlying the queueing 
system. In particular, we establish monotonicity and sensitivity 
properties of $R(\boldsymbol{\tau};\boldsymbol{\lambda})$ that 
characterize how uncertainty in individual arrival rates translates 
into uncertainty in policy performance. Section 5 then leverages 
these structural insights to design the sampling scheme, construct 
the uncertainty set, and simplify the UCB optimization problem, 
culminating in our proposed algorithm, QALIF.
\section{Structural Properties of the Queueing Model}\label{sec:queueing properties}

To introduce the key properties, we first derive an analytic expression for the stationary distribution of the system. For any given pricing policy $\boldsymbol{\tau}\in\mathcal{T}_{L,K}$, the \textcolor{black}{dynamics} of the underlying queueing system \textcolor{black}{follow} a birth--death process with birth rates $\lambda_q^{\boldsymbol{\tau}}$, as defined in \eqref{eq: birth rate tau}, and death rates $\mu_q$. Then, the stationary probability $\pi_q^{\boldsymbol{\tau}}(\boldsymbol{\lambda})$ is of the following product form:
\begin{equation}\label{eq:product-form}
\pi_q^{\boldsymbol{\tau}}(\boldsymbol{\lambda})
=
\begin{cases}
\left(
1+\sum_{q=1}^{\infty}
\prod_{m=0}^{q-1}\frac{\lambda_m^{\boldsymbol{\tau}}}{\mu_m}
\right)^{-1},& \quad\text{ if } q=0\\
\pi_0^{\boldsymbol{\tau}}(\boldsymbol{\lambda})
\prod_{m=0}^{q-1}\frac{\lambda_m^{\boldsymbol{\tau}}}{\mu_m}~,
&\quad \text{ if }q\geq1.
\end{cases}
\end{equation}
A direct consequence of this product form is the following geometric decay property for the tail probabilities of the queue length in steady state. It will be used later to bound the effect of estimation errors in the tail states \textcolor{black}{on} the online learning algorithm.
\begin{lemma}[\textcolor{black}{Geometric Decay of Stationary Probabilities}]\label{lem:tail-bound}
Under Assumption~\ref{ass:stability}, for any pricing policy \(\boldsymbol{\tau}\in\mathcal T_{L,K}\),
\[
\pi_q^{\boldsymbol{\tau}}(\boldsymbol{\lambda})\leq r^{q-H},\qquad q\geq H.
\]
\end{lemma}
\begin{proof}[{Proof of Lemma~\ref{lem:tail-bound}.}]
As $\lambda_q^{\boldsymbol{\tau}}/\mu_q\leq r$ for all $q\geq H$ under Assumption~\ref{ass:stability} and $\pi_H^{\boldsymbol{\tau}}(\boldsymbol{\lambda})\leq 1$, 
\[
\pi_q^{\boldsymbol{\tau}}(\boldsymbol{\lambda})
=
\pi_H^{\boldsymbol{\tau}}(\boldsymbol{\lambda})
\prod_{j=H}^{q-1}\frac{\lambda_j^{\boldsymbol{\tau}}}{\mu_j}
\leq
\pi_H^{\boldsymbol{\tau}}(\boldsymbol{\lambda})r^{q-H}
\leq r^{q-H}.
\]
\end{proof}

Next, we shall leverage the product form of $\pi_q^{\boldsymbol{\tau}}(\cdot)$ to compare the stationary revenue under the real demand surface $\boldsymbol{\lambda}$ and an estimated demand surface $\boldsymbol{\lambda}'$. Recall that $R(\boldsymbol{\tau};\boldsymbol{\lambda})$, as defined in \eqref{eq:revenue}, denotes the true stationary revenue rate associated with the true arrival rates under a pricing policy $\boldsymbol{\tau}$. Let $\boldsymbol{\lambda}'$ be an estimated bound on $\boldsymbol{\lambda}$ satisfying
$$\lambda_q^{(\ell)}\leq \lambda_q^{(\ell)'}\leq \bar{\lambda}_q^{(\ell)}, \quad \text{for all }q\geq 0\text{ and }\ell=1,2,...,L,$$
where $\bar{\lambda}_q^{(\ell)}$ is the known upper bound on $\lambda_q^{(\ell)}$ defined after Assumption \ref{ass:prior}. Let $R(\boldsymbol{\tau};\boldsymbol{\lambda}')$ be
the stationary revenue rate corresponding to the estimated bound $\boldsymbol{\lambda}'$.
Then, the following two properties hold for the difference between $R(\boldsymbol{\tau};\boldsymbol{\lambda})$ and $R(\boldsymbol{\tau};\boldsymbol{\lambda}')$.
\begin{proposition}
[Monotonicity of Stationary Revenue Rate]\label{cor:monotonicity}
Suppose \textcolor{black}{Assumptions} \ref{ass:stability} and \ref{ass:prior} hold and $\lambda_q^{(\ell)}\leq \lambda_q^{(\ell)'}\leq \bar{\lambda}_q^{(\ell)}$ for all $q\geq 0$ and $\ell=1,2,...,L$. Then, for any pricing policy $\boldsymbol{\tau}\in\mathcal T_{L,K}$,
\[
R(\boldsymbol{\tau};\boldsymbol{\lambda})\leq R(\boldsymbol{\tau};\boldsymbol{\lambda}').
\]
\end{proposition}
\begin{proposition}[Sensitivity of Stationary Revenue Rate]\label{cor:absolute-sensitivity}
Suppose \textcolor{black}{Assumptions} \ref{ass:stability} and \ref{ass:prior} hold and $\lambda_q^{(\ell)}\leq \lambda_q^{(\ell)'}\leq \bar{\lambda}_q^{(\ell)}$ for all $q\geq 0$ and $\ell=1,2,...,L$. Then, for any pricing policy $\boldsymbol{\tau}\in\mathcal T_{L,K}$,   
\begin{equation}\label{eq:absolute-sensitivity}
R(\boldsymbol{\tau};\boldsymbol{\lambda}')-R(\boldsymbol{\tau};\boldsymbol{\lambda})
\leq
C_{\mathrm{abs}}
\sum_{q=0}^{\infty}\pi^{\boldsymbol{\tau}}_q(\boldsymbol{\lambda})
\bigl((\lambda_q')^{(\ell_{\boldsymbol{\tau}}(q))}-(\lambda_q)^{(\ell_{\boldsymbol{\tau}}(q))}\bigr),
\end{equation}
with \(C_{\mathrm{abs}}\equiv p_L\bar\mu \cdot C_{\mathrm{tail}}\). An expression for the constant $C_{\mathrm{tail}}$ is given by \eqref{eq:ctail-app} in the appendix.
\end{proposition}

Proposition \ref{cor:monotonicity} is used in Step 3 of QALIF to simplify the UCB optimization problem. As will be explained in Section \ref{subsec:algorithm-UCB-optimization}, it provides a convenient expression \textcolor{black}{for} $\max_{\boldsymbol{\lambda}\in\Theta_k}R(\boldsymbol{\tau};\boldsymbol{\lambda})$ when the uncertainty set $\Theta_k$ is constructed in a suitable way.

Proposition \ref{cor:absolute-sensitivity} contributes to our algorithm analysis \textcolor{black}{in two ways}. First, it establishes a desirable bound on the policy-evaluation error arising from the estimation errors of the arrival rates. Concretely, for rarely visited states $q$, the estimation error $\lambda_q'-\lambda_q$ can be large, but its impact is moderated by the small weight $\pi_q(\boldsymbol{\lambda})$. Conversely, for frequently visited states $q$, even though $\pi_q(\boldsymbol{\lambda})$ is non-negligible, the estimation error $\lambda_q'-\lambda_q$ diminishes rapidly as the learning algorithm progresses. Second, it establishes the crucial \textit{importance-frequency alignment}, meaning that the weighting factor $\pi_q(\boldsymbol{\lambda})$ is consistent with the true stationary distribution of the data generated by the underlying system. As we elaborate in Section \ref{subsec: regret upper bound}, this alignment ensures that the endogenous sampling process induced by the \textcolor{black}{UCB-based online learning algorithm} obtains the desired estimation accuracy for each arrival rate.
\begin{remark}[Extension beyond the Queueing Setting]
    As a further extension, Proposition~\ref{prop:stationary-sensitivity} in Appendix~\ref{app:queueing-proofs} proves a sensitivity result of the same form for stationary expectations of nondecreasing test functions in a broader class of birth--death processes than the model in Section~\ref{sec:model}. In particular, it covers Propositions~\ref{cor:monotonicity} and~\ref{cor:absolute-sensitivity} as special cases. We view this general sensitivity statement as independently interesting for data-driven analysis and optimization of other systems that can be formulated within the birth--death process framework.
\end{remark}

\section{Our Algorithm: QALIF}\label{sec:algorithm}
Based on the UCB framework presented in Section \ref{subsec:ucb-prelim}, in Sections \ref{subsec:algorithm-sampling} through \ref{subsec:algorithm-UCB-optimization}, we refine the design of Steps 1 to 3 for QALIF by exploiting the structural characteristics of the queueing model developed in Section \ref{sec:queueing properties}. A complete description of the QALIF \textcolor{black}{algorithm} is presented at the end of this section.

\subsection{Step 1: Sampling Online Data}\label{subsec:algorithm-sampling}


In Step 1, we need to specify our choice of $T_k$ and the data collected from the service system in each iteration $k$. To handle the transient behavior of the queueing system and to simplify the algorithmic analysis, we define each iteration $k$ to start when the queue enters state \(0\) and to end when it next returns to state \(0\) after having left it. In other words, in Step 1 we run the system under the current policy $\boldsymbol{\tau}_k$ for one regenerative cycle, so that $T_k$ is equal to the (random) length of a regenerative cycle of a birth–death process corresponding to policy $\boldsymbol{\tau}_k$ starting from 0.

Let $Q(t)$ denote the queue length at time $t$ after the algorithm starts. Define
$L_k \equiv \sum_{m=1}^{k-1} T_m$, with $L_1 = 0$, as the total elapsed time up to the start of iteration $k$. We then introduce the within-cycle queue-length process
\[
Q^{(k)}(t) \equiv Q(L_k + t),
\qquad 0 \le t \le T_k.
\]
Conditioned on the information available at the start of the $k$-th regenerative cycle, the process \(Q^{(k)}(\cdot)\) behaves as a birth–death process, with birth rate
$\lambda_q^{\boldsymbol{\tau}_k}$
for transitions from state \(q\) to \(q+1\), and death rate \(\mu_{q-1}\) for transitions from state \(q\) to \(q-1\) when \(q \ge 1\). By construction, $Q^{(k)}(0) = Q^{(k)}(T_k)  = 0.$

We assume that the queue-length process is continuously observable, or, equivalently, that the time and state of every queue-length change are recorded. Based on the observations from the $k$-th regenerative cycle, for each state–price pair $(q,p_\ell)$, we then compute the total time spent in that pair $d_{q,\ell}(k)$, the number of upward transitions from that pair $a_{q,\ell}(k)$, and the number of visits to that pair $n_{q,\ell}(k)$. Specifically, we calculate
\begin{align*}
    d_{q,\ell}(k)&\equiv\int_{0}^{T_k}\ind{Q^{(k)}(t)=q,\ell_{\boldsymbol{\tau}_k}(q)=\ell}dt,\\
    a_{q,\ell}(k)&\equiv\#\big\{t\in(0,T_k]:Q^{(k)}(t^-)=q,Q^{(k)}(t)=q+1,\ell_{\boldsymbol{\tau}_k}(q)=\ell\big\},\\
    n_{q,\ell}(k)&\equiv\#\big\{t\in(0,T_k]:Q^{(k)}(t^-)=q,Q^{(k)}(t)\neq q,\ell_{\boldsymbol{\tau}_k}(q)=\ell\big\}. 
\end{align*}
Then, based on the observations from the first $k$ regenerative cycles, we define the following aggregate statistics:
$$\quad D_{q,\ell}(k)\equiv \sum_{m=1}^{k}d_{q,\ell}(m), \quad A_{q,\ell}(k)\equiv \sum_{m=1}^{k}a_{q,\ell}(m), \quad N_{q,\ell}(k)\equiv \sum_{m=1}^{k}n_{q,\ell}(m),$$
\textcolor{black}{which will be used in Step 2 to construct the uncertainty set.}

\subsection{Step 2: Computing the Uncertainty Set}\label{subsec:algorithm-ucb-construction}
Based on the statistics collected in Step 1, the point estimator of the arrival rate is defined by
\begin{equation}\label{eq:pooled-estimator-sec5}
\widehat\lambda_q^{(\ell)}(k)
\equiv
\begin{cases}
\dfrac{A_{q,\ell}(k)}{D_{q,\ell}(k)}~, & \text{for }D_{q,\ell}(k)>0,\\[8pt]
0~~, & \text{ for }D_{q,\ell}(k)=0.
\end{cases}
\end{equation}
Given a UCB hyperparameter $c>0$, we define the raw upper confidence bound for $\lambda_{q}^{(\ell)}$ as
$$\bar{\lambda}_{q}^{(\ell),\mathrm{raw}}(k)=\widehat{\lambda}_q^{(\ell)}(k)+
c
\sqrt{\frac{\log(TL)}{N_{q,\ell}(k)\vee1}}.$$
\begin{remark}[UCB Hyperparameter]
Like most UCB-based methods, QALIF uses a positive hyperparameter $c$ to regulate the extent of exploration. Achieving the theoretical performance guarantee requires choosing $c$ sufficiently large, that is, $c>c_0$. One explicit value of $c_0$ is given in equation~\eqref{eq: c_0} in Lemma~\ref{lem:ratio} (Appendix~\ref{app:arrival-rate-concentration}).
\end{remark}

We emphasize that the aggregate statistics $D_{q,\ell}(k)$, $A_{q,\ell}(k)$, and $N_{q,\ell}(k)$ effectively pool data on identical state–price pairs that are collected across regenerative cycles induced by different pricing policies. By contrast, in unstructured learning approaches such as multi-armed bandit algorithms, data generated under different policies are typically processed separately. As a result, QALIF achieves substantially higher statistical efficiency through such pooling of data.  
However, aggregating data in this manner also creates an additional technical difficulty for the algorithm analysis, because both the decision in cycle $k$ and the data observed during that cycle depend on the entire sample path from cycles $1$ through $k-1$. We will handle this adaptive dependence by employing a martingale-based analysis in Section \ref{subsubsec:good-event-concentration}.


To more effectively manage the estimation error in the arrival rates, particularly for those associated with large queue lengths during the early stage of online learning, QALIF truncates the raw UCB by incorporating the prior information specified in Assumption \ref{ass:prior}, thereby further tightening the confidence radius.
Specifically, in iteration $k$, the UCB for the arrival rate $\lambda_q^{(\ell)}$ deployed by QALIF is
\begin{equation}\label{eq:deployed-ucb-sec5}
\bar\lambda_q^{(\ell)}(k)\equiv
\begin{cases}
    \bar{\lambda}_{q}^{(\ell),\mathrm{raw}}(k)\wedge \Lambda,\quad q<H,\\
    \bar{\lambda}_{q}^{(\ell),\mathrm{raw}}(k)\wedge \bar{\lambda}^{(\ell)}_q,\quad q\geq H.
\end{cases}
\end{equation}
By Assumption~\ref{ass:prior}, the prior upper bound on the arrival rate satisfies $\bar{\lambda}_q^{(\ell)}/\mu_q\leq\bar{r}<1$ for $q\geq H$. Consequently, the birth--death process associated with the UCB arrival rates is stable as well.

\begin{remark}[Relaxation of \textcolor{black}{Assumption} \ref{ass:prior}]
    In Appendix~\ref{subsec:numerics-ablation}, we show numerically that, when this prior information is unavailable, using a data-based monotonic truncation can also effectively control the estimation errors and yield a similar regret order.
\end{remark}

In line with the UCB framework introduced in Section \ref{subsec:ucb-prelim}, we formally specify the uncertainty set as a coordinatewise box:
\begin{equation}\label{eq:confidence-region-sec5}
\Theta_k
\equiv
\left\{
\widetilde{\boldsymbol{\lambda}}:
0\leq\widetilde\lambda_q^{(\ell)}\leq \bar\lambda_q^{(\ell)}(k),
\quad q\geq0,\ \ell=1,\ldots,L
\right\}.
\end{equation}
As we will demonstrate in Step 3 below, for the UCB optimization problem only the upper confidence bounds $\bar\lambda_q^{(\ell)}(k)$ are relevant and are used in the QALIF algorithm.
\subsection{Step 3: Solving the UCB Optimization Problem}\label{subsec:algorithm-UCB-optimization}
Following the principle of optimism in the face of uncertainty, QALIF selects the threshold vector that maximizes the optimistic revenue rate. Specifically, by the end of the $k$-th regenerative cycle, the pricing policy is updated according to 
$$
\boldsymbol{\tau}_{k+1}\in
\argmax_{\boldsymbol{\tau}\in\mathcal T_{L,K}}
\max_{\widetilde{\boldsymbol{\lambda}}\in\Theta_k}
R(\boldsymbol{\tau};\widetilde{\boldsymbol{\lambda}}).
$$
\textcolor{black}{Here,} the uncertainty set \(\Theta_k\) is given in \eqref{eq:confidence-region-sec5}.

Proposition \ref{cor:monotonicity} shows that \(R(\boldsymbol{\tau};\boldsymbol{\lambda})\) is nondecreasing in the arrival-rate surface for every fixed \(\boldsymbol{\tau}\). The box \(\Theta_k\) defined above has the coordinatewise maximal element \(\bar{\boldsymbol{\lambda}}(k)\). Therefore,
\begin{equation*}
\max_{\widetilde{\boldsymbol{\lambda}}\in\Theta_k}R(\boldsymbol{\tau};\widetilde{\boldsymbol{\lambda}})
=
R(\boldsymbol{\tau};\bar{\boldsymbol{\lambda}}(k)),
\end{equation*}
which implies that the inner optimization requires only one product-form evaluation for a given threshold vector $\boldsymbol{\tau}$. Consequently, the policy update reduces to a deterministic threshold-policy optimization problem evaluated at the optimistic arrival rates $\bar{\boldsymbol{\lambda}}(k)$.

The full algorithm of QALIF is given in Algorithm~\ref{alg:qops-l}.

\begin{algorithm}[!htbp]
\renewcommand{\baselinestretch}{1}\small
\setlength{\abovedisplayskip}{4pt}
\setlength{\belowdisplayskip}{4pt}
\setlength{\abovedisplayshortskip}{3pt}
\setlength{\belowdisplayshortskip}{3pt}
\setlength{\jot}{2pt}
\caption{QALIF: Queueing-Aware Learning via Information Fusion}
\label{alg:qops-l}
\begin{algorithmic}[1]
\setlength{\baselineskip}{12pt}
\Require An initial threshold vector \(\boldsymbol{\tau}_1\), confidence hyperparameter \(c>c_0\), and prior upper bounds \(\bar\lambda_q^{(\ell)}\).
\State Set 
\(A_{q,\ell}(0)=D_{q,\ell}(0)=N_{q,\ell}(0)=0\) for every \(q\geq0\) and \(\ell=1,\ldots,L\).
\For{\(k=1,\ldots,T\)}
\Statex \textbf{Step 1: Sampling Online Data}
\State Operate the system under threshold vector \(\boldsymbol{\tau}_k\) until the queue returns to state \(0\) again.
\State Compute $d_{q,\ell}(k), a_{q,\ell}(k)$ and $n_{q,\ell}(k)$ from observations over the regenerative cycle. Update
\[
\begin{aligned}
D_{q,\ell}(k)&\leftarrow D_{q,\ell}(k-1)+d_{q,\ell}(k),\\
A_{q,\ell}(k)&\leftarrow A_{q,\ell}(k-1)+a_{q,\ell}(k),\\
N_{q,\ell}(k)&\leftarrow N_{q,\ell}(k-1)+n_{q,\ell}(k).
\end{aligned}
\]

\Statex \textbf{Step 2: Computing the UCB of Arrival Rates}
\State For all \(q\geq0\) and \(\ell=1,\ldots,L\), compute the UCB arrival rate
\[
\bar\lambda_q^{(\ell)}(k)
=
\begin{cases}
\left(\frac{A_{q,\ell}(k)}{D_{q,\ell}(k)}\cdot 1(D_{q,\ell}>0)+
c
\sqrt{\frac{\log(TL)}{N_{q,\ell}(k)\vee1}}\right)\wedge\Lambda,
& \text{ if }q<H,\\
\left(\frac{A_{q,\ell}(k)}{D_{q,\ell}(k)}\cdot 1(D_{q,\ell}>0)+
c
\sqrt{\frac{\log(TL)}{N_{q,\ell}(k)\vee1}}\right)\wedge\bar\lambda^{(\ell)}_q,
& \text{ if }q\geq H.
\end{cases}
\]

\Statex \textbf{Step 3: Solving the UCB Optimization Problem}
\State Select the threshold vector for cycle \(k+1\) as follows:
\[
\boldsymbol{\tau}_{k+1}
\in
\argmax_{\boldsymbol{\tau}\in\mathcal T_{L,K}}
R\!\left(\boldsymbol{\tau};\bar{\boldsymbol{\lambda}}(k)\right).
\]
\EndFor
\end{algorithmic}
\end{algorithm}


\FloatBarrier
\section{Regret Analysis}\label{sec:regret}
In line with common practice in the online learning literature, we evaluate the performance of Algorithm \ref{alg:qops-l} through its \textcolor{black}{cumulative regret}. In detail, let $T_k$ be the length of the $k$-th regenerative cycle and $R_k$ be the collected revenue over this cycle. Then, the total \textcolor{black}{cumulative regret} over $T$ cycles is 
\begin{equation}\label{eq: regret definition}
    \text{Reg}(T)\equiv \EE\left[\sum_{k=1}^T\left(R(\boldsymbol{\tau}^*;\boldsymbol{\lambda})T_k-R_k\right)\right],
\end{equation}
i.e., the expected revenue loss incurred by using Algorithm \ref{alg:qops-l} instead of deploying the optimal pricing strategy right from the start.

Below, we present the two main theoretical results that characterize the regret upper and lower bounds of QALIF. In Section \ref{subsec: regret upper bound}, we prove that QALIF attains regret on the order of $\tilde{O}(\sqrt{TL})$ as the number of prices $L$ and the time horizon $T$ grow, and this guarantee holds independently of the maximum finite threshold $K$. Conversely, in Section \ref{subsec:regret lower bound}, we establish that any nonanticipating learning policy suffers a worst-case regret lower bound of order $\Omega(\sqrt{TL})$, even over a simple subclass of state-independent problem instances. 


\subsection{Regret Upper Bound}\label{subsec: regret upper bound}
Our first main result shows that Algorithm \ref{alg:qops-l} achieves a cumulative regret of order $O\left(\sqrt{TL}\log(TL)\right)$.
\begin{theorem}[Regret Upper Bound for QALIF]\label{thm:qops-l}
Under Assumptions~\ref{ass:monotone}--\ref{ass:prior}, if the hyperparameter satisfies $c>c_0$ for some $c_0>0$ in \eqref{eq: c_0}, QALIF satisfies
\[
\Reg(T)
\leq
C\sqrt{TL}\log(TL).
\]
Here, $C>0$ depends only on the structural constants in these assumptions and the hyperparameter $c$, and is independent of $T$, $K$, and $L$.
\end{theorem}
Below we outline the proof of Theorem~\ref{thm:qops-l}; detailed proofs are given in the \textcolor{black}{appendices}.
\subsubsection{Regret Decomposition}
Applying the renewal-reward theorem \citep[see][Chapter~VI]{Asmussen2003} to the $k$-th regenerative cycle, we have
$$\EE[R_k|\mathcal{F}_{k-1}]=R({\boldsymbol{\tau}}_k;\boldsymbol{\lambda})\EE[T_k|\mathcal{F}_{k-1}],$$
where $\mathcal{F}_{k-1}$ is the $\sigma$-field generated by the first $k-1$ regenerative cycles. Under the regenerative cycle design, $\EE[T_k|\mathcal{F}_{k-1}]=\bar{T}(\boldsymbol{\tau}_k)$, i.e., the expected length of a regenerative cycle under policy $\boldsymbol{\tau}_k$. Consequently, the total regret can be \textcolor{black}{decomposed into an expected sum of products of} the expected length of the regenerative cycle and the difference between the stationary revenue rates of the optimal policy and the policies actually used.

\begin{lemma}[Regenerative regret representation]\label{lem:regenerative-regret-decomposition}
Under Assumptions \ref{ass:monotone} and \ref{ass:stability},
\begin{equation}\label{eq:regret-transform-sec6}
\Reg(T)
=
\EE\left[
\sum_{k=1}^{T}
\bar T({\boldsymbol{\tau}}_k)\left(R(\boldsymbol{\tau}^*;\boldsymbol{\lambda})-R(\boldsymbol{\tau}_k;\boldsymbol{\lambda})\right)
\right].
\end{equation}
\end{lemma}

By Assumption \ref{ass:stability}, the birth–death process under any policy $\boldsymbol{\tau}$ is stable, and therefore $\bar{T}(\boldsymbol{\tau})$ is uniformly bounded above by a finite constant, which is independent of $T$, $L$ and $K$.

\begin{lemma}\label{lmm:regenerative cycle length bound}
 Under Assumptions \ref{ass:monotone} and \ref{ass:stability}, there exists $C_1>0$ such that
$$\bar T(\boldsymbol{\tau})\leq C_1,\quad \text{ for all }\boldsymbol{\tau}\in\mathcal T_{L,K}.$$
\end{lemma}

Lemma \ref{lmm:regenerative cycle length bound} implies that how $\Reg(T)$ scales with $T$, $L$, and $K$ is largely determined by the difference between $R(\boldsymbol{\tau}^*;\boldsymbol{\lambda})$ and $R(\boldsymbol{\tau}_k;\boldsymbol{\lambda})$. To bound this difference, 
we define a good event 
\begin{equation}\label{eq:good event UCB}
    \mathcal{G}_{\text{UCB}}\equiv\Big\{
\lambda_q^{(\ell)}
\leq
\bar\lambda_q^{(\ell)}(k)
\ \text{for all } 1\leq\ell\leq L,\ q\geq0,\ 1\leq k\leq T-1\Big\},
\end{equation}
i.e., the estimated upper confidence bounds $\bar{\lambda}_q^{(\ell)}({k-1})$ are in fact valid upper bounds on the true arrival rates $\lambda_q^{(\ell)}$ in all the ${T-1}$ cycles. Conditioning on this good event $\mathcal{G}_{UCB}$, we have {for $k=2,\ldots,T$}
\begin{align*}
    R(\boldsymbol{\tau}^*;\boldsymbol{\lambda})-R(\boldsymbol{\tau}_k;\boldsymbol{\lambda})&= R(\boldsymbol{\tau}^*;\boldsymbol{\lambda})-R(\boldsymbol{\tau}^*;\bar{\boldsymbol{\lambda}}({k-1}))+R(\boldsymbol{\tau}^*;\bar{\boldsymbol{\lambda}}(k-1))-R(\boldsymbol{\tau}_k;\boldsymbol{\lambda})\\
    &\leq R(\boldsymbol{\tau}^*;\boldsymbol{\lambda})-R(\boldsymbol{\tau}^*;\bar{\boldsymbol{\lambda}}({k-1}))+R({\boldsymbol{\tau}}_k;\bar{\boldsymbol{\lambda}}({k-1}))-R(\boldsymbol{\tau}_k;\boldsymbol{\lambda})\\
    &\leq R({\boldsymbol{\tau}}_k;\bar{\boldsymbol{\lambda}}(k-1))-R(\boldsymbol{\tau}_k;\boldsymbol{\lambda}),
\end{align*}
  where the first inequality holds because $\boldsymbol{\tau}_k=\arg\max R(\boldsymbol{\tau};\bar{\boldsymbol{\lambda}}(k-1))$, and the second inequality follows from Proposition \ref{cor:monotonicity} together with the fact that $\boldsymbol{\lambda}\leq \bar{\boldsymbol{\lambda}}({k-1})$ on the good event. Roughly speaking, the inequality above connects the regret upper bound to changes in the stationary revenue rate that arise from the upper confidence bounds on the estimated arrival rates $\boldsymbol{\lambda}$. Applying Proposition \ref{cor:absolute-sensitivity}, we have
  \begin{align*}
  R({\boldsymbol{\tau}}_k;\bar{\boldsymbol{\lambda}}({k-1}))-R(\boldsymbol{\tau}_k;\boldsymbol{\lambda})\leq C_{\mathrm{abs}}\sum_{q=0}^\infty \pi_q^{\boldsymbol{\tau}_k}(\boldsymbol{\lambda})\left(\bar{\lambda}_q^{(\ell_{\boldsymbol{\tau}_k}(q))}({k-1})-\lambda_q^{(\ell_{\boldsymbol{\tau}_k}(q))}\right),
  \end{align*}
  where $\pi_q^{\boldsymbol{\tau}_k}(\boldsymbol{\lambda})$ is the stationary distribution of the birth--death process with the \textcolor{black}{true arrival rates} $\boldsymbol{\lambda}$ under policy $\boldsymbol{\tau}_k$. We call the quantity $\bar{\lambda}_q^{(\ell)}({k-1})-\lambda_q^{(\ell)}$ \textcolor{black}{the \textit{UCB slack}} relative to the true arrival rate. Under Assumption \ref{ass:stability}, we can choose an integer $H(T)$ to bound the tail probabilities \textcolor{black}{for queue lengths larger than} $H(T)$ in steady state under all pricing policies.
  \begin{lemma}[Uniform Tail Bounds]\label{lmm:tail bound}
     Under Assumption \ref{ass:stability}, there exists $H(T)=O(\log T)$, independent of $K$ and $L$, such that
     $$\sum_{q= H(T)+1}^\infty\pi_q^{\boldsymbol{\tau}}(\boldsymbol{\lambda})\leq \frac{1}{T}, \quad \text{ for all }\boldsymbol{\tau}\in\mathcal{T}_{L,K}.$$ 
  \end{lemma}
  Accordingly, we construct an upper bound for the total regret{\color{black}, using $\mathcal G\equiv\mathcal G_{UCB}\cap\mathcal G_\lambda\cap\mathcal G_{sc}$ defined later}:
  \begin{align}\label{eq:regret upper bound roadmap}
      \text{Reg}(T)\leq &C_{\mathrm{abs}} \underbrace{\sum_{k={\color{black}2}}^T\sum_{q=0}^{H(T)}E\left[\bar{T}(\boldsymbol{\tau}_k)\pi_q^{\boldsymbol{\tau}_k}(\boldsymbol{\lambda})\left(\bar{\lambda}_q^{(\ell_{\boldsymbol{\tau}_k}(q))}({\color{black}k-1})-\lambda_q^{(\ell_{\boldsymbol{\tau}_k}(q))}\right)1_{{\color{black}\mathcal G}}\right]}_{\text{Weighted UCB slacks on frequently occurring states }}\notag\\
      &+C_{\mathrm{abs}}\underbrace{\sum_{k={\color{black}2}}^T\sum_{q=H(T)+1}^{\infty}E\left[\bar{T}(\boldsymbol{\tau}_k)\pi_q^{\boldsymbol{\tau}_k}(\boldsymbol{\lambda})\left(\bar{\lambda}_q^{(\ell_{\boldsymbol{\tau}_k}(q))}({\color{black}k-1})-\lambda_q^{(\ell_{\boldsymbol{\tau}_k}(q))}\right)1_{{\color{black}\mathcal G}}\right]}_{\text{Weighted UCB slacks on tail states}}\\ &+\underbrace{{\color{black}C_1R(\boldsymbol{\tau}^*;\boldsymbol{\lambda})\left(1+T\PP(\mathcal G^c)\right)}}_{\text{cost of {\color{black}first cycle and }bad event}}.\notag
  \end{align}
  This upper bound is decomposed into three parts. The first two terms correspond to the UCB slacks associated with the relatively frequently visited states, i.e., $0\leq q\leq H(T)$, and the tail states, i.e., $q>H(T)$, conditional on the good event ${\color{black}\mathcal G}$, while the last part bounds the total regret on the bad event {\color{black}and in the first cycle}. Next, we shall derive upper bounds on each of the three terms and thus complete the proof of Theorem \ref{thm:qops-l}.

\subsubsection{Weighted UCB Slacks on Frequently \textcolor{black}{Occurring} States}
  To bound the UCB slacks for the frequently visited states, we must account for two different sources of randomness: one arising from the noise in the data, and the other from the random number of visits to each $(q,\ell)$ pair. For this purpose, we introduce \textcolor{black}{two additional good events}:
  \begin{align*}
   \mathcal G_\lambda &\equiv
\Big\{
\bar\lambda_q^{(\ell)}(k)-\lambda_q^{(\ell)}
\leq
2c
\sqrt{\frac{\log(TL)}{N_{q,\ell}(k)}},~\text{ for all }0\leq q\leq H(T)
 \text{ whenever } N_{q,\ell}(k)\geq {\color{black}C_2\log(TL)}\Big\},\\   \mathcal G_{\text{sc}}&\equiv
\Big\{
N_{q,\ell}(k)\geq \frac12 W_{q,\ell}(k),
 \text{ for all }0\leq q\leq H(T)\text{ whenever } W_{q,\ell}(k)\geq C_3\log(TL)
\Big\},
  \end{align*}
where {\color{black}both events range over $1\leq\ell\leq L$ and $1\leq k\leq T$. Define}
$$W_{q,\ell}(k)\equiv \sum_{m=1}^{k}\EE\left[N_{q,\ell}(m)-N_{q,\ell}(m-1)|\mathcal{F}_{{\color{black}m-1}}\right]$$
as the expected sample size collected for pair $(q,\ell)$ in the first $k$ \textcolor{black}{cycles} conditional on the decision history. Explicit choices of the constants $C_2$ and $C_3$ are given in Lemma~\ref{lemma:good-event} (Appendix~\ref{app:arrival-rate-concentration}) and equation~\eqref{eq: C_3} (Appendix~\ref{app:sample-size-concentration}), respectively; their values depend only on $r$, $H$, $\Lambda$, $\bar\mu$ and $\mu_0$. Intuitively, $\mathcal{G}_\lambda$ controls the estimation errors in the arrival rates of frequently occurring states when the sample size is reasonably large, whereas $\mathcal{G}_{sc}$ controls how much the realized sample sizes can deviate from their (conditional) expectations.
  
\begin{proposition}[UCB Slacks on Frequently \textcolor{black}{Occurring} States] \label{prop:frequent UCB slacks} \textcolor{black}{On the event} $\mathcal{G}_{\lambda}\cap\mathcal{G}_{sc}$, 
\begin{equation*}
 \sum_{k={\color{black}2}}^T\sum_{q=0}^{H(T)}\bar{T}(\boldsymbol{\tau}_k)\pi_q^{\boldsymbol{\tau}_k}(\boldsymbol{\lambda})\left(\bar{\lambda}_q^{(\ell_{\boldsymbol{\tau}_k}(q))}({\color{black}k-1})-\lambda_q^{(\ell_{\boldsymbol{\tau}_k}(q))}\right)\leq cC_4\sqrt{TL}\log(TL),
\end{equation*}
for $c>c_0$ with positive constants $c_0,C_4$ given explicitly in Appendix~\ref{app:frequent-state-ucb-slacks}, independent of $c$, $T$, $K$ and $L$.
\end{proposition}
The proof of Proposition~\ref{prop:frequent UCB slacks} relies on the fact that the weights $\pi_q^{\boldsymbol{\tau}_k}(\boldsymbol{\lambda})$ coincide with the stationary distribution associated with the system dynamics during cycle $k$. As a result, \textcolor{black}{by the renewal-reward theorem},
$$W_{q,\ell_{\boldsymbol{\tau}_k}(q)}(k)-W_{q,\ell_{\boldsymbol{\tau}_k}(q)}(k-1)=\EE\left[N_{q,\ell_{\boldsymbol{\tau}_k}(q)}(k)-N_{q,\ell_{\boldsymbol{\tau}_k}(q)}(k-1)|\mathcal{F}_{k-1}\right]\geq \underline{\nu}\bar{T}(\boldsymbol{\tau}_k)\cdot\pi_{q}^{\boldsymbol{\tau}_k}(\boldsymbol{\lambda}),$$
where $\underline{\nu}\equiv \min(\mu_0,\underline{\lambda})$.
When the sample size $N_{q,\ell}({\color{black}k-1})$ becomes reasonably large, on the good event $\mathcal{G}_{sc}\cap\mathcal G_\lambda$,  $N_{q,\ell}({\color{black}k-1})\geq W_{q,\ell}({\color{black}k-1})/2$ {\color{black}whenever $W_{q,\ell}(k-1)\geq C_3\log(TL)$}, and therefore
\begin{align*}
    \bar{T}&(\boldsymbol{\tau}_k)\pi_{q}^{\boldsymbol{\tau}_k}(\boldsymbol{\lambda})\left(\bar{\lambda}_q^{(\ell_{\boldsymbol{\tau}_k}(q))}{\color{black}(k-1)}-\lambda_q^{(\ell_{\boldsymbol{\tau}_k}(q))}\right)\leq \bar{T}(\boldsymbol{\tau}_k)\pi_{q}^{\boldsymbol{\tau}_k}(\boldsymbol{\lambda})\cdot 2c\sqrt{\frac{\log(TL)}{N_{q,\ell_{\boldsymbol{\tau}_k}(q)}({\color{black}k-1})}}\\
    \leq~&{\color{black}\frac{2c}{\underline{\nu}}}\cdot \left(W_{q,\ell_{\boldsymbol{\tau}_k}(q)}(k)-W_{q,\ell_{\boldsymbol{\tau}_k}(q)}(k-1)\right)\sqrt{\frac{\log(TL)}{N_{q,\ell_{\boldsymbol{\tau}_k}(q)}({\color{black}k-1})}}\\
    \stackrel{(a)}{\leq}~& \frac{4c}{\underline{\nu}}\cdot \left(W_{q,\ell_{\boldsymbol{\tau}_k}(q)}(k)-W_{q,\ell_{\boldsymbol{\tau}_k}(q)}(k-1)\right)\sqrt{\frac{\log(TL)}{W_{q,\ell_{\boldsymbol{\tau}_k}(q)}(k)}}\\
    \leq~& \frac{8c}{\underline{\nu}}\cdot \left(\sqrt{W_{q,\ell_{\boldsymbol{\tau}_k}(q)}(k)}-\sqrt{W_{q,\ell_{\boldsymbol{\tau}_k}(q)}(k-1)}\right)\sqrt{\log(TL)}
\end{align*}
where the first inequality follows from the definition of $\mathcal{G}_\lambda$ and inequality (a) uses the definition of $\mathcal{G}_{sc}$ and the fact that $W_{q,\ell}(k)\leq 2W_{q,\ell}(k-1)$ when $W_{q,\ell}(k-1)$ is sufficiently large (see the proof of Proposition \ref{prop:frequent UCB slacks} in Appendix \ref{app:frequent-state-ucb-slacks} for more details). The inequality above provides an upper bound on the weighted UCB slack terms, expressed as a telescoping function of the sample sizes. The remainder of the proof then follows directly from applying the pigeonhole inequality, which is standard in regret analyses of UCB-style reinforcement learning algorithms \textcolor{black}{\citep[see][Section~1.3.3]{Slivkins2019}}. A detailed proof of Proposition \ref{prop:frequent UCB slacks} is presented in Appendix~\ref{app:frequent-state-ucb-slacks}. \textcolor{black}{The concentration inequalities for the good events} $\mathcal{G}_\lambda$ and $\mathcal{G}_{sc}$, together with $\mathcal{G}_{UCB}$, will be presented in Section \ref{subsubsec:good-event-concentration}.

\subsubsection{Weighted UCB Slacks on Tail States}\label{subsubsec:tail-ucb-slacks}
 
 Following Lemma \ref{lmm:tail bound}, the sum of weights $\sum_{q>{H(T)}}\pi_q^{\boldsymbol{\tau}}(\boldsymbol{\lambda})\leq 1/T$ under any pricing policy $\boldsymbol{\tau}\in\mathcal T_{L,K}$. On the other hand, $\bar{T}(\boldsymbol{\tau})\leq C_1$ by Lemma \ref{lmm:regenerative cycle length bound} and the UCB slacks satisfy $0\leq \bar{\lambda}_q^{(\ell)}({\color{black}k-1})-\lambda_q^{(\ell)}\leq {\textcolor{black}{\Lambda}}$ \textcolor{black}{on the event} $\mathcal{G}_{UCB}$. Therefore, we obtain the following $O(1)$ bound for the weighted UCB slacks on the tail states.

  \begin{proposition}[UCB Slacks on Tail States]\label{prop:tail-ucb-slacks}
  Under Assumptions \ref{ass:monotone}--\ref{ass:prior}, there exists a positive constant \(C_5\) independent of \(T\) and \(K\) such that on \(\mathcal G_{UCB}\),
  \begin{equation}\label{eq:tail-ucb-slacks}
  \sum_{k={\color{black}2}}^{T}\sum_{q=H(T)+1}^\infty
  \bar T(\boldsymbol{\tau}_k)\pi_q^{\boldsymbol{\tau}_k}(\boldsymbol{\lambda})
  \left(
  \bar\lambda_q^{(\ell_{\boldsymbol{\tau}_k}(q))}({\color{black}k-1})
  -\lambda_q^{(\ell_{\boldsymbol{\tau}_k}(q))}
  \right)
  \leq C_5.
  \end{equation}
  \end{proposition}


\subsubsection{Concentration of the Good Events}\label{subsubsec:good-event-concentration}

In the preceding analysis, we have introduced three good events: $\mathcal{G}_{UCB}$ implies that the estimated \textcolor{black}{UCBs} $\bar{\boldsymbol{\lambda}}(k)$ are indeed \textcolor{black}{upper bounds on the true arrival rates} in every iteration $k$, $\mathcal{G}_{\lambda}$ controls the estimation errors of arrival rates at frequently visited states with sufficient observations, and $\mathcal{G}_{sc}$ \textcolor{black}{ensures that} the realized sample sizes \textcolor{black}{cannot deviate} too much from their (conditional) means. 
The following proposition shows that the good event $\mathcal G\equiv\mathcal G_{UCB}\cap\mathcal G_\lambda\cap\mathcal G_{sc}$ \textcolor{black}{occurs with high probability}.
  \begin{proposition}[Concentration of the Good Events]\label{prop:good-event-concentration-outline}
 Under Assumptions~\ref{ass:monotone}--\ref{ass:prior}, \textcolor{black}{there exist positive constants} $C_6$ and $C_7$ independent of \(T\), \(K\) and $L$ such that
  \begin{align}
  \PP\!\left(
  (\mathcal G_{\text{UCB}}\cap\mathcal G_\lambda)^c
  \right)
  &\leq C_6 L(H(T)+1)T^{-4},\label{eq:ucb-count-event-prob-outline}\\
  \PP(\mathcal G_{\text{sc}}^c)
  &\leq C_7 L(H(T)+1)T^{-5}.
  \label{eq:sample-count-event-prob-outline}
  \end{align}
  \end{proposition}
The concentration result in inequality \eqref{eq:ucb-count-event-prob-outline} essentially quantifies how far the empirical arrival rates can deviate from their true values as a function of the number of observations. It can be established by applying Chernoff bounds to a suitable probabilistic construction of the transitions and holding times of the underlying birth–death process, which plays a role analogous to the \textcolor{black}{``tape of rewards''} construction in the classical bandit framework {\citep[Section~1.3.1]{Slivkins2019}.} The main challenge in the analysis arises in proving the concentration result in inequality \eqref{eq:sample-count-event-prob-outline} for the realized sample sizes $N_{q,\ell}(k)$, because their increments $N_{q,\ell}(m)-N_{q,\ell}(m-1)$ over \textcolor{black}{consecutive regenerative cycles} $m$ are not independent but instead are sequentially coupled through the history-dependent UCB estimates and the resulting policy updates.  
To address this challenge, we carry out \textcolor{black}{a martingale-based analysis using Ville's inequality}. We expect this approach to be of independent interest for statistical inference on data generated by general controlled Markov chains.

  \subsubsection{Proof of Theorem~\ref{thm:qops-l}.}
  Substituting the bounds in Propositions~\ref{prop:frequent UCB slacks}--\ref{prop:good-event-concentration-outline} into the regret upper bound \eqref{eq:regret upper bound roadmap}, we obtain
  \begin{align*}
      \text{Reg}(T)\leq C_{\text{abs}}C_5+{cC_{\text{abs}}C_4}\sqrt{TL}\log(TL)+C_1R(\boldsymbol{\tau}^*;\boldsymbol{\lambda}){\color{black}\left(1+T\PP(\mathcal G^c)\right)}\leq C\sqrt{TL}\log(TL).
  \end{align*}
For $T\geq2$ and $L\geq1$, we may take
\[
\begin{aligned}
C={}&{cC_{\text{abs}}C_4+C_{\text{abs}}C_5+C_1p_L\Lambda\left(2+\sqrt{C_H(C_6+C_7)}\right)},
\end{aligned}
\]
since $R(\boldsymbol{\tau}^*;\boldsymbol{\lambda})\leq p_L\Lambda$ and $C_H$ \textcolor{black}{is a constant defined in the appendix satisfying} $H(T)+1\leq C_H\log(TL)$.

\subsection{Regret Lower Bound}\label{subsec:regret lower bound}
The regret upper bound in Theorem~\ref{thm:qops-l} has leading dependence
\(\widetilde O(\sqrt{TL})\). Below we show that this
\(\sqrt{TL}\) term is unavoidable even on a simple subclass of the dynamic pricing problem instances. 

More specifically, given a number of prices $L$ and a total of $T$ cycles, we define a subclass $\mathfrak{I}_{L,T}$ consisting of $L$ problem instances, each associated with an arrival rate vector $\boldsymbol{\lambda}^m$ for $m=1,2,\ldots,L$. These arrival rates are state-independent, meaning that $(\boldsymbol{\lambda}^m)_q^{(\ell)}= (\boldsymbol{\lambda}^m)_0^{(\ell)}$ holds for all $1\leq m\leq L$, $1\leq\ell\leq L$, and all $q\geq 1$. We then consider the family of nonanticipating cycle-based learning policies, denoted by $\mathcal{A}$. For any policy $\psi\in\mathcal{A}$, let $\text{Reg}(T;\psi,\boldsymbol{\lambda})$ represent the regret incurred by applying policy $\psi$ to an instance characterized by \textcolor{black}{the arrival-rate vector} $\boldsymbol{\lambda}$ over $T$ cycles. We prove that, by appropriately constructing the set of instances $\mathfrak{I}_{L,T}=\{\boldsymbol{\lambda}^m : m=1,2,\ldots,L\}$, every policy in $\mathcal{A}$ must incur regret of at least $\Omega(\sqrt{TL})$ on at least one of these instances.

\begin{theorem}[Regret Lower Bound]\label{thm:qops-l-lower-bound}
For any $K,L\geq 2$ and $T\geq 4L^3$, there exist a price menu $\mathcal{P}_L$ and a subclass of problem instances
\(\mathfrak I_{L,T}\) satisfying \textcolor{black}{Assumptions} \ref{ass:monotone}--\ref{ass:prior} such that
\[
\inf_{\psi\in \mathcal A}
\sup_{\boldsymbol{\lambda}\in\mathfrak I_{L,T}}
\text{Reg}(T;\psi, \boldsymbol{\lambda})
\geq
c\sqrt{LT},
\]
where $c$ is a positive constant independent of $T$, $L$, and $K$.
\end{theorem}

   When the arrival rate is independent of the state, the dynamic pricing problem reduces to a static pricing problem of the form $\max_\ell p_\ell\lambda_0^{(\ell)}$. In this case, the corresponding online learning problem can be formulated as a stochastic multi-armed bandit with $L$ arms, with the caveat that Assumptions \ref{ass:monotone}--\ref{ass:prior} must still hold. Under this interpretation, our lower bound \textcolor{black}{is consistent with} the minimax lower bound known for multi-armed bandit problems \citep[Section~15.2]{LattimoreSzepesvari2020}. The construction of the subclass $\{\boldsymbol{\lambda}^m:m=1,2,\ldots,L\}$ and an outline of the lower-bound argument for Theorem~\ref{thm:qops-l-lower-bound} are given in Appendix~\ref{app:regret-lower-bound}.

\section{Numerical Experiments}\label{sec:numerics}

In this section, we evaluate the numerical performance of QALIF
and investigate how exploiting queueing structure improves online
learning efficiency. Our experiments address three questions:
(i) how QALIF compares with conventional online learning
benchmarks, (ii) how much its performance benefits from
cross-policy information pooling, and (iii) how its learning
efficiency scales with the size of the admissible threshold-policy
class. Section~\ref{subsec:numerics-setup} introduces the
experimental setting and benchmarks.
Section~\ref{subsec:numerics-learning} evaluates learning
performance and the value of information pooling, while
Section~\ref{subsec:numerics-k-scaling} examines sensitivity
to the number of candidate thresholds. Additional experiments
involving three-price threshold policies and a heuristic variant
of QALIF without prior tail information are presented in
Sections~\ref{subsec:numerics-l-price}
and~\ref{subsec:numerics-ablation} of the EC.

\subsection{Experimental Setup and Benchmarks}
\label{subsec:numerics-setup}

We consider an \(M/M/1\) queue with service rate \(\mu=3\)
and state- and price-dependent Poisson arrival rates. Customer
demand follows the inverse-quadratic function
\begin{equation}\label{eq:numerical-demand}
\lambda(p,q)=\frac{4}{(p+s_cq)^2},
\end{equation}
which decreases in both price and queue length. In our
baseline experiment, we set the congestion sensitivity
to \(s_c=0.003\), the price menu to
\((p_1,p_2)=(1,1.4)\), and the maximum finite
threshold to \(K=50\). With two prices, each admissible
policy is characterized by a single threshold \(\tau\):
the platform charges \(p_1\) below the threshold and
\(p_2\) at and above it.
Using the product-form stationary distribution in
\eqref{eq:product-form}, we compute the exact optimal
threshold and stationary revenue for each numerical
instance. These oracle quantities provide a benchmark
for evaluating the decisions and cumulative regret of
the learning algorithms.

We compare QALIF with several online learning
benchmarks: UCB, Thompson sampling, explore-then-commit,
\(\epsilon\)-greedy, successive elimination, and
stochastic trisection. The first five methods treat
candidate thresholds as separate arms and learn their
stationary revenues independently. Stochastic trisection
instead exploits the unimodal structure of the
one-dimensional threshold problem. In contrast, QALIF
uses the underlying queueing model to evaluate candidate
policies and pools observations across policies through
their shared state-price arrival rates.
To isolate the contribution of cross-policy information
pooling, we also consider QALIF without pooling. In this
variant, each candidate threshold maintains its own
state-price statistics and computes its index using only
observations collected when that threshold was selected.
All other algorithmic settings remain unchanged.
Unless otherwise specified, each algorithm is evaluated
over \(T=500\) regenerative cycles, and the reported
regret is averaged over 100 independent sample paths.

\subsection{Learning Efficiency and the Value of
Information Pooling}
\label{subsec:numerics-learning}

\begin{figure}[!htbp]
\centering
\includegraphics[width=0.5\linewidth]
{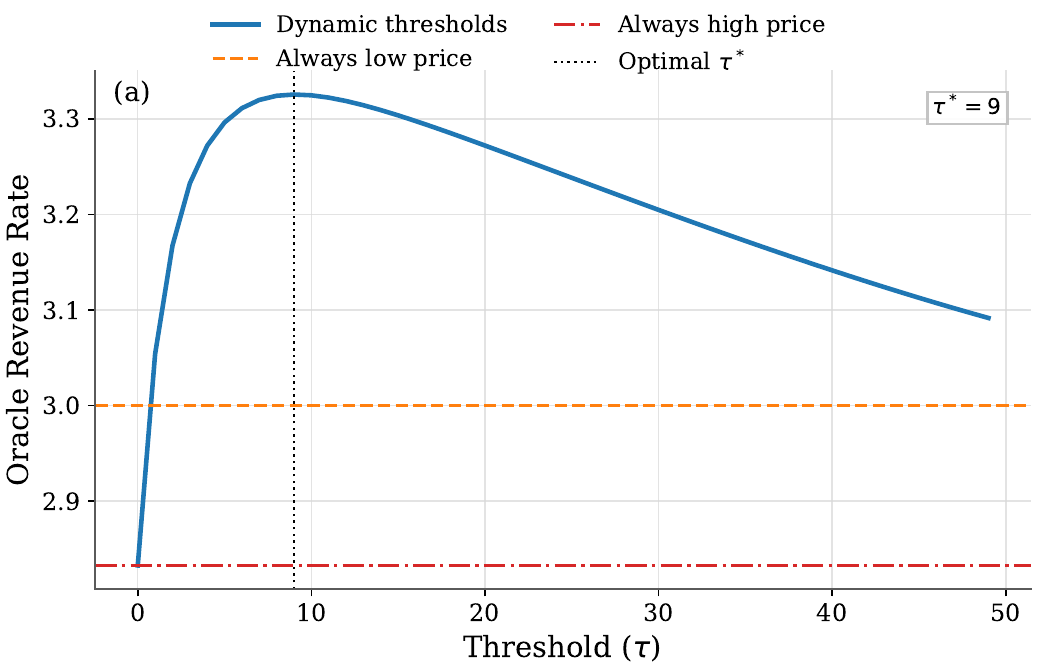}
\caption{Oracle revenue landscape for the two-price
\(M/M/1\) example with \(\mu=3\), \(s_c=0.003\),
\((p_1,p_2)=(1,1.4)\), and \(K=50\).
The vertical line marks the exact oracle threshold
\(\tau^*=9\); the horizontal lines give the revenues
under the two static prices.}
\label{fig:two-price-oracle-setup}
\end{figure}

We first examine the revenue landscape of the baseline
two-price problem. For the parameters specified in
Section~\ref{subsec:numerics-setup}, the exact optimal
threshold is \(\tau^*=9\), with oracle stationary revenue
rate \(R^*=3.33\). The best static price yields a revenue
rate of \(3.00\), indicating that dynamic threshold
pricing provides a nontrivial improvement over static
pricing. Figure~\ref{fig:two-price-oracle-setup}
illustrates the stationary revenue as a function of the
threshold, together with the revenues achieved by the
two static prices.

\begin{figure}[!htbp]
\centering
\includegraphics[width=\linewidth]
{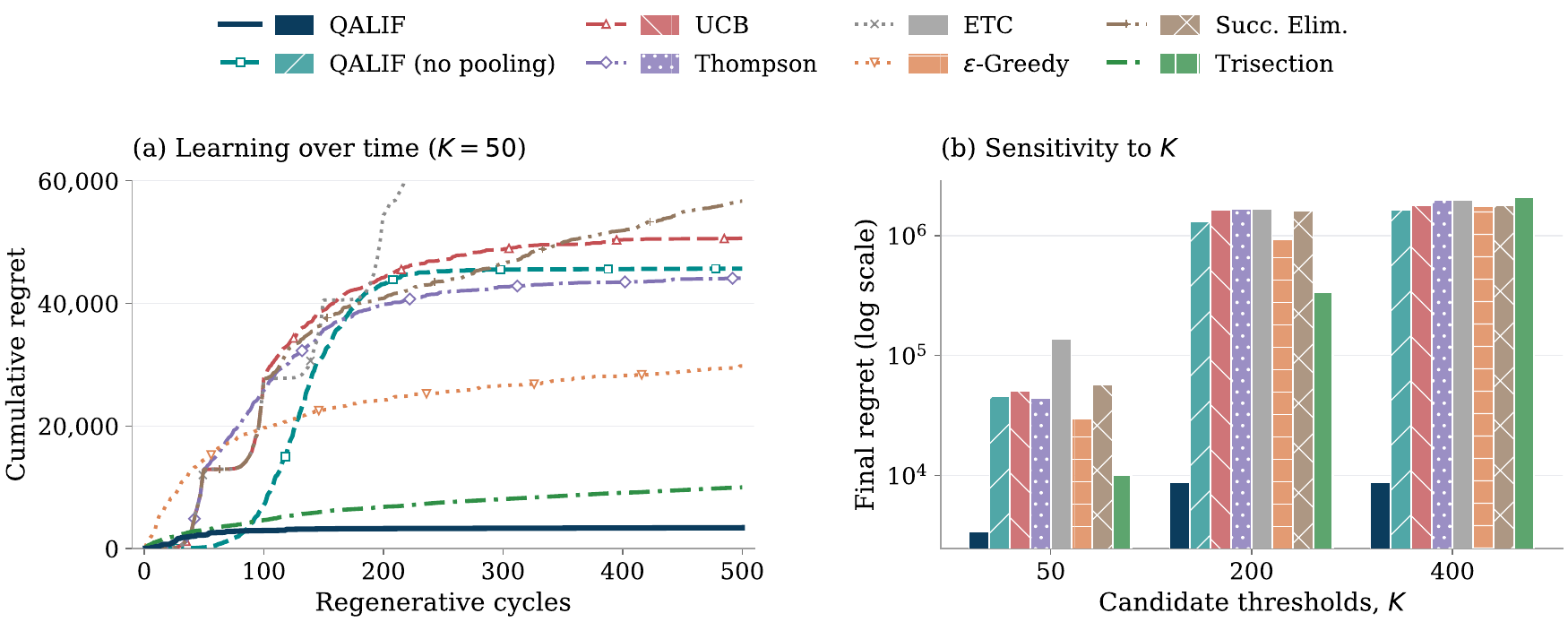}
\caption{Learning performance in the two-price
\(M/M/1\) example, including QALIF without data
pooling. (a) Mean cumulative regret over
\(T=500\) regenerative cycles.
(b) Mean cumulative regret at cycle \(T=500\)
for \(K\in\{50,200,400\}\), with all other
model parameters fixed. Each result is
averaged over 100 independent sample paths.}
\label{fig:two-price-trajectories}
\end{figure}

We next compare the learning efficiency of QALIF
with the benchmark algorithms.
Figure~\ref{fig:two-price-trajectories}(a) presents
their mean cumulative regret over 500 regenerative
cycles. QALIF achieves substantially lower regret
than the competing methods in this example,
demonstrating the benefit of exploiting the
underlying queueing structure.

In particular, the comparison between QALIF with
and without data pooling highlights the value of
cross-policy information reuse. Without pooling,
each threshold must learn from its own observations.
With pooling, observations collected under one
threshold can inform the estimated arrival rates
and stationary revenues of other thresholds that
use the same prices in the same states. Consequently,
QALIF can improve its evaluation of many candidate
policies without sampling each one separately.
The substantially higher regret of QALIF without
pooling provides numerical evidence for the
importance of this mechanism.

Stochastic trisection also performs relatively well
compared with the arm-wise MAB benchmarks, reflecting
its use of the unimodal structure of the threshold
optimization problem. Nevertheless, QALIF achieves
greater learning efficiency by exploiting the richer
information contained in the observed queueing
transitions. These comparisons illustrate how
different levels of structural information translate
into differences in learning performance.

\subsection{Scalability with the Policy Space}
\label{subsec:numerics-k-scaling}

We next investigate how the learning algorithms
respond to an expansion of the admissible
threshold-policy class. Specifically, we vary the
maximum finite threshold \(K\) over
\(\{50,200,400\}\), while keeping the arrival
and service primitives fixed. Thus, the underlying
queueing model remains unchanged, and only the
number of candidate threshold policies increases.
For each value of \(K\), we evaluate the algorithms
over \(T=500\) regenerative cycles using
100 independent sample paths.

Figure~\ref{fig:two-price-trajectories}(b) reports
the resulting cumulative regret at the end of
the learning horizon. The regret of the arm-wise
MAB methods and stochastic trisection increases
sharply as \(K\) grows, whereas QALIF is much less
sensitive to the enlarged policy class. QALIF
without pooling also exhibits substantially greater
sensitivity to \(K\), further illustrating the
importance of cross-policy information reuse.
The relative insensitivity of QALIF to \(K\)
can be attributed to its use of shared queueing
primitives rather than independent policy-level
estimates. Increasing \(K\) introduces additional
candidate thresholds, but these policies are still
evaluated using the same underlying collection of
state-price arrival rates. Moreover, the stationary
distribution places relatively little weight on
sufficiently large queue lengths, limiting the
importance of accurately estimating arrival rates
in rarely visited states. Consequently, enlarging
the threshold grid does not necessarily impose a
proportional increase in the statistical burden
of learning.

This finding is consistent with our theoretical
regret bound of \(\tilde{O}(\sqrt{LT})\), whose
dependence on the number of price levels \(L\)
and regenerative cycles \(T\) does not involve
the threshold-grid size \(K\). Together with
the results in Section~\ref{subsec:numerics-learning},
the experiments demonstrate that QALIF benefits
from queueing structure along two complementary
dimensions: more efficient learning through
cross-policy information pooling and improved
scalability as the policy class expands.

\section{Balancing Learning and Pricing Flexibility}\label{subsec:numerics-price-of-information}


While Section \ref{sec:numerics} evaluates the learning performance of the proposed algorithm, this section investigates its managerial implications for price menu design. In particular, we examine how the number of available prices affects a firm's overall pricing performance when demand must be learned online. A richer price menu provides greater pricing flexibility and can achieve higher revenue when demand is known. However, it also increases the complexity of learning, potentially leading to greater revenue losses during the learning process. This raises a fundamental question: \emph{How many pricing options should a firm offer when it must simultaneously learn demand and optimize pricing decisions?}

To address this question, we conduct a numerical case study using an inverse-quadratic demand model and compare pricing performance across different menu sizes. We evaluate performance relative to the optimal policy under the full price menu and decompose the resulting regret into two components: \emph{learning regret}, which captures the loss from learning demand within a given menu, and \emph{approximation regret}, which captures the loss from restricting the available pricing options. This decomposition allows us to quantify the trade-off between learning efficiency and pricing flexibility and identify price menu sizes that achieve favorable overall performance.

\textit{\textbf{Demand Structure.}}
Motivated by empirical evidence from observable queues that customer valuations
and congestion sensitivities are heterogeneous
\citep{AfecheMendelson2004,AfechePavlin2016,LuEtAl2013}, we consider a more
complex multi-segment customer source model in a single-server queue.
Specifically, a potential customer \(i\) from segment \(s\) obtains utility
\[
U_{is}(q,p)=v_s+\epsilon_{is}-p-\frac{c_sq}{\mu},
\qquad
\Pr(\epsilon_{is}\geq x)
=\left(1+\frac{x_+}{\sigma_s}\right)^{-2},
\]
and joins when \(U_{is}(q,p)\geq0\). We use this inverse-quadratic utility form as an extension of the demand model in Section~\ref{sec:numerics}. If potential segment-\(s\) customers arrive at rate \(\Lambda_s\), the aggregated arrival rate is
\begin{equation}\label{eq:two-segment-inverse-quadratic-demand}
\lambda_q(p)
=
\sum_{s=1}^2
\Lambda_s\Pr\!\left(v_s+\epsilon_{is}-p-\frac{c_sq}{\mu}\geq0\right)
=
\sum_{s=1}^2
\Lambda_s
\left(
1+\frac{(p+c_sq/\mu-v_s)_+}{\sigma_s}
\right)^{-2},
\end{equation}
where we choose the following parameters to represent two typical customer types described below:
\begin{equation}\label{eq:two-segment-inverse-quadratic-parameters}
(\Lambda_s,v_s,c_s,\sigma_s)
\in
\bigl\{(36,7.75,8.5,0.55),(23,10.8,0.50,8.8)\bigr\}.
\end{equation}
Here, \(\Lambda_s\) is the segment's potential arrival rate, \(v_s\) is its baseline willingness to pay, \(c_s/\mu\) is the monetary disutility from one additional customer in the system, and \(\sigma_s\) is the segment dispersion parameter.

We consider two segments representing the two main types of customers in the market. The first segment represents a high-volume population characterized by limited budgets, strong aversion to congestion, and homogeneous valuations. The second segment represents a smaller population characterized by higher valuations, greater patience, and broad valuation heterogeneity.

\begin{figure}[H]
\centering
\includegraphics[width=0.7\linewidth]{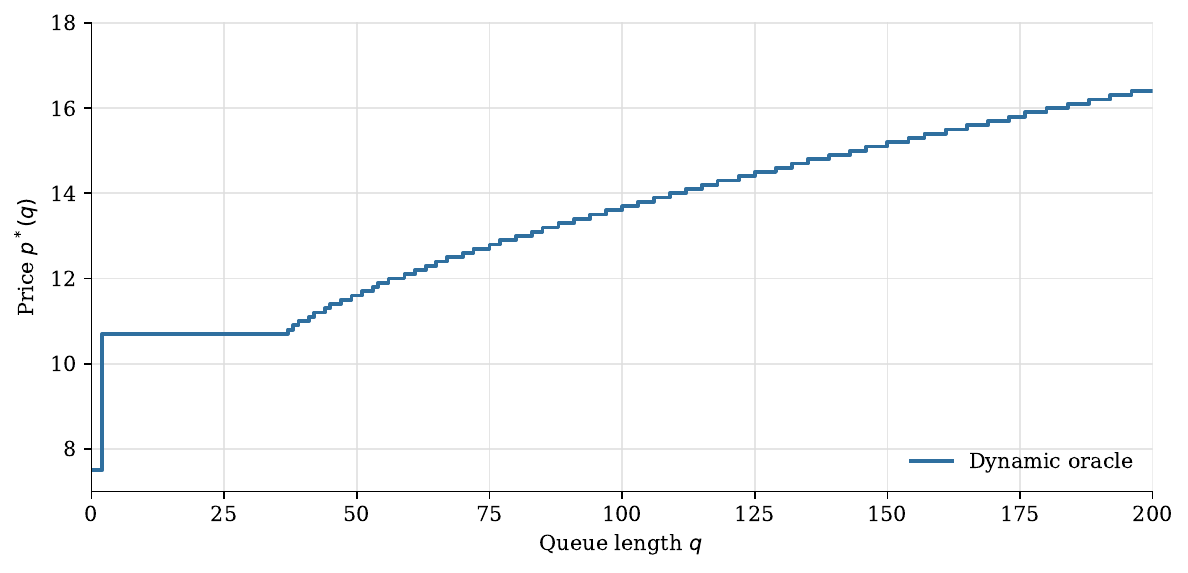}
\caption{Optimal dynamic pricing policy for the case-study instance. The solid step curve gives the full-grid oracle price $p^*(q)$.}
\label{fig:optimal-dynamic-price}
\end{figure}

\textit{\textbf{Experimental Design.}}
We consider a single-server queue with the multi-segment inverse-quadratic demand specified above, service rate \(\mu=30\), and \(K=400\). We assume that the company's available ordinary-price range is $[7.5,25.5]$ with a minimum price increment of $0.1$, so the finest price grid is \(\{7.5,7.6,\ldots,25.5\}\), together with a demand dampening price $50$. For this problem, the exact full-grid dynamic oracle has revenue rate $276$ and uses 56 distinct prices. The optimal dynamic pricing policy is shown in Figure~\ref{fig:optimal-dynamic-price}.

\vspace{-2ex}
To implement QALIF in practice, we need to specify a potential price menu $p_1,\ldots,p_L$ at a chosen level of granularity. To represent different levels of granularity, we construct a nested sequence of price menus, so every price in a coarser menu remains available in each finer menu. We start with $\mathcal{P}_2=\{7.5,50\}$ and add the upper endpoint $25.5$ to obtain $\mathcal{P}_3$. We then add prices to complete the \$2-spaced price grid, followed by the missing prices needed to complete the \$1- and \$0.50-spaced price grids. Finally, we add the remaining prices from the \$0.10 grid until the full menu is obtained. This construction produces menus of increasing granularity, with the number of prices ranging from $L=2$ to $L=182$. We use $\mathcal{P}_L$ to denote the price menu with $L$ prices in this process.
For example, we have
\begin{align*}
    \mathcal{P}_2=\{7.5,50\},\quad
    \mathcal{P}_3=\{7.5,25.5,50\},\quad
    \mathcal{P}_{11}=\{7.5,9.5,11.5,13.5,15.5,\ldots,25.5,50\},\ldots.
\end{align*}

A finer price grid offers greater profit potential but is statistically harder to learn, whereas a coarser price grid may lead to revenue loss but is easier to learn. To illustrate this trade-off, we decompose regret into the following components.
Recall that \(\mathcal P_L\) denotes the menu with \(L\) prices, and let
\[
R_L^*\equiv
\max_{\boldsymbol{\tau}\in\mathcal T_{L,K}}R(\boldsymbol{\tau};\boldsymbol{\lambda})
\]
denote the optimal revenue rate under the $L$-price menu. We then compute three regret measures: (i) learning regret compares the algorithm's revenue with the benchmark $R^*_L$; (ii) approximation regret captures the potential revenue loss due to $R^*_{182}-R^*_{L}$; and (iii) full regret compares the algorithm's revenue with the benchmark $R^*_{182}$.
Specifically, we have
\begin{align*}
\underbrace{\sum_{k=1}^{T}T_k[R^*_{182}-R(\boldsymbol{\tau}_k;\boldsymbol{\lambda})]}_{\text{full regret}}&=\underbrace{\sum_{k=1}^{T}T_k[R^*_{L}-R(\boldsymbol{\tau}_k;\boldsymbol{\lambda})]}_{\text{learning regret}}+\underbrace{\sum_{k=1}^{T}T_k[R^*_{182}-R^*_L]}_{\text{approximation regret}}.
\end{align*}
This decomposition separates the statistical cost of learning within a fixed menu from the approximation cost of using that menu instead of the full grid. For each menu, we run QALIF with \(c=2\) for \(T=100{,}000\) regenerative cycles on 100 independent sample paths and estimate the regrets based on the sample averages of these paths. The prior information used for QALIF is the price-independent envelope $\Lambda=60$ and \(\bar{r}=0.9\) with \(H=6\).

\begin{figure}[t]
\centering
\includegraphics[width=0.99\linewidth]{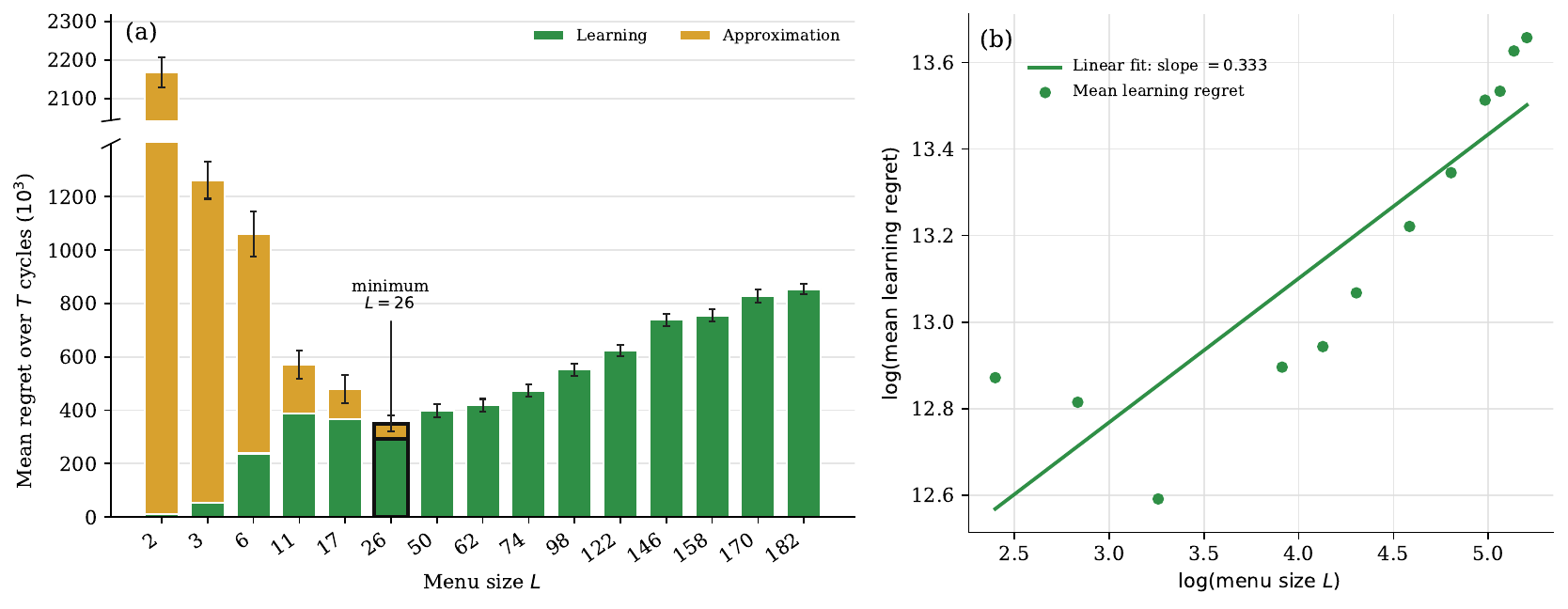}
\caption{Learning and approximation in the two-segment inverse-quadratic instance. Panel (a) stacks the learning and approximation components and highlights the empirical minimizer \(L=26\). Panel (b) plots $\log(\text{mean learning regret})$ against $\log L$ for $L\geq11$, together with a linear fit. The estimated slope is $0.333$. The results use \(T=100{,}000\), \(K=400\), \(c=2\), \(H=6\), and \(\bar r=0.9\).}
\label{fig:inverse-quadratic-regret-decomposition}
\end{figure}



\textit{\textbf{Experimental Results.}} Figure~\ref{fig:inverse-quadratic-regret-decomposition} illustrates the trade-off between learning regret and approximation regret as the price menu size $L$ varies. As shown in the left panel, learning regret increases with $L$, reflecting the greater exploration required when more candidate prices are available. In contrast, approximation regret decreases with $L$, as a richer price menu provides greater pricing flexibility. Consequently, full-menu regret exhibits a U-shaped pattern, reaching its minimum at an intermediate menu size of $L=26$. This finding highlights an important managerial implication: when demand must be learned online, offering more pricing options does not necessarily improve performance. Instead, a moderately sized price menu can achieve a better balance between learning efficiency and pricing flexibility.

Importantly, the total regret remains relatively stable over a broad range of menu sizes, from $L=11$ to $L=122$. This suggests that the benefits of selecting an intermediate menu size are robust, rather than being driven by a narrowly defined optimum. From a practical perspective, firms need not precisely identify the regret-minimizing menu size; a reasonably chosen intermediate menu can achieve comparable performance while reducing the complexity of price management.

The right panel examines how learning regret scales with the number of candidate prices. Plotting $\log(\text{mean learning regret})$ against $\log L$ for $L\geq 11$ yields an estimated slope of $0.333$, compared with the square-root dependence on $L$ suggested by our theoretical regret upper bound. The result indicates that learning regret grows moderately with menu size in this experiment, consistent with the favorable scalability predicted by our theoretical analysis.


\FloatBarrier
\section{Conclusion}\label{sec:conclusion}

We develop an online learning algorithm, QALIF, for multi-price threshold pricing in a service queue with unknown demand that depends on both price and congestion. The main advantage of our approach is its use of queueing structure to learn efficiently across a large collection of pricing policies. Observations collected under one policy also inform the evaluation of other policies that charge the same price at the same queue length. Moreover, the birth–death structure links the effect of arrival-rate estimation errors on revenue to the frequency with which the corresponding states are observed. Together, these properties allow the algorithm to reuse information across policies and account for uneven estimation accuracy across states, without requiring uniformly accurate estimates of the entire demand surface.

Our theoretical analysis and numerical experiments provide complementary evidence of the effectiveness of this approach. Under the stated assumptions, QALIF achieves regret $O(\sqrt{LT}\log(LT))$ over $T$ regenerative cycles with $L$ available prices. The bound is independent of the maximum finite threshold, and a minimax lower bound shows that the leading dependence on $L$ and $T$ is optimal up to logarithmic factors. The numerical experiments demonstrate the benefits of information pooling and the algorithm’s limited sensitivity to an enlarged policy class. The price-menu case study further illustrates how learning costs can offset the benefits of additional pricing flexibility. Beyond the pricing problem studied here, the sensitivity and concentration results developed in our analysis may be useful for designing learning methods for other birth–death systems.

Several questions remain open for future research. One direction is to weaken the prior information required to maintain stability during learning, allowing the algorithm to identify stable policies as observations accumulate. Another is to characterize how congestion affects the difficulty of learning, particularly through regret lower bounds that explicitly capture heavy-traffic effects. It would also be useful to investigate alternative regeneration states in multiserver systems, where waiting for the system to empty can lead to long intervals between policy updates.


\clearpage
\appendix


\section{Notation and Proof Constants}
\begingroup
\setlength{\LTleft}{0pt}
\setlength{\LTright}{\fill}
\setlength{\LTpre}{6pt}
\setlength{\LTpost}{6pt}
\footnotesize
\renewcommand{\arraystretch}{1.02}
\begin{longtable}{@{}L{0.28\textwidth}L{\dimexpr0.72\textwidth-2\tabcolsep\relax}@{}}
\caption{Notation and constants used in the appendix.}\label{tab:notation-summary}\\
\toprule
Symbol & Meaning or defining result\\
\midrule
\endfirsthead
\multicolumn{2}{l}{\tablename~\thetable\ (continued)}\\
\toprule
Symbol & Meaning or defining result\\
\midrule
\endhead
\midrule
\multicolumn{2}{r}{\textit{Continued on the next page}}\\
\endfoot
\bottomrule
\endlastfoot
\multicolumn{2}{@{}l}{\textbf{Queueing model and regenerative sampling}}\\[3pt]
\(q,\ell,L,K\) & Queue length, price index, number of prices, and maximum admissible finite threshold.\\
\(p_\ell,\lambda_q^{(\ell)},\mu_q\) & Posted price, effective arrival rate in state \(q\), and service-completion rate from state \(q+1\) to \(q\).\\
\(\boldsymbol{\tau},\boldsymbol{\tau}^*,\ell_{\boldsymbol{\tau}}(q)\) & Threshold policy, optimal threshold policy, and price index selected by \(\boldsymbol{\tau}\) in state \(q\).\\
\(\pi_q^{\boldsymbol{\tau}}(\boldsymbol{\lambda}),R(\boldsymbol{\tau};\boldsymbol{\lambda})\) & Stationary state probability and stationary revenue rate under policy \(\boldsymbol{\tau}\).\\
\(k,T,T_k,L_k\) & Cycle index, total number of cycles, length of cycle \(k\), and its start time \(L_k=\sum_{m<k}T_m\).\\
\(\boldsymbol{\tau}_k,\mathcal F_k\) & Policy used in cycle \(k\) and history through the end of that cycle.\\
\(\bar T(\boldsymbol{\tau}),\bar T_k\) & Expected cycle length under \(\boldsymbol{\tau}\), with \(\bar T_k=\bar T(\boldsymbol{\tau}_k)\).\\[5pt]
\multicolumn{2}{@{}l}{\textbf{Pooled observations and confidence bounds}}\\[3pt]
\(A_{q,\ell}(k),N_{q,\ell}(k)\) & Pooled upward-jump count and visit count for pair \((q,\ell)\) through cycle \(k\).\\
\(D_{q,\ell}(k)\) & Total exposure time in pair \((q,\ell)\) through cycle \(k\).\\
\(Y_{q,\ell,j},H_{q,\ell,j}\) & Upward-jump indicator and holding time during visit \(j\) to \((q,\ell)\); Appendix~\ref{app:estimator-representation}.\\
\(\nu_q^{(\ell)},\eta_q^{(\ell)}\) & Total jump rate \(\lambda_q^{(\ell)}+\mu_{q-1}\ind{q\geq1}\) and upward-jump probability \(\lambda_q^{(\ell)}/\nu_q^{(\ell)}\).\\
\(\underline\nu,\overline\nu\) & Uniform lower and upper bounds on total jump rates, defined at the start of Appendix~\ref{app:frequent-state-ucb-slacks}.\\
\(\widehat\lambda_q^{(\ell)}(k)\) & Pooled arrival-rate estimator \(A_{q,\ell}(k)/D_{q,\ell}(k)\), set to zero when exposure is zero.\\
\(\bar\lambda_q^{(\ell)},\bar\lambda_q^{(\ell)}(k)\) & Known tail-prior envelope and deployed clipped upper confidence bound, respectively; Assumption~\ref{ass:prior} and \eqref{eq:deployed-ucb-sec5}.\\
\(V_{q,\ell}(k),u_{q,\ell}(k)\) & Cycle visit increment and its conditional mean given \(\mathcal F_{k-1}\); Appendix~\ref{app:auxiliary-lemmas}.\\
\(W_{q,\ell}(k),I_{q,\ell}^k\) & Cumulative predictable visits \(\sum_{m\leq k}u_{q,\ell}(m)\) and indicator \(\ind{\ell_{\boldsymbol{\tau}_k}(q)=\ell}\).\\
\(\mathcal G_{UCB},\mathcal G_\lambda,\mathcal G_{sc}\) & Good events for global optimism, frequent-state UCB slacks, and sample-size concentration; Section~\ref{subsec: regret upper bound}.\\[5pt]
\multicolumn{2}{@{}l}{\textbf{Proof truncations and constants}}\\[3pt]
\(H(T),M_T\) & State cutoff satisfying \(\sum_{q>H(T)}\pi_q^{\boldsymbol{\tau}}(\boldsymbol{\lambda})\leq1/T\), and visit-count cutoff; \eqref{eq: H(T) definition} and Lemma~\ref{lem:visit-horizon}.\\
\(C_1,C_H\) & Uniform occupation/cycle-length bound and coefficient in \(H(T)+1\leq C_H\log(TL)\); \eqref{eq: C_1} and the display following \eqref{eq: H(T) definition}.\\
\(C_{\mathrm v},\theta_{\mathrm v}\) & Visit-count moment and exponential-moment constants in Lemma~\ref{lem:visit-geometry}.\\
\(c,c_0\) & Exploration parameter and sufficient threshold \(c>c_0\); \eqref{eq: c_0}.\\
\(C_2,C_3\) & Observed- and predictable-count thresholds: \(C_2=120\) and \(C_3=96C_{\mathrm v}\); Lemma~\ref{lemma:good-event} and \eqref{eq: C_3}.\\
\(C_4,C_5\) & Frequent-state and tail-state UCB slack constants; \eqref{eq: C4} and the proof of Proposition~\ref{prop:tail-ucb-slacks} in Appendix~\ref{app:frequent-state-ucb-slacks}.\\
\(C_6,C_7\) & Failure-probability constants for the UCB and sample-size events; Lemmas~\ref{lemma:good-event} and~\ref{prop:sample-size-concentration}.\\
\(C_{\mathrm{tail}},C_{\mathrm{abs}}\) & Stationary-expectation and revenue sensitivity constants; \eqref{eq:ctail-app} and \(C_{\mathrm{abs}}=p_L\bar\mu C_{\mathrm{tail}}\) in Appendix~\ref{app:queueing-proofs}.\\
\end{longtable}
\endgroup
\clearpage



\section{General Birth--Death Sensitivity and Revenue Results in Section~\ref{sec:queueing properties}}\label{app:queueing-proofs}
In Section~\ref{subsec:sensitivity}, we present a sensitivity result for stationary expectations in general birth–death processes. We then show that Propositions~\ref{cor:monotonicity} and~\ref{cor:absolute-sensitivity} follow directly from this general result. Section~\ref{subsec:general-sensitivity-proof} provides the proof of the general sensitivity result.
\subsection{\textcolor{black}{Sensitivity of Stationary Expectations to Arrival Rates}}\label{subsec:sensitivity}
We next derive bounds on how sensitive the stationary expectations of general functions are to perturbations in the arrival rates. Specifically, we examine two birth--death processes that share the same death rates $\mu_q$ but differ in their birth rates, $\lambda_q$ and $\lambda_q'$, with $\lambda_q \le \lambda_q'$ for all $q$. Let $\pi_q$ and $\pi_q'$ denote their corresponding stationary distributions. The following sensitivity analysis shows that, for any nondecreasing function of the queue length, the stationary expectation is monotone with respect to the arrival rates. Moreover, the relative importance of the arrival rates in different states is proportional to the stationary probabilities of those states under the smaller arrival rates $\lambda_q$.

\begin{proposition}[\textcolor{black}{Sensitivity of Stationary Expectations for Birth--Death Processes}]\label{prop:stationary-sensitivity}
Suppose that two arrival rate vectors $\boldsymbol{\lambda}$ and $\boldsymbol{\lambda}'$ satisfy the following conditions:
\begin{enumerate}
    \item[(1)] $0\leq \lambda_q\leq \Lambda$ for $q<H$, and $\lambda_q/\mu_q\leq \bar{r}<1$ for $q\geq H$;
    \item[(2)] $0\leq \lambda'_q\leq \Lambda$ for $q<H$, and $\lambda'_q/\mu_q\leq \bar{r}<1$ for $q\geq H$;
    \item[(3)] $\lambda_q\leq \lambda_q'$ for all $q\geq 0$.
\end{enumerate}
In addition, if $\mu_q\geq \mu_0>0$ for all $q\geq 0$, then there exists a positive constant $C_{\mathrm{tail}}$ depending only on $\Lambda$, $\bar r$, and $\mu_0,\ldots,\mu_H$ such that for any nondecreasing function \(\varphi:\mathbb Z_+\to[0,1]\), 
\begin{equation}\label{eq:stationary-statistic-sensitivity}
0\leq
\sum_{q=0}^{\infty}\varphi(q)\bigl(\pi_q'-\pi_q\bigr)
\leq
C_{\mathrm{tail}}
\sum_{q=0}^{\infty}\pi_q
\bigl(\lambda_q'-\lambda_q\bigr).
\end{equation}
The explicit expression \textcolor{black}{for} $C_{\mathrm{tail}}$ is given in Equation~\eqref{eq:ctail-app} in Appendix~\ref{app:queueing-proofs}.
\end{proposition}

The proof of inequality \eqref{eq:stationary-statistic-sensitivity} primarily relies on the product-form expression for the stationary distribution given in \eqref{eq:product-form}, the observation that increasing the arrival rate shifts the stationary distribution toward larger queue lengths, and the fact that $\varphi$ is nondecreasing in the queue length. The detailed proof of Proposition \ref{prop:stationary-sensitivity} is provided in Appendix~\ref{subsec:general-sensitivity-proof}. Proposition \ref{prop:stationary-sensitivity} is of independent interest for the analysis of data-driven methods for general birth--death processes, extending beyond the queueing model introduced in Section \ref{subsec:pricing-problem}. For example, we obtain the following bound on the total variation distance between the stationary distributions $\pi_q$ and $\pi'_q$ as an immediate corollary of Proposition \ref{prop:stationary-sensitivity}.

\begin{corollary}[Total Variation Distance Bound]\label{cor:stationary-sensitivity}
Under the conditions of Proposition~\ref{prop:stationary-sensitivity}, 
\begin{equation*}
\|\boldsymbol{\pi}'-\boldsymbol{\pi}\|_{\mathrm{TV}}
\leq
C_{\mathrm{tail}}
\sum_{q=0}^{\infty}\pi_q
\bigl(\lambda_q'-\lambda_q\bigr).
\end{equation*}
\end{corollary}

\begin{proof}[{Proof of Corollary~\ref{cor:stationary-sensitivity}.}]
Let $q_0\equiv\inf{q:\lambda_q=0}$, with $q_0=\infty$ if all $\lambda_q>0$.
Using the product-form expression for the stationary distribution in \eqref{eq:product-form}, we have, for all $q\leq q_0$,
$$\frac{\pi_q'}{\pi_q}=\frac{\pi_0'}{\pi_0}\cdot\frac{\prod_{i=0}^{q-1}\lambda'_i}{\prod_{i=0}^{q-1}\lambda_i}.$$
Thus, $\pi'_q/\pi_q$ \textcolor{black}{is} nondecreasing in \(q\) for $q\leq q_0$ and $\pi'_q\geq\pi_q=0$ for all $q>q_0$. So \(\pi'_q-\pi_q\) has a single crossing of $0$, except for the trivial case when $\pi'_q=\pi_q$ for all $q$. Let $m_*\equiv \min\{q:\pi_q'>\pi_q\}$. By \textcolor{black}{the definition} of total variation distance, we have
\[
\|\boldsymbol{\pi}'-\boldsymbol{\pi}\|_{\mathrm{TV}}
=
\sum_{q=m_*}^{\infty}
\bigl(\pi_q'-\pi_q\bigr)\leq
C_{\mathrm{tail}}
\sum_{q=0}^{\infty}\pi_q
\bigl(\lambda_q'-\lambda_q\bigr),
\]
where the last inequality follows from Proposition~\ref{prop:stationary-sensitivity} by taking \(\varphi(q)=\ind{q\geq m_*}\).
\end{proof}
Propositions~\ref{cor:monotonicity} and~\ref{cor:absolute-sensitivity} follow directly from Proposition~\ref{prop:stationary-sensitivity}. By definition in Section~\ref{sec:queueing properties}, we have
$$R(\boldsymbol{\tau};\boldsymbol{\lambda})=\sum_{q=0}^{\infty}p_{\ell_{\boldsymbol{\tau}}(q)} \lambda_q^{\boldsymbol{\tau}} \pi_q^{\boldsymbol{\tau}}(\boldsymbol{\lambda})=\sum_{q=0}^{\infty}p_{\ell_{\boldsymbol{\tau}}(q)} \mu_q\pi_{q+1}^{\boldsymbol{\tau}}(\boldsymbol{\lambda})=\sum_{q=1}^{\infty}g_{\boldsymbol{\tau}}(q)\pi_q^{\boldsymbol{\tau}}(\boldsymbol{\lambda}),$$
where $g_{\boldsymbol{\tau}}(q)=p_{\ell_{\boldsymbol{\tau}}(q-1)}\mu_{q-1}$ for $q\geq1$. Therefore, choosing $\varphi(0)=0$ and $\varphi(q)=\frac{g_{\boldsymbol{\tau}}(q)}{p_L\bar{\mu}}$ for $q\geq1$ yields Propositions~\ref{cor:monotonicity} and~\ref{cor:absolute-sensitivity}.

\subsection{Proof of the General Sensitivity Result for Stationary Expectations}\label{subsec:general-sensitivity-proof}
We prove Proposition~\ref{prop:stationary-sensitivity}. The proof uses derivatives with respect to one arrival-rate coordinate at a time. We first establish the corresponding derivative bound.

\begin{lemma}\label{lem:coordinate-perturbation}
Fix \(j\geq0\) and all coordinates of a birth-rate vector \(\boldsymbol{\lambda}\) except coordinate \(j\).  Let \(\boldsymbol{\lambda}^{(j,z)}\) denote the vector obtained by replacing coordinate \(j\) with \(\lambda_j=z\). If \(h:\mathbb Z_+\to[0,\infty)\) is nondecreasing and has finite stationary expectation, then
\[
\Phi_h(z)\equiv\sum_{m=0}^{\infty}h(m)\pi_m(\boldsymbol{\lambda}^{(j,z)})
\]
is nondecreasing in \(z\).  If additionally \(0\leq h\leq1\), then
\begin{equation}
0\leq \Phi_h'(z)\leq C_j\pi_j(\boldsymbol{\lambda}^{(j,z)}),
\qquad\text{with}\qquad
C_j\equiv
\frac{1}{\mu_j}\sum_{m=j+1}^{\infty}
\prod_{l=j+1}^{m-1}\frac{\lambda_l}{\mu_l}.
\end{equation}
\end{lemma}

\begin{proof}[{Proof of Lemma~\ref{lem:coordinate-perturbation}.}]
Define
\[
a_0\equiv1,\qquad
a_m\equiv\prod_{l=0}^{m-1}\frac{\lambda_l}{\mu_l},
\quad 1\leq m\leq j,
\]
\[
Z_j^-\equiv\sum_{m=0}^{j}a_m,\qquad
B_j^-\equiv\sum_{m=0}^{j}h(m)a_m,
\qquad\text{and}\qquad
D_j\equiv
\frac{1}{\mu_j}\sum_{m=j+1}^{\infty}
h(m)\prod_{l=j+1}^{m-1}\frac{\lambda_l}{\mu_l}.
\]
The product-form stationary distribution gives
\[
\Phi_h(z)=
\frac{B_j^-+za_jD_j}{Z_j^-+za_jC_j}.
\]
Differentiating with respect to $z$ gives
\[
\Phi_h'(z)
=
\frac{a_j(D_jZ_j^- - B_j^-C_j)}
{(Z_j^-+za_jC_j)^2}.
\]
Because $h(m)$ is nondecreasing, we have
\[
B_j^-\leq h(j)Z_j^-,
\qquad
D_j\geq h(j)C_j,
\]
so \(\Phi_h'(z)\geq0\).  If \(0\leq h\leq1\), then \(D_j\leq C_j\), and hence
\[
\Phi_h'(z)
\leq
\frac{a_jC_jZ_j^-}{(Z_j^-+za_jC_j)^2}
\leq
\frac{a_jC_j}{Z_j^-+za_jC_j}
=C_j\pi_j(\boldsymbol{\lambda}^{(j,z)}).
\]
\end{proof}


For Proposition~\ref{prop:stationary-sensitivity}, define
\begin{equation}\label{eq:ctail-app}
C_{\mathrm{tail}}
\equiv
\max\Biggl\{
\frac{1}{\mu_0(1-\bar r)},
\max_{0\leq j < H}
\Bigl[
\frac{1}{\mu_j}\sum_{m=j+1}^{H}\prod_{l=j+1}^{m-1}\frac{\Lambda}{\mu_l}
+
\frac{1}{\mu_j}\left(\prod_{l=j+1}^{H-1}\frac{\Lambda}{\mu_l}\right)
\frac{\bar r}{1-\bar r}
\Bigr]
\Biggr\}.
\end{equation}
The corresponding revenue sensitivity constant is
$$C_{\mathrm{abs}}\equiv p_L\bar\mu\,C_{\mathrm{tail}}.$$

\begin{proof}[{Proof of Proposition~\ref{prop:stationary-sensitivity}.}]
For a birth-rate vector \(\boldsymbol{\lambda}\), write
\[
\Phi(\boldsymbol{\lambda})\equiv
\sum_{m=0}^{\infty}\varphi(m)\pi_m(\boldsymbol{\lambda}).
\]
By the definition of $C_{\mathrm{tail}}$, we have \(C_j\leq C_{\mathrm{tail}}\) for every \(j\). We apply Lemma~\ref{lem:coordinate-perturbation} to a sequence of intermediate arrival-rate vectors, then pass to the limit using monotone convergence.

For any \(M\geq0\), let \(\boldsymbol{\lambda}^M\) be the vector obtained from \(\boldsymbol{\lambda}\) by replacing coordinates \(0,\ldots,M\) by those of \(\boldsymbol{\lambda}'\). Construct \(\boldsymbol{\lambda}^M\) by updating these coordinates in the order \(M,M-1,\ldots,0\). When coordinate \(q\) is updated, all lower coordinates still have their baseline values in $\boldsymbol{\lambda}$, while higher coordinates may already have increased. Throughout this update, the unnormalized weight of state \(q\) remains at its baseline value, and the normalizing constant is at least its baseline value. Thus, the probability of state \(q\) is at most \(\pi_q(\boldsymbol{\lambda})\). Integrating the derivative bound in Lemma~\ref{lem:coordinate-perturbation} over each coordinate update and summing gives
\[
0\leq
\Phi(\boldsymbol{\lambda}^M)-\Phi(\boldsymbol{\lambda})
\leq
C_{\mathrm{tail}}
\sum_{q=0}^{M}\pi_q(\boldsymbol{\lambda})
\bigl(\lambda_q'-\lambda_q\bigr).
\]
Since \(0\leq\varphi\leq1\) and the chain under \(\boldsymbol{\lambda}'\) is stable, monotone convergence of the normalizing sums and weighted numerators gives \(\Phi(\boldsymbol{\lambda}^M)\to\Phi(\boldsymbol{\lambda}')\).  Letting \(M\to\infty\) proves \eqref{eq:stationary-statistic-sensitivity}.
\end{proof}
\section{Proofs for the Regret Upper Bound in Section~\ref{sec:regret}}
\subsection{Proofs of Propositions~\ref{prop:frequent UCB slacks} and~\ref{prop:tail-ucb-slacks}}
\label{app:frequent-state-ucb-slacks}

Following the decomposition in Section \ref{sec:regret}, we first define
\begin{equation}\label{eq: H(T) definition}
H(T)\equiv
H+\left\lceil
\frac{\log\!\left(T/(1-r)\right)}{\log(1/r)}
\right\rceil,
\qquad T\geq2.
\end{equation}
Then
\[
\sum_{q>H(T)}\pi_q^{\boldsymbol{\tau}}(\boldsymbol{\lambda})
\leq\frac{r^{H(T)+1-H}}{1-r}
\leq\frac1T.
\]
Since $T\geq2$, $L\geq1$, and $\lceil x\rceil\leq x+1$, we also have
\[
H(T)+1\leq C_H\log(TL),
\qquad
C_H\equiv
\frac{H+2}{\log2}
+\frac{\log\!\left(2/(1-r)\right)}{\log2\,\log(1/r)}.
\]

As in the main text, we decompose the regret into contributions from individual state--price pairs $(q,\ell)$. For each cycle \(k\), define the indicator
$
I_{q,\ell}^k
\equiv
\ind{\ell_{\boldsymbol{\tau}_k}(q)=\ell}.
$
We prove Proposition~\ref{prop:frequent UCB slacks} pathwise on the event
$\mathcal G_0\equiv\mathcal G_\lambda\cap\mathcal G_{sc}$.
We split the UCB slacks at the sample-size threshold $C_2\log(TL)$ into a warm-up part and a large-sample part. Define
\begin{align*}
\Gamma_T^{\mathrm{warm}}
&\equiv
\Lambda
\sum_{k={\color{black}2}}^{T}
\sum_{q=0}^{H(T)}
\sum_{\ell=1}^{L}
\bar T_k\pi_q^{\boldsymbol{\tau}_k}(\boldsymbol{\lambda})
I_{q,\ell}^k
\ind{N_{q,\ell}({\color{black}k-1})<C_2\log(TL)},\\
\Gamma_T^{\mathrm{freq}}
&\equiv
2c\sqrt{\log(TL)}
\sum_{k={\color{black}2}}^{T}
\sum_{q=0}^{H(T)}
\sum_{\ell=1}^{L}
\frac{
\bar T_k\pi_q^{\boldsymbol{\tau}_k}(\boldsymbol{\lambda})
I_{q,\ell}^k
\ind{N_{q,\ell}({\color{black}k-1})\geq C_2\log(TL)}
}
{\sqrt{N_{q,\ell}({\color{black}k-1})\vee1}}.
\end{align*}
For state--price pairs with $N_{q,\ell}({\color{black}k-1})\geq C_2\log(TL)$, whose contributions appear in $\Gamma_T^{\mathrm{freq}}$, the event $\mathcal G_\lambda$ controls the UCB slacks. For pairs with $N_{q,\ell}({\color{black}k-1})<C_2\log(TL)$, the UCB slacks are at most $\Lambda$ by the clipping rule and Assumptions~\ref{ass:monotone} and~\ref{ass:prior}. Thus,
\begin{equation*}
\sum_{k={\color{black}2}}^{T}\sum_{q=0}^{H(T)}\sum_{\ell=1}^{L}
\bar T_k\pi_q^{\boldsymbol{\tau}_k}(\boldsymbol{\lambda})I_{q,\ell}^k
\left(
\bar\lambda_q^{(\ell)}({\color{black}k-1})
-
\lambda_q^{(\ell)}
\right)
\leq
\Gamma_T^{\mathrm{warm}}+\Gamma_T^{\mathrm{freq}}.
\end{equation*}

We will bound the two parts separately. Before giving the detailed proof, we introduce auxiliary lemmas connecting the stationary probabilities with the expected number of observations in each cycle. For this purpose, we define
\begin{equation*}
V_{q,\ell}(k)\equiv N_{q,\ell}(k)-N_{q,\ell}(k-1),
\qquad
u_{q,\ell}(k)\equiv \EE[V_{q,\ell}(k)\mid\mathcal F_{k-1}],
\qquad
W_{q,\ell}(k)\equiv \sum_{m=1}^{k}u_{q,\ell}(m).
\end{equation*}
The following two lemmas bound the relevant moments and relate the expected visit counts to the stationary distribution under each policy.

\begin{lemma}\label{lem:visit-geometry}
There exist constants $C_{\mathrm v}<\infty$ and
$\theta_{\mathrm v}>0$, depending only on $r,\mu_0,\bar{\mu},\Lambda$ and $H$, such
that for every state--price pair \((q,\ell)\) with \(q\geq 0\) and every
cycle \(k\), we have
\[
\EE[(V_{q,\ell}(k))^2\mid\mathcal F_{k-1}]
\leq C_{\mathrm v}u_{q,\ell}(k),
\qquad
u_{q,\ell}(k)\le C_{\mathrm v},
\qquad
\EE[e^{\theta_{\mathrm v}V_{q,\ell}(k)}\mid\mathcal F_{k-1}]
\leq C_{\mathrm v}.
\]
\end{lemma}

\begin{lemma}
\label{lem:cycle-level-sample-size-identity}
For every cycle \(k\), state \(q\), and price \(\ell\),
\[
u_{q,\ell}(k)
=
\nu_q^{(\ell)}\,\bar T_k\,\pi_q^{\boldsymbol{\tau}_k}(\boldsymbol{\lambda})
I_{q,\ell}^k,
\]
where $\nu_q^{(\ell)}\equiv\lambda_q^{(\ell)}+\mu_{q-1}\mathbf 1_{\{q\ge1\}}$.
\end{lemma}

\begin{proof}[{Proof of Proposition~\ref{prop:frequent UCB slacks}.}]

For convenience, we first define lower and upper bounds on the total jump rate:
\[
\underline\nu
\equiv\min(\underline{\lambda},\mu_0)>0,
\qquad
\overline\nu\equiv\Lambda+\bar\mu<\infty,
\qquad
\underline\nu\leq\nu_q^{(\ell)}\leq\overline\nu.
\]
Then, by the definition of $\Gamma_T^{\mathrm{freq}}$ and
Lemma~\ref{lem:cycle-level-sample-size-identity}, we have
\[
\Gamma_T^{\mathrm{freq}}
\leq
\frac{2c}{\underline\nu}\sqrt{\log(TL)}
\sum_{\ell=1}^{L}\sum_{q=0}^{H(T)}
\sum_{k={\color{black}2}}^{T}
\frac{u_{q,\ell}(k)}{\sqrt{N_{q,\ell}({\color{black}k-1})\vee1}}
\ind{N_{q,\ell}({\color{black}k-1})\geq C_2\log(TL)}.
\]
For ease of notation, we write $u_k=u_{q,\ell}(k)$,
$W_k=W_{q,\ell}(k)$, and $N_k=N_{q,\ell}(k)$ for any fixed state--price pair $(q,\ell)$.
Note that the event $\mathcal G_{sc}$ guarantees $N_{{\color{black}k-1}}\geq W_{{\color{black}k-1}}/2$ whenever
$W_{{\color{black}k-1}}\geq C_3\log(TL)$. We therefore split the sum at this threshold into an initial part and a large-sample part.
Since $W_k=\sum_{i=1}^{k}u_i$ {\color{black}and $u_k\leq C_{\mathrm v}\leq C_3\log(TL)$ for $T\geq2$ (Lemma~\ref{lem:visit-geometry})}, for the initial part, we have
\[
\sum_{\substack{{\color{black}2}\leq k\leq T:\,W_{{\color{black}k-1}}<C_3\log(TL)}}
\frac{u_k\ind{N_{{\color{black}k-1}}\geq C_2\log(TL)}}{\sqrt{N_{{\color{black}k-1}}\vee1}}
\leq
\frac{C_3\log(TL){\color{black}+C_{\mathrm v}}}{\sqrt{C_2\log(TL)}}
{\color{black}\leq}\frac{{\color{black}2}C_3}{\sqrt{C_2}}\sqrt{\log(TL)}.
\]
For the large-sample part, $W_{{\color{black}k-1}}\geq C_3\log(TL)$, so
$\mathcal G_{sc}$ gives $N_{{\color{black}k-1}}\geq W_{{\color{black}k-1}}/2$. In addition, by Lemma \ref{lem:visit-geometry}, we have that
$$u_k\leq C_v\leq C_3\log (TL)\leq W_{k-1},\quad \text{and}\quad W_k=W_{k-1}+u_k\leq 2W_{k-1}.$$
Using $u_k=W_k-W_{k-1}$, $N_{k-1}\geq W_{k-1}/2$ and $W_k\leq2W_{k-1}$, we obtain 
\[
\frac{u_k}{\sqrt{N_{{\color{black}k-1}}\vee1}}
{\color{black}\leq\frac{\sqrt2u_k}{\sqrt{W_{k-1}}}\leq\frac{2u_k}{\sqrt{W_k}}}
\leq{\color{black}4}\bigl(\sqrt{W_k}-\sqrt{W_{k-1}}\bigr).
\]
Thus, for each pair,
\[
\sum_{k={\color{black}2}}^{T}
\frac{u_k}{\sqrt{N_{{\color{black}k-1}}\vee1}}
\ind{N_{{\color{black}k-1}}\geq C_2\log(TL)}
\leq
\frac{{\color{black}2}C_3}{\sqrt{C_2}}\sqrt{\log(TL)}
+{\color{black}4}\sqrt{W_T}.
\]

Summing over all state--price pairs and applying the
Cauchy--Schwarz inequality, we obtain
\begin{align*}
\Gamma_T^{\mathrm{freq}}
&\leq\frac{2c}{\underline\nu}\sqrt{\log(TL)}
\sum_{\ell=1}^{L}\sum_{q=0}^{H(T)}
\left[\frac{{\color{black}2}C_3}{\sqrt{C_2}}\sqrt{\log(TL)}
+{\color{black}4}\sqrt{W_{q,\ell}(T)}\right]\\
&=\frac{{\color{black}4}cC_3}{\underline\nu\sqrt{C_2}}
L(H(T)+1)\log(TL)+\frac{{\color{black}8c\sqrt{\log(TL)}}}{\underline\nu}
\sum_{\ell=1}^{L}\sum_{q=0}^{H(T)}\sqrt{W_{q,\ell}(T)}\\
&\leq\frac{{\color{black}4}cC_3}{\underline\nu\sqrt{C_2}}
L(H(T)+1)\log(TL)+\frac{{\color{black}8c\sqrt{\log(TL)}}}{\underline\nu}
\sqrt{L(H(T)+1)}
\sqrt{\sum_{\ell=1}^{L}\sum_{q=0}^{H(T)}W_{q,\ell}(T)}\\
&\leq\frac{{\color{black}8c\sqrt{C_H\overline\nu C_1}}}{\underline\nu}
\sqrt{TL}\log(TL)
+\frac{{\color{black}4}cC_3C_H}{\underline\nu\sqrt{C_2}}
L\log^2(TL).
\end{align*}
In the last step, we used
\[
\sum_{\ell=1}^{L}\sum_{q=0}^{H(T)}W_{q,\ell}(T)
\leq\overline\nu C_1T,
\qquad
H(T)+1\leq C_H\log(TL),
\]
with $C_H=\dfrac{H+2}{\log 2}+\dfrac{\log\!\left(2/(1-r)\right)}{\log 2\,\log(1/r)}$.

\paragraph{Warm-Up Part.}
By the definition of $\Gamma_T^{\mathrm{warm}}$ and
Lemma~\ref{lem:cycle-level-sample-size-identity}, we have
\[
\begin{aligned}
\Gamma_T^{\mathrm{warm}}
&=\Lambda
\sum_{\ell=1}^{L}\sum_{q=0}^{H(T)}\sum_{k={\color{black}2}}^{T}
\frac{u_{q,\ell}(k)}{\nu_q^{(\ell)}}
\ind{N_{q,\ell}({\color{black}k-1})<C_2\log(TL)}\\
&\leq\frac{\Lambda}{\underline\nu}
\sum_{\ell=1}^{L}\sum_{q=0}^{H(T)}
\sum_{k={\color{black}2}}^{T}u_{q,\ell}(k)
\ind{N_{q,\ell}({\color{black}k-1})<C_2\log(TL)}.
\end{aligned}
\]
Since $N_k$ is nondecreasing, the indices satisfying
$N_{{\color{black}k-1}}<C_2\log(TL)$ form an initial segment. If this segment is empty,
its contribution is zero. Otherwise, let $m$ be its last index. Then
$N_{{\color{black}m-1}}<C_2\log(TL)$, and
\[
\begin{aligned}
\sum_{k={\color{black}2}}^T u_k\ind{N_{{\color{black}k-1}}<C_2\log(TL)}
&=\sum_{k={\color{black}2}}^{m}u_k
=\sum_{k={\color{black}2}}^{m}(W_k-W_{k-1})
=W_m{\color{black}-W_1\leq W_m}.
\end{aligned}
\]
We next show that
\[
\sum_{k={\color{black}2}}^T u_k\ind{N_{{\color{black}k-1}}<C_2\log(TL)}
\leq{\color{black}2}\max\{C_3,2C_2\}\log(TL).
\]
We bound $W_m{\color{black}=W_{m-1}+u_m}$ by considering the same two regimes as in the
large-sample part. If $W_{{\color{black}m-1}}<C_3\log(TL)$, this already gives the desired
bound. If $W_{{\color{black}m-1}}\geq C_3\log(TL)$, the event $\mathcal G_{sc}$ gives
\[
W_{m-1}\leq2N_{{\color{black}m-1}}<2C_2\log(TL),\quad
W_m\leq\max\{C_3,2C_2\}\log(TL)+C_{\mathrm v}
\leq2\max\{C_3,2C_2\}\log(TL).
\]
Summing this bound over all state--price pairs, we obtain
\begin{align*}
\Gamma_T^{\mathrm{warm}}
&\leq\frac{\textcolor{black}{\Lambda}}{\underline\nu}
\sum_{\ell=1}^{L}\sum_{q=0}^{H(T)}
\sum_{k={\color{black}2}}^{T}u_{q,\ell}(k)
\ind{N_{q,\ell}({\color{black}k-1})<C_2\log(TL)}\\
&\leq\frac{\textcolor{black}{\Lambda}}{\underline\nu}
\sum_{\ell=1}^{L}\sum_{q=0}^{H(T)}
{\color{black}2}\max\{C_3,2C_2\}\log(TL)\\
&=\frac{{\color{black}2}\textcolor{black}{\Lambda}\max\{C_3,2C_2\}}{\underline\nu}
L(H(T)+1)\log(TL)\\
&\leq\frac{{\color{black}2}\textcolor{black}{\Lambda} C_H\max\{C_3,2C_2\}}{\underline\nu}
L\log^2(TL),
\end{align*}
where the last inequality uses $H(T)+1\leq C_H\log(TL)$.

\paragraph{Completing the Proof.}

If $T>L\log^2(TL)$, then $L\log^2(TL)\leq\sqrt{TL}\log(TL)$ gives the desired order. If
$T\leq L\log^2(TL)$, then Assumption~\ref{ass:prior} gives
\[
\sum_{k={\color{black}2}}^{T}\sum_{q=0}^{H(T)}\sum_{\ell=1}^{L}
\bar T_k\pi_q^{\boldsymbol{\tau}_k}(\boldsymbol{\lambda})I_{q,\ell}^k
\left(
\bar\lambda_q^{(\ell)}({\color{black}k-1})-\lambda_q^{(\ell)}
\right)
\leq\textcolor{black}{\Lambda} C_1T
\leq\textcolor{black}{\Lambda} C_1\sqrt{TL}\log(TL).
\]
Since $c>c_0$, both cases are bounded by
$cC_4\sqrt{TL}\log(TL)$ with the following choice of $C_4$:

\begin{equation}\label{eq: C4}
\begin{aligned}
C_4\equiv{\color{black}2}\max\Bigg\{&\frac{\textcolor{black}{\Lambda} C_1}{c_0},\;
\frac{4\sqrt{2C_H\overline\nu C_1}}{\underline\nu}+\frac{C_H}{\underline\nu}
\left(\frac{2C_3}{\sqrt{C_2}}
+\frac{\textcolor{black}{\Lambda}\max\{C_3,2C_2\}}{c_0}\right)\Bigg\}.
\end{aligned}
\end{equation}
Consequently,
\begin{equation*}
\sum_{k={\color{black}2}}^{T}\sum_{q=0}^{H(T)}\sum_{\ell=1}^{L}
\bar T_k\pi_q^{\boldsymbol{\tau}_k}(\boldsymbol{\lambda})I_{q,\ell}^k
\left(
\bar\lambda_q^{(\ell)}({\color{black}k-1})
-
\lambda_q^{(\ell)}
\right)
\leq
cC_4\sqrt{TL}\log(TL),
\end{equation*}
which completes the proof.
\end{proof}

\begin{proof}[{Proof of Proposition~\ref{prop:tail-ucb-slacks}.}]
For $q>H(T)\geq H$, Assumptions~\ref{ass:monotone} and~\ref{ass:prior} imply that, on
$\mathcal G_{UCB}$,
\[
0\leq\bar\lambda_q^{(\ell)}({\color{black}k-1})-\lambda_q^{(\ell)}
\leq\bar\lambda_q^{(\ell)}
\textcolor{black}{\leq\Lambda}.
\]
Using $\bar T_k\leq C_1$ from Lemma~\ref{lem:occupation} and the definition of $H(T)$, we obtain

\begin{equation*}
\sum_{k={\color{black}2}}^{T}\sum_{q>H(T)}
\bar T_k\pi_q^{\boldsymbol{\tau}_k}(\boldsymbol{\lambda})
\left(
\bar\lambda_q^{(\ell_{\boldsymbol{\tau}_k}(q))}({\color{black}k-1})
-\lambda_q^{(\ell_{\boldsymbol{\tau}_k}(q))}
\right)\leq
\textcolor{black}{\Lambda}\sum_{k={\color{black}2}}^{T}\bar T_k
\sum_{q>H(T)}\pi_q^{\boldsymbol{\tau}_k}(\boldsymbol{\lambda})
\leq\textcolor{black}{\Lambda} TC_1\frac1T
=\textcolor{black}{\Lambda} C_1.
\end{equation*}

Thus, Proposition~\ref{prop:tail-ucb-slacks} holds with
$C_5\equiv\textcolor{black}{\Lambda} C_1$.
\end{proof}

\subsection{Proof of Proposition~\ref{prop:good-event-concentration-outline}}
\label{app:concentration}
In this section, we prove the concentration inequalities for the good events, i.e., the UCB slack concentration bound~\eqref{eq:ucb-count-event-prob-outline} and the sample-size concentration bound~\eqref{eq:sample-count-event-prob-outline}. We first introduce an equivalent representation of our arrival rate estimators in Section~\ref{app:estimator-representation}. We then prove~\eqref{eq:ucb-count-event-prob-outline} in Section~\ref{app:arrival-rate-concentration} and~\eqref{eq:sample-count-event-prob-outline} in Section~\ref{app:sample-size-concentration}.
\subsubsection{Equivalent Representation of the Estimators}
\label{app:estimator-representation}
For any state--price pair $(q,\ell)$, we index all visits to this pair in
chronological order. Specifically, for the $j$-th visit to the state--price pair $(q,\ell)$, define
\begin{align*}
Y_{q,\ell,j}
&\equiv\ind{\text{visit \(j\) ends with an upward jump from \(q\) to \(q+1\)}},\\
H_{q,\ell,j}
&\equiv\text{the holding time during visit \(j\)}.
\end{align*}

Under the birth--death model, $Y_{q,\ell,j}$ and $H_{q,\ell,j}$ are independent. Define the local total jump rate and upward-jump probability by
$$
\nu_q^{(\ell)}
\equiv
\lambda_q^{(\ell)}+\mu_{q-1}\ind{q\geq1},
\qquad
\eta_q^{(\ell)}
\equiv
\frac{\lambda_q^{(\ell)}}{\nu_q^{(\ell)}}.
$$
By the properties of continuous-time Markov chains, $Y_{q,\ell,j}$ has a Bernoulli distribution with success probability $\eta_q^{(\ell)}$, and $H_{q,\ell,j}$ has an exponential distribution with rate $\nu_q^{(\ell)}$.
The pooled statistics in Section~\ref{subsec:algorithm-sampling} therefore
can be written as
\[
A_{q,\ell}(k)=\sum_{j=1}^{N_{q,\ell}(k)}Y_{q,\ell,j},
\qquad
D_{q,\ell}(k)=\sum_{j=1}^{N_{q,\ell}(k)}H_{q,\ell,j}.
\]
Consequently, the estimator has the equivalent form
\[
\widehat\lambda_q^{(\ell)}(k)
=
\frac{\displaystyle\sum_{j=1}^{N_{q,\ell}(k)}Y_{q,\ell,j}}
     {\displaystyle\sum_{j=1}^{N_{q,\ell}(k)}H_{q,\ell,j}} \ind{N_{q,\ell}(k)>0}
=
\frac{\displaystyle N_{q,\ell}(k)^{-1}
      \sum_{j=1}^{N_{q,\ell}(k)}Y_{q,\ell,j}}
     {\displaystyle N_{q,\ell}(k)^{-1}
      \sum_{j=1}^{N_{q,\ell}(k)}H_{q,\ell,j}} \ind{N_{q,\ell}(k)>0}.
\]
\subsubsection{UCB Slack Concentration}\label{app:arrival-rate-concentration}
To establish the UCB slack concentration bound~\eqref{eq:ucb-count-event-prob-outline}, we first bound the sample sizes uniformly over state--price pairs with high probability.
\begin{lemma}\label{lem:visit-horizon}
Let
\[
M_T\equiv
\left\lceil
\frac{T\log C_{\mathrm v}+6\log T}
{\theta_{\mathrm v}}
\right\rceil\quad \text{and}\quad
\mathcal G_1\equiv
\left\{
\max_{\ell\leq L,\ q\leq H(T^6)}
N_{q,\ell}(T)\le M_T
\right\}.
\]
Then
\[
\PP(\mathcal G_1^c)
\leq L(H(T^6)+1)T^{-6}.
\]

\end{lemma}
The proof of Lemma~\ref{lem:visit-horizon} is given in Appendix~\ref{app:auxiliary-lemmas}. We now define the auxiliary good event
$$\mathcal G_\lambda^\circ\equiv
\mathcal G_1\cap\mathcal G_2\cap\mathcal G_3,$$
where
\begin{align}
\mathcal G_2&\equiv\left\{
\begin{aligned}
&\left|\frac1n\sum_{j=1}^nY_{q,\ell,j}-\eta_q^{(\ell)}\right|
\leq\kappa\sqrt{\frac{\log(TL)}{n}},\quad
\left|\frac{\nu_q^{(\ell)}}n\sum_{j=1}^nH_{q,\ell,j}-1\right|
\leq\kappa\sqrt{\frac{\log(TL)}{n}},\\[3pt]
&\forall\,q=0,\ldots,H(T^6),\ \ell=1,\ldots,L,\
n\in\ZZ\cap[C_2\log(TL),M_T]
\end{aligned}
\right\}\notag\\[6pt]
\mathcal G_3&\equiv
\bigl\{N_{q,\ell}(T)=0
\ \text{for all }q>H(T^6),\ 1\leq\ell\leq L\bigr\}.\notag
\end{align}
The event $\mathcal G_1$ bounds the number of observations for each state--price pair in the window $0\leq q\leq H(T^6)$ by $M_T$. The event $\mathcal G_2$ controls deviations of the empirical upward-jump frequencies and mean holding times within this window, and $\mathcal G_3$ ensures that no observations are collected at states $q>H(T^6)$. The following lemma bounds the probability that at least one of these events fails.
\begin{lemma}
\label{lmm:ratio}\label{lemma:good-event}\label{lem:ratio}
Let \(T\geq2\) and \(L\geq1\).  Set
\(\kappa=\sqrt{30}\) and \(C_2=120\), and take
\begin{equation}\label{eq: c_0}
c_0=\max\{4\overline\nu\kappa,\,\Lambda\sqrt{C_2}\}.
\end{equation}
There exists a finite constant \(C_6>0\) such that
\[
\PP((\mathcal G_\lambda^\circ)^c)
\leq C_6L(H(T)+1)T^{-4}.
\]
\end{lemma}

To prove Lemma~\ref{lem:ratio}, we apply Lemma~\ref{lem:visit-horizon} to bound $\PP(\mathcal G_1^c)$ and standard concentration inequalities to bound $\PP(\mathcal G_2^c)$. To bound $\PP(\mathcal G_3^c)$, we also need the following occupation-time bound, proved in Appendix~\ref{app:auxiliary-lemmas}.

\begin{lemma}\label{lem:occupation}
Under Assumptions~\ref{ass:monotone} and \ref{ass:stability}, we have
\[
\bar T(\boldsymbol{\tau})\pi_q^{\boldsymbol{\tau}}(\boldsymbol{\lambda})
\leq
C_1 r^{(q-H)_+},
\quad \text{for all } q\geq0, \qquad \text{and}\quad \bar T(\boldsymbol{\tau})\leq C_1.
\]
\end{lemma}

\begin{proof}[{Proof of Lemma~\ref{lemma:good-event}.}]

For $\mathcal G_1$, Lemma~\ref{lem:visit-horizon}, together with $H(T^6)+1\leq 6(H(T)+1)$, gives the required probability bound.

For $\mathcal G_2$, fix a state--price pair $(q,\ell)$ and a deterministic integer $n\geq C_2\log(TL)$. For the Bernoulli observations, Hoeffding's inequality gives
$$\PP\left(\left|\frac1n\sum_{j=1}^nY_{q,\ell,j}-\eta_q^{(\ell)}\right|
>\kappa\sqrt{\frac{\log(TL)}{n}}\right)\leq 2(TL)^{-60}.$$
For the holding times, $\nu_q^{(\ell)}H_{q,\ell,j}$ has an exponential distribution with rate $1$. A Chernoff bound, together with $x-\log(1+x)\geq x^2/3$ and $-x-\log(1-x)\geq x^2/2$ for $0\leq x\leq1/2$, gives
$$\PP\left(\left|\frac{\nu_q^{(\ell)}}n\sum_{j=1}^nH_{q,\ell,j}-1\right|>x\right)\leq 2e^{-nx^2/3},\quad\forall x\in[0,1/2].$$
Taking $x=\kappa\sqrt{\log(TL)/n}$ with $n\geq C_2\log(TL)$ ensures $x\leq1/2$. Hence,
$$\PP\left(\left|\frac{\nu_q^{(\ell)}}n\sum_{j=1}^nH_{q,\ell,j}-1\right|>\kappa\sqrt{\frac{\log(TL)}{n}}\right)\leq 2(TL)^{-10}.$$
A union bound over $0\leq q\leq H(T^6)$, $\ell=1,\ldots,L$, and all integers $C_2\log(TL)\leq n\leq M_T$ gives $\PP(\mathcal G_2^c)\leq4L(1+H(T^6))M_T(TL)^{-10}$.

To bound $\PP(\mathcal G_3^c)$, note that $\sum_{q>H(T^6)}r^{q-H}\leq T^{-6}$ by the definition of $H(T)$. By Lemmas~\ref{lem:occupation} and~\ref{lem:cycle-level-sample-size-identity},
for \(q\geq H\),
$$\sum_{\ell=1}^L\EE N_{q,\ell}(T)
=\sum_{k=1}^T\EE\!\left[
\bar T(\boldsymbol{\tau}_k)\pi_q^{\boldsymbol{\tau}_k}(\boldsymbol{\lambda})
\sum_{\ell=1}^L\nu_q^{(\ell)}I_{q,\ell}^k
\right]
\leq\overline\nu C_1T\,r^{q-H}.$$

The bound has no factor \(L\) because exactly one price is selected at each
state in each cycle. Therefore,
\begin{equation*}
\begin{aligned}
\PP(\mathcal G_3^c)&=\PP\!\left(\exists q>H(T^6),\ 1\leq\ell\leq L:
N_{q,\ell}(T)>0\right)
\\
&\leq\sum_{q>H(T^6)}\sum_{\ell=1}^L\EE N_{q,\ell}(T)\\
&\leq\overline\nu C_1T\sum_{q>H(T^6)}r^{q-H}
\leq\overline\nu C_1T^{-5}.
\end{aligned}
\end{equation*}

Combining these bounds, we obtain
\begin{align*}
\PP((\mathcal G_\lambda^\circ)^c)&
\leq\sum_{i=1}^3\PP(\mathcal G_i^c)\leq L\bigl(H(T^6)+1\bigr)T^{-6}+4L\bigl(H(T^6)+1\bigr)M_T(TL)^{-10}+\overline\nu C_1T^{-5}\\
&\leq C_6L(H(T)+1)T^{-4}.
\end{align*}

For an explicit value of \(C_6\), the definitions of \(H(T)\) and \(M_T\), together with \(\log T\leq T\), give
\[
H(T^6)+1\leq6\bigl(H(T)+1\bigr),
\qquad
M_T\leq\left(1+\frac{\log C_{\mathrm v}+6}{\theta_{\mathrm v}}\right)T.
\]
Thus, for $T\geq2$ and $L\geq1$, we may take
$$
C_6\equiv3+\frac{\log C_{\mathrm v}+6}{\theta_{\mathrm v}}+\overline\nu C_1.$$
This proves the claimed probability bound.
\end{proof}

To complete the proof of~\eqref{eq:ucb-count-event-prob-outline}, it suffices to show that $\mathcal G_\lambda^\circ\subseteq\mathcal G_\lambda\cap\mathcal G_{UCB}$. We first establish
$$\mathcal G_\lambda^\circ\subseteq\mathcal G_\lambda.$$
On \(\mathcal G_\lambda^\circ\), for \(q\leq H(T^6)\), we have
\(N_{q,\ell}(k)\leq N_{q,\ell}(T)\leq M_T\).
For $N_{q,\ell}(k)\geq C_2\log(TL)$, recall that \(\widehat T_{q,\ell}(k)=D_{q,\ell}(k)/N_{q,\ell}(k)\) and \(\eta_q^{(\ell)}=\lambda_q^{(\ell)}/\nu_q^{(\ell)}\). We obtain
\begin{align*}
\left|\widehat\lambda_q^{(\ell)}(k)-\lambda_q^{(\ell)}\right|&=\left|\frac{A_{q,\ell}(k)/N_{q,\ell}(k)}{\widehat T_{q,\ell}(k)}-\lambda_q^{(\ell)}\right|\\
&\quad=\frac{1}{\widehat T_{q,\ell}(k)}
\left|\frac{A_{q,\ell}(k)}{N_{q,\ell}(k)}
-\lambda_q^{(\ell)}\widehat T_{q,\ell}(k)\right|\\
&\quad\leq\frac{1}{\widehat T_{q,\ell}(k)}\left[
\left|\frac{A_{q,\ell}(k)}{N_{q,\ell}(k)}-\eta_q^{(\ell)}\right|
+\lambda_q^{(\ell)}
\left|\widehat T_{q,\ell}(k)-\frac1{\nu_q^{(\ell)}}\right|
\right]\\
&\quad\stackrel{(a)}{\leq} 2\nu_q^{(\ell)}\left[
\left|\frac{A_{q,\ell}(k)}{N_{q,\ell}(k)}-\eta_q^{(\ell)}\right|
+\lambda_q^{(\ell)}
\left|\widehat T_{q,\ell}(k)-\frac1{\nu_q^{(\ell)}}\right|
\right]\\
&\quad\stackrel{(b)}{\leq} 2\nu_q^{(\ell)}\left[
\kappa\sqrt{\frac{\log(TL)}{N_{q,\ell}(k)}}
+\frac{\lambda_q^{(\ell)}\kappa}{\nu_q^{(\ell)}}
\sqrt{\frac{\log(TL)}{N_{q,\ell}(k)}}
\right]\\
&\quad=2\nu_q^{(\ell)}\kappa
\left(1+\frac{\lambda_q^{(\ell)}}{\nu_q^{(\ell)}}\right)
\sqrt{\frac{\log(TL)}{N_{q,\ell}(k)}}\\
&\quad\leq4\nu_q^{(\ell)}\kappa
\sqrt{\frac{\log(TL)}{N_{q,\ell}(k)}}\leq4\overline\nu\kappa
\sqrt{\frac{\log(TL)}{N_{q,\ell}(k)}}\\
&\quad\leq c_0\sqrt{\frac{\log(TL)}{N_{q,\ell}(k)}}.
\end{align*}
Here, $N_{q,\ell}(k)\geq C_2\log(TL)$ ensures $\kappa\sqrt{\log(TL)/N_{q,\ell}(k)}\leq1/2$. On $\mathcal G_\lambda^\circ$, the holding-time concentration bound therefore gives $1/\widehat T_{q,\ell}(k)\leq2\nu_q^{(\ell)}$, proving inequality $(a)$. Inequality $(b)$ follows from the Bernoulli and holding-time concentration bounds on $\mathcal G_\lambda^\circ$, and the last inequality follows from $c_0\geq4\overline\nu\kappa$.

Hence, on \(\mathcal G_\lambda^\circ\), for every state \(q\leq H(T^6)\), every price, and every cycle index \(0\leq k\leq T\) such that \(N_{q,\ell}(k)\geq C_2\log(TL)\),
\begin{equation*}
\bar\lambda_q^{(\ell)}(k)-\lambda_q^{(\ell)}
\leq\widehat\lambda_q^{(\ell)}(k)-\lambda_q^{(\ell)}
+c\sqrt{\frac{\log(TL)}{N_{q,\ell}(k)}}\leq(c_0+c)\sqrt{\frac{\log(TL)}{N_{q,\ell}(k)}}
\leq2c\sqrt{\frac{\log(TL)}{N_{q,\ell}(k)}},
\end{equation*}
since \(c\geq c_0\).  Consequently,
\[
\mathcal G_\lambda^\circ\subseteq\mathcal G_\lambda,
\qquad
\PP(\mathcal G_\lambda^c)\leq C_6L(H(T)+1)T^{-4}.
\]

We next show that $$\mathcal{G}_{\lambda}^\circ\subseteq\mathcal{G}_{UCB}.$$
The clipping bounds dominate the true arrival rates, so it suffices to show that $\widehat\lambda_q^{(\ell)}(k)+b_{q,\ell}(k)\geq\lambda_q^{(\ell)}$. On
\(\mathcal G_\lambda^\circ\), fix any state \(q\geq0\), any price, and any cycle index
\(0\leq k\leq T-1\). If \(N_{q,\ell}(k)<C_2\log(TL)\), then
\[
b_{q,\ell}(k)
=c\sqrt{\frac{\log(TL)}{N_{q,\ell}(k)\vee1}}
\geq\frac{c}{\sqrt{C_2}}
\geq\frac{c_0}{\sqrt{C_2}}
\geq\Lambda\geq\lambda_q^{(\ell)},
\]
where \(C_2\log(TL)\geq1\) by the choice of \(C_2\).
Since \(\widehat\lambda_q^{(\ell)}(k)\geq0\), the raw UCB is already optimistic. For \(N_{q,\ell}(k)\geq C_2\log(TL)\),
the estimation-error bound derived above gives
\[
\lambda_q^{(\ell)}
\leq\widehat\lambda_q^{(\ell)}(k)
+c_0\sqrt{\frac{\log(TL)}{N_{q,\ell}(k)}}
\leq\widehat\lambda_q^{(\ell)}(k)+b_{q,\ell}(k)
=\bar\lambda_q^{(\ell),\mathrm{raw}}(k).
\]
Thus, $\mathcal G_\lambda^\circ\subseteq\mathcal G_{UCB}$. Combining the two event inclusions gives
\[
\begin{aligned}
\mathcal G_\lambda^\circ
&\subseteq\mathcal G_{UCB}\cap\mathcal G_\lambda,\\
\PP\!\left((\mathcal G_{UCB}\cap\mathcal G_\lambda)^c\right)
&\leq C_6L(H(T)+1)T^{-4}.
\end{aligned}
\]
This proves \eqref{eq:ucb-count-event-prob-outline}.

\subsubsection{Sample-Size Concentration}\label{app:sample-size-concentration}

Recall that
\begin{equation*}
\begin{aligned}
\mathcal G_{sc}\equiv
\Big\{
N_{q,\ell}(k)\geq \frac12 W_{q,\ell}(k)
&\quad\text{for all } \ell\leq L,\ 0\leq q\leq H(T),\\
&1\leq k\leq T
\text{ such that } W_{q,\ell}(k)\geq C_3\log(TL)
\Big\},
\end{aligned}
\end{equation*}
where we set
\begin{equation}\label{eq: C_3}
C_3\equiv96C_{\mathrm v}.
\end{equation}
\begin{lemma}[Sample-size concentration]\label{prop:sample-size-concentration}
There is a finite constant \(C_7>0\) such that
\[\PP\!\left(\mathcal G_{sc}^c\right)
\leq C_7 L(H(T)+1)T^{-5}.
\]
\end{lemma}
In Appendix~\ref{app:arrival-rate-concentration}, we use a reward-tape representation and take a union bound over deterministic prefix sample sizes. For sample-size concentration, the distribution of the visit-count increment depends on the history $\mathcal F_{k-1}$. We therefore construct a nonnegative supermartingale and apply Ville's inequality to control deviations over all cycles.
\begin{proof}[{Proof of Lemma~\ref{prop:sample-size-concentration}.}]
Fix a state--price pair $(q,\ell)$ and write \(X_k=V_{q,\ell}(k)\), \(u_k=u_{q,\ell}(k)\), \(N_k=N_{q,\ell}(k)\), and \(W_k=W_{q,\ell}(k)\). Lemma~\ref{lem:visit-geometry} gives
\[
\EE[X_k^2\mid\mathcal F_{k-1}]\le C_{\mathrm v}u_k,\quad\text{and}\quad u_k\leq C_{\mathrm v}.
\]
For \(0<\theta\le1\), using \(e^{-\theta x}\le 1-a_\theta x+a_\theta^2x^2/2\) for integer \(x\ge0\), with \(a_\theta=1-e^{-\theta}\), we have
\[
\EE[e^{-\theta X_k}\mid\mathcal F_{k-1}]
\le
1-a_\theta u_k+\frac{a_\theta^2}{2}C_{\mathrm v}u_k
\le
\exp\!\left\{-a_\theta u_k+\frac{C_{\mathrm v}a_\theta^2}{2}u_k\right\}.
\]
Since \(\theta-a_\theta\leq\theta^2/2\) and \(a_\theta^2\leq\theta^2\), multiplying by \(e^{\theta u_k}\) gives
\[
\EE[e^{-\theta(X_k-u_k)}\mid\mathcal F_{k-1}]
\le \exp\{C_{\mathrm v}\theta^2u_k\}.
\]
Hence
\[
Z_k(\theta)
\equiv
\exp\{-\theta(N_k-W_k)-C_{\mathrm v}\theta^2W_k\}
\]
is a nonnegative supermartingale.  We next apply Ville's inequality to control its maximum. Specifically, for \(x>0\), we define the stopping time
\[
\tau_x\equiv
\inf\{k\le T:W_k\ge x,\ N_k<W_k/2\},
\]
with $\tau_x=\infty$ if the set is empty.
On \(\{\tau_x<\infty\}\), \(N_{\tau_x}-W_{\tau_x}\le -W_{\tau_x}/2\), and therefore
\[
Z_{\tau_x}(\theta)
\ge
\exp\!\left\{
\left(\frac{\theta}{2}-C_{\mathrm v}\theta^2\right)W_{\tau_x}
\right\}.
\]
Take \(\theta=1/(4C_{\mathrm v})\).  Since
\(C_{\mathrm v}\geq1\), this choice lies in
\((0,1]\), and
\[
\frac{\theta}{2}-C_{\mathrm v}\theta^2
=\frac{1}{16C_{\mathrm v}}>0.
\]
Since
\(W_{\tau_x}\ge x\), the crossing event implies
\(Z_{\tau_x}(\theta)\ge e^{x/(16C_{\mathrm v})}\). Therefore, Ville's inequality gives
\[
\PP(\tau_x<\infty)\leq \PP\left(\max_{0\leq k\leq T}Z_k(\theta)\geq \exp\!\left(\frac{x}{16C_{\mathrm v}}\right)\right)
\le e^{-x/(16C_{\mathrm v})}.
\]
The last inequality uses the nonnegativity of the supermartingale and $Z_0(\theta)=1$.
With \(C_3=96C_{\mathrm v}\), setting \(x=C_3\log(TL)\)
bounds the failure probability for one pair by
\[
e^{-C_3\log(TL)/(16C_{\mathrm v})}=(TL)^{-6}.
\]
A union bound over the \(L(H(T)+1)\) state--price pairs therefore gives
\[
\PP(\mathcal G_{sc}^c)
\leq L(H(T)+1)(TL)^{-6}
\leq L(H(T)+1)T^{-5}.
\]
Thus, the claimed bound holds with
$
C_7\equiv1.$
\end{proof}

\section{Hard Instances for the Regret Lower Bound}\label{app:regret-lower-bound}
We consider state-independent demand and a single-server queue with unit service rate. Fix \(L\geq2\) and consider the following price menu:
$$p_\ell=\frac{1}{2}+\frac{\ell}{2L},\quad \ell=1,\ldots,L.$$
We start with a reference instance \(\boldsymbol{\lambda}^0\) in which all prices yield the same revenue rate, \(p_\ell(\boldsymbol{\lambda}^0)_q^{(\ell)}=v_0\). For each price, we construct a perturbed instance by increasing its arrival rate while keeping the other arrival rates unchanged. The revenue rate at the perturbed price increases by \(\varepsilon v_0=O(\sqrt{L/T})\), giving \(L\) candidate demand instances \(\boldsymbol{\lambda}^1,\ldots,\boldsymbol{\lambda}^L\). The learner must distinguish the true instance from the other candidates. We construct this family to satisfy Assumptions~\ref{ass:monotone}--\ref{ass:prior}.

The reference instance \(\boldsymbol{\lambda}^0\) is defined by
\[
(\boldsymbol{\lambda}^0)_q^{(\ell)}
=
\frac{v_0}{p_\ell},
\qquad q\geq0,\quad \ell=1,\ldots,L.
\]
Every price has the same instantaneous expected revenue rate:
\[
p_\ell(\boldsymbol{\lambda}^0)_q^{(\ell)}=v_0.
\]
For each \(i=1,\ldots,L\), define the perturbed instance \(\boldsymbol{\lambda}^i\) by
\[
(\boldsymbol{\lambda}^i)_q^{(\ell)}
=
\begin{cases}
\dfrac{v_0(1+\varepsilon)}{p_i}, & \ell=i,\\[6pt]
\dfrac{v_0}{p_\ell}, & \ell\neq i,
\end{cases}
\qquad q\geq0.
\]
The resulting family of instances is
\[
\mathfrak I_{L,T}\equiv\{\boldsymbol{\lambda}^1,\ldots,\boldsymbol{\lambda}^L\}.
\]
We choose $v_0$ and $\varepsilon$ so that the demands in $\mathfrak I_{L,T}$ satisfy price monotonicity and stability.

Let the minimum relative price spacing be
\[
\eta_p
\equiv
\min_{\ell=2,\ldots,L}
\left(\frac{p_\ell}{p_{\ell-1}}-1\right)=\frac{1}{2L-1}\in(0,1).
\]
For horizon \(T\), set
\[
\varepsilon
\equiv
\min\left(\eta_p,c_0\sqrt{\frac{L}{T}}\right),
\]
where $0<c_0<1$ is a sufficiently small constant to be chosen below. Choose a baseline revenue level \(v_0>0\) small enough that
\[
\bar\lambda\equiv \frac{2v_0}{p_1}<1.
\]
We consider sufficiently large \(T\) so that \(\varepsilon<\eta_p \wedge 1\), e.g., $T>4L^3$. Then every arrival rate in the family is at most \(\bar\lambda\), ensuring uniform stability. \textcolor{black}{Taking $H=0$ and a common known $\bar r\in(\bar\lambda,1)$ verifies Assumption~\ref{ass:prior} for every constructed instance.}
Demand remains nonincreasing in price after the perturbation because, for $i\geq2$,
\[
\frac{v_0}{p_{i-1}}
\geq
\frac{v_0(1+\varepsilon)}{p_i},
\]
which follows from \(\varepsilon\leq p_i/p_{i-1}-1\). 

Under instance
\(\boldsymbol{\lambda}^i\), the static policy that always charges \(p_i\) has revenue rate
\[
R_i^*=v_0(1+\varepsilon).
\]
At any time when price \(p_\ell\neq p_i\) is posted, the instantaneous expected
revenue flow is \(v_0\); when price \(p_i\) is posted, it is
\(v_0(1+\varepsilon)\).  Thus the regret gap per unit calendar time spent away
from the optimal price is
\[
\Delta\equiv v_0\varepsilon=\Omega(\sqrt{L/T}), 
\]
as in the standard construction for the \textcolor{black}{multi-armed bandit lower bound}.
A standard lower-bound argument based on Pinsker's inequality then yields Theorem~\ref{thm:qops-l-lower-bound}. We provide a proof sketch below.

\textbf{Step 1 (KL divergence):} Let $\PP_i$ denote the joint law of the observations and the learner's randomization up to the end of the $T$-th cycle under instance $\lambda_i$. For convenience, define $\lambda_i^0\equiv v_0/p_i$. Because $\PP_i$ differs from $\PP_0$ only when the system uses price $p_i$, the likelihood ratio formula gives
$$KL(\PP_0||\PP_i)=\lambda_i^0(\varepsilon-\log(1+\varepsilon))\EE_0[U_i]\leq \frac{\lambda_i^0}{2}\varepsilon^2\EE_0[U_i],$$
where $U_i=\int_{0}^{\sum_{k=1}^T T_k}\ind{p(t)=p_i}dt$ is the total time spent charging price $p_i$. Since $\sum_{i=1}^{L}U_i=\sum_{k=1}^{T}T_k$ holds under every instance, we have
$$\sum_{i=1}^{L}KL(\PP_0||\PP_i)\leq \frac{\bar{\lambda}}{2}\varepsilon^2 \sum_{k=1}^{T}\EE_0[T_k]\leq c_1\varepsilon^2 \cdot T,$$
where the final inequality follows from the uniform bound on $\EE_0[T_k]$, and $c_1$ is a constant.

\textbf{Step 2 (Pinsker's inequality):} Let $X_i\equiv U_i/\sum_{k=1}^{T}T_k$ be the proportion of time spent charging price $p_i$. Then, by Pinsker's inequality,
\begin{align*}
    \EE_i[X_i]-\EE_0[X_i]=\int_{0}^{1}\bigl[\PP_i(X_i>x)-\PP_0(X_i>x)\bigr]\,dx\leq \|\PP_0-\PP_i\|_{TV}\leq \sqrt{KL(\PP_0||\PP_i)/2}.
\end{align*}
By the Cauchy--Schwarz inequality,
\begin{align*}
    \frac{1}{L}\sum_{i=1}^{L}\EE_i[X_i]
    &\leq \frac{1}{L}+\frac{1}{L}\sum_{i=1}^{L}\sqrt{KL(\PP_0||\PP_i)/2}\\
    &\leq \frac{1}{L}+\sqrt{\frac{1}{2L}\sum_{i=1}^{L}KL(\PP_0||\PP_i)}\\
    &\leq \frac{1}{L}+\sqrt{\frac{c_1\varepsilon^2 T}{2L}}<\frac{1}{2}+\frac{1}{8}=\frac{5}{8},
\end{align*}
provided that $0<c_0<1/\sqrt{32c_1}$ in the definition of $\varepsilon$.

\textbf{Step 3 (Converting to regret):} Recall that $\bar{\lambda}$ is a uniform upper bound on the arrival rates. Each cycle length $T_k$ is at least as long as the idle time in state $0$, which stochastically dominates an exponential random variable with rate $\bar{\lambda}$, uniformly over all policies. Thus, for $T\geq 4L^3\geq 32$, standard concentration inequalities imply that
$$\PP_i(\sum_{k=1}^{T}T_k>\frac{T}{2\bar{\lambda}})>\frac{7}{8}.$$
Therefore,
$$\EE_i[\sum_{k=1}^{T}T_k - U_i]=\EE_i\left[\left(\sum_{k=1}^{T}T_k\right)\cdot(1-X_i)\right]\geq \frac{T}{2\bar{\lambda}}(\frac{7}{8}-\EE_i[X_i]).$$
Under instance $i$, the optimal price is $p_i$, and charging any other price incurs a revenue loss at rate $\Delta$. Hence,
\begin{align*}
    \frac{1}{L}\sum_{i=1}^{L}\Reg_i(T)=\frac{1}{L}\sum_{i=1}^{L}\Delta \EE_i\left[\sum_{k=1}^{T}T_k-U_i\right]\geq v_0\varepsilon\frac{T}{2\bar{\lambda}}(\frac{7}{8}-\frac{1}{L}\sum_{i=1}^{L}\EE_i[X_i])\geq v_0\varepsilon\cdot \frac{T}{8\bar{\lambda}}\geq \Omega(\sqrt{TL}),
\end{align*}
for sufficiently large $T$. This lower bound on the average regret implies the minimax regret lower bound, completing the proof. \hfill$\Box$

\section{Proofs of Auxiliary Technical Lemmas}\label{app:auxiliary-lemmas}
We first prove the regenerative regret representation in Lemma~\ref{lem:regenerative-regret-decomposition}, then establish the technical lemmas used in the regret analysis.
\begin{proof}[{Proof of Lemma~\ref{lem:regenerative-regret-decomposition}.}] 
Recall that \(\mathcal F_k\) is the history generated by the first \(k\)
completed cycles.  The choice \(\boldsymbol{\tau}_k\) is
\(\mathcal F_{k-1}\)-measurable and \(Q(L_k)=0\).
Conditional on \(\mathcal F_{k-1}\), cycle \(k\) is one regenerative cycle
of the fixed birth--death process under \(\boldsymbol{\tau}_k\), started from state \(0\).
The renewal-reward theorem therefore gives
\[
\EE[R_k\mid\mathcal F_{k-1}]
=
R(\boldsymbol{\tau}_k;\boldsymbol{\lambda})\bar T(\boldsymbol{\tau}_k),
\qquad
\EE[T_k\mid\mathcal F_{k-1}]
=
\bar T(\boldsymbol{\tau}_k),
\]
where \(R_k\) is the revenue collected during
cycle \(k\).  Since \(R(\boldsymbol{\tau}^*;\boldsymbol{\lambda})\) and \(R(\boldsymbol{\tau}_k;\boldsymbol{\lambda})\) are also
\(\mathcal F_{k-1}\)-measurable,
\[
\EE\!\left[
R(\boldsymbol{\tau}^*;\boldsymbol{\lambda})T_k-R_k
\mid\mathcal F_{k-1}
\right]
=
\bar T(\boldsymbol{\tau}_k)
\left(
R(\boldsymbol{\tau}^*;\boldsymbol{\lambda})-R(\boldsymbol{\tau}_k;\boldsymbol{\lambda})
\right).
\]
Taking expectations and summing over \(k=1,\ldots,T\) completes the proof.
\end{proof}

\begin{proof}[{Proof of Lemma~\ref{lem:visit-geometry}.}]
Fix \((q,\ell)\) and condition on \(\mathcal F_{k-1}\). If the selected threshold vector does not charge \(p_\ell\) at state \(q\), then \(V_{q,\ell}(k)=0\), and the claim follows immediately. It therefore suffices to consider the case in which price $p_\ell$ is charged at state $q$.

First consider \(q=0\).  A cycle begins at state \(0\) and stops at the next return to state \(0\).  Hence \(V_{0,\ell}(k)\in\{0,1\}\), so
\[
\EE[V_{0,\ell}(k)^2\mid\mathcal F_{k-1}]
=
\EE[V_{0,\ell}(k)\mid\mathcal F_{k-1}]
=u_{0,\ell}(k),
\qquad
\EE[e^{\theta V_{0,\ell}(k)}\mid\mathcal F_{k-1}]\le e^\theta .
\]
Now consider $q\geq1$. The variable $V_{q,\ell}(k)$ counts visits to state $q$ during a regenerative cycle. \textcolor{black}{Conditional on the system reaching $q$, i.e., $V_{q,\ell}\geq1$,} $V_{q,\ell}$ follows a geometric distribution, and we denote the success probability of this geometric distribution by $p_q$. We bound it using another geometric random variable uniformly in $q$. With a slight abuse of notation, define
\[
p\equiv
\frac{1-r}{1+r}
\left(\frac{\mu_0}{\Lambda+\bar\mu}\right)^H>0,
\]
and let $G$ have a geometric distribution on $\{1,2,\ldots\}$ with success probability $p$. We show that $V_{q,\ell}(k)$ is stochastically dominated by $G$ for every $k$ given that $V_{q,\ell}(k)\geq1$, \textcolor{black}{i.e., the system visits $q$ at least once.}
Let \(Z_q\) be the event that, starting from state \(q\), the birth--death process returns to \(0\) before the next visit to \(q\). We only need to show that
\begin{equation*}
p_q=\PP(Z_q)\ge p,\quad \forall q\geq0.
\end{equation*}
For $q\leq H$, one possible path from $q$ to $0$ is $q$
consecutive downward jumps before any upward jump. The probability of this path is at least $(\mu_0/(\Lambda+\bar\mu))^H$. For $q>H$, the first step is downward with probability at least $1/(1+r)$ under Assumption~\ref{ass:stability} and price monotonicity. We then consider the probability that a process starting from $q-1$ reaches state $H$ before returning to $q$. Let
$T_H$ be the hitting time of $H$ and $T_q$ the first return time to $q$. Consider a comparison birth--death process with a constant birth-to-death rate ratio $r$, and denote its probability measure by $\PP^r(\cdot)$. Then
$$\PP(T_q<T_H|Q(0)=q-1)\leq \PP^r(T_q<T_H|Q(0)=q-1)=\frac{r-{r^{q-H}}}{1-r^{q-H}}\leq r.$$
Thus $\PP(T_H<T_q|Q(0)=q-1)\geq1-r$.  From $H$, the
consecutive-downward path reaches $0$ before returning to $q$ with
probability at least $(\mu_0/(\Lambda+\bar\mu))^H$.  Therefore, for
$q>H$, the probability of returning to $0$ before the next visit to $q$ satisfies
\[
\PP(Z_q)\geq \frac{1}{1+r}(1-r)
\left(\frac{\mu_0}{\Lambda+\bar\mu}\right)^H
=p.
\]
This establishes the desired uniform lower bound. The moments of the geometric distribution are
\[
\EE[G]=\frac{1}{p},
\qquad
\EE[G^2]=\frac{2-p}{p^2},
\qquad
\EE[e^{\theta_{\mathrm v}G}]
=\frac{p e^{\theta_{\mathrm v}}}{1-(1-p)e^{\theta_{\mathrm v}}}.
\]
Thus, $u_{q,\ell}=\PP(V_{q,\ell}\geq 1)\cdot 1/p_q$, and
$$\EE[(V_{q,\ell})^2]=\EE[(V_{q,\ell})^2|V_{q,\ell}\geq1]\PP(V_{q,\ell}\geq1)=\PP(V_{q,\ell}\geq 1)\frac{2-p_q}{p_q^2}\leq \frac{2}{p} u_{q,\ell}.$$
\textcolor{black}{The moment-generating functions can be bounded similarly.}
Thus, by taking
\[
\theta_{\mathrm v}\equiv-\log(1-p/2)>0,
\qquad
C_{\mathrm v}\equiv\frac{2}{p^2},
\]
we obtain the claimed bounds.
\end{proof}

\begin{proof}[{Proof of Lemma~\ref{lem:cycle-level-sample-size-identity}.}]
Conditional on \(\mathcal F_{k-1}\), the \(k\)-th cycle is distributed as one
regenerative cycle under \(\boldsymbol{\tau}_k\), started from state \(0\).  Each
visit to \((q,\ell)\) contributes one departure from that pair, whose
instantaneous rate is
\[
\nu_q^{(\ell)}
\ind{Q(t)=q,\ \ell_{\boldsymbol{\tau}_k}(q)=\ell}.
\]
Applying the renewal-reward theorem to this reward rate proves the identity.
\end{proof}

\begin{proof}[{Proof of Lemma~\ref{lem:visit-horizon}.}]
For any \((q,\ell)\), we have
\[
N_{q,\ell}(T)=\sum_{k=1}^{T}V_{q,\ell}(k).
\]
Applying Lemma~\ref{lem:visit-geometry} successively for $k=1,\ldots,T$ gives
\[
\EE\left[e^{\theta_{\mathrm v}N_{q,\ell}(T)}\right]
\le C_{\mathrm v}^T.
\]
Therefore, for the $M_T$ defined above,
\[
\PP\!\left(N_{q,\ell}(T)>M_T\right)
\le
\exp\{T\log C_{\mathrm v}-\theta_{\mathrm v}M_T\}.
\]
By the definition of $M_T$, the exponent is at most $-6\log T$. Thus the right-hand side is at most $T^{-6}$. A union bound over the $L(H(T^6)+1)$ state--price pairs gives
\[
\PP\!\left(
\max_{\ell\le L,\ q\le H(T^6)}N_{q,\ell}(T)>M_T
\right)
\le L(H(T^6)+1)T^{-6}.
\]
\end{proof}

\begin{proof}[{Proof of Lemma~\ref{lem:occupation}.}]
By the renewal-reward theorem, for any state $q\geq 0$,
\[
\EE_0\!\left[\int_0^{T^{\boldsymbol{\tau}}}\ind{Q(t)=q}\,dt\right]
=
\bar T(\boldsymbol{\tau})\pi_q^{\boldsymbol{\tau}}(\boldsymbol{\lambda}).
\]
During each regenerative cycle, state $0$ is visited only once, with an expected occupation time of $1/\lambda_0^{(\ell_{\boldsymbol{\tau}}(0))}$. The detailed balance equations therefore give
\[
\bar T(\boldsymbol{\tau})\pi_q^{\boldsymbol{\tau}}(\boldsymbol{\lambda})
=
\frac{1}{\lambda_0^{(\ell_{\boldsymbol{\tau}}(0))}}
\frac{\pi_q^{\boldsymbol{\tau}}(\boldsymbol{\lambda})}{\pi_0^{\boldsymbol{\tau}}(\boldsymbol{\lambda})}=\frac{1}{\lambda_0^{(\ell_{\boldsymbol{\tau}}(0))}}\prod_{i=0}^{q-1}\frac{\lambda_i^{(\ell_{\boldsymbol{\tau}}(i))}}{\mu_i}.
\]

Assumption~\ref{ass:stability} implies that
$$\frac{\lambda_i^{(\ell_{\boldsymbol{\tau}}(i))}}{\mu_i}\leq r\ind{i\geq H}+\frac{\Lambda}{\mu_i}\ind{i<H}.$$
Define
\begin{equation}\label{eq: C_1}
    C_1\equiv
\frac{1}{\min_{1\leq\ell\leq L}\lambda_0^{(\ell)}}
\left(
\max_{0\leq q\leq H}
\prod_{i=0}^{q-1}\frac{\Lambda}{\mu_i}
\right)
\left(H+\frac{1}{1-r}\right).
\end{equation}
Then
\[
\bar T(\boldsymbol{\tau})\pi_q^{\boldsymbol{\tau}}(\boldsymbol{\lambda})
\leq
\frac{
\max_{0\leq s\leq H}\prod_{i=0}^{s-1}(\Lambda/\mu_i)
}{\min_{1\leq\ell\leq L}\lambda_0^{(\ell)}}
r^{(q-H)_+}
\leq C_1r^{(q-H)_+}.
\]
Similarly, we obtain
\(\bar T(\boldsymbol{\tau})\leq C_1\).
\end{proof}

\section{Additional Numerical Experiments}
In this section, \textcolor{black}{we present two additional numerical experiments}. Specifically, we first test the QALIF algorithm \textcolor{black}{in the three-price case} in Section~\ref{subsec:numerics-l-price}. Then, \textcolor{black}{we introduce a heuristic version} of QALIF \textcolor{black}{that does not use tail-prior information} in Section~\ref{subsec:numerics-ablation}.
\subsection{Multi-Price Threshold Pricing}\label{subsec:numerics-l-price}

We next consider a two-threshold problem with three prices. This experiment enlarges both the state-price arrival surface and the policy class, thereby providing the main comparison between QALIF and methods that learn threshold vectors separately.

\begin{figure}[!htbp]
\centering
\includegraphics[width=\linewidth]{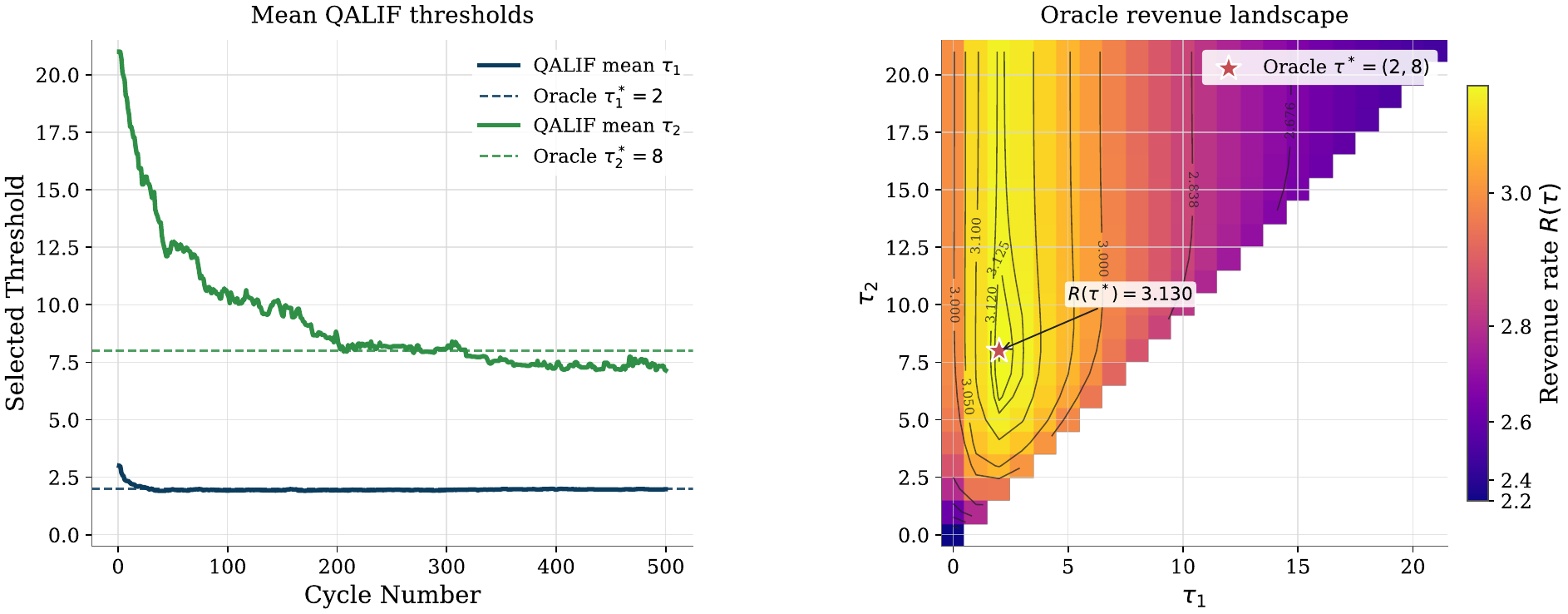}
\caption{Threshold learning and the exact revenue landscape in the three-price experiment.  The left panel reports the mean QALIF threshold coordinates over 100 independent paths; dashed lines mark the oracle vector \((2,8)\).  The right panel gives \(R(\boldsymbol{\tau};\boldsymbol{\lambda})\) over the two-dimensional threshold grid, with warmer colors indicating higher revenue.}
\label{fig:l-price-thresholds}
\end{figure}

\paragraph{\textbf{\textcolor{black}{Experimental Settings.}}}
The demand curve is still given by \eqref{eq:numerical-demand} with sensitivity \(s_c=0.02\), and the price menu is
\[
(p_1,p_2,p_3)=(0.8,1.2,1.8).
\]
The threshold budget is \(K=20\), and the right panel of Figure~\ref{fig:l-price-thresholds} shows the two-dimensional revenue landscape. There are \(253\) feasible vectors satisfying \(\boldsymbol{\tau}\in\mathcal{T}_{L,K}\). From the exact stationary revenues, we obtain the oracle vector \(\boldsymbol{\tau}^*=(2,8)\) and oracle revenue rate \(R^*=3.13\).

\begin{figure}[!htbp]
\centering
\includegraphics[width=\linewidth]{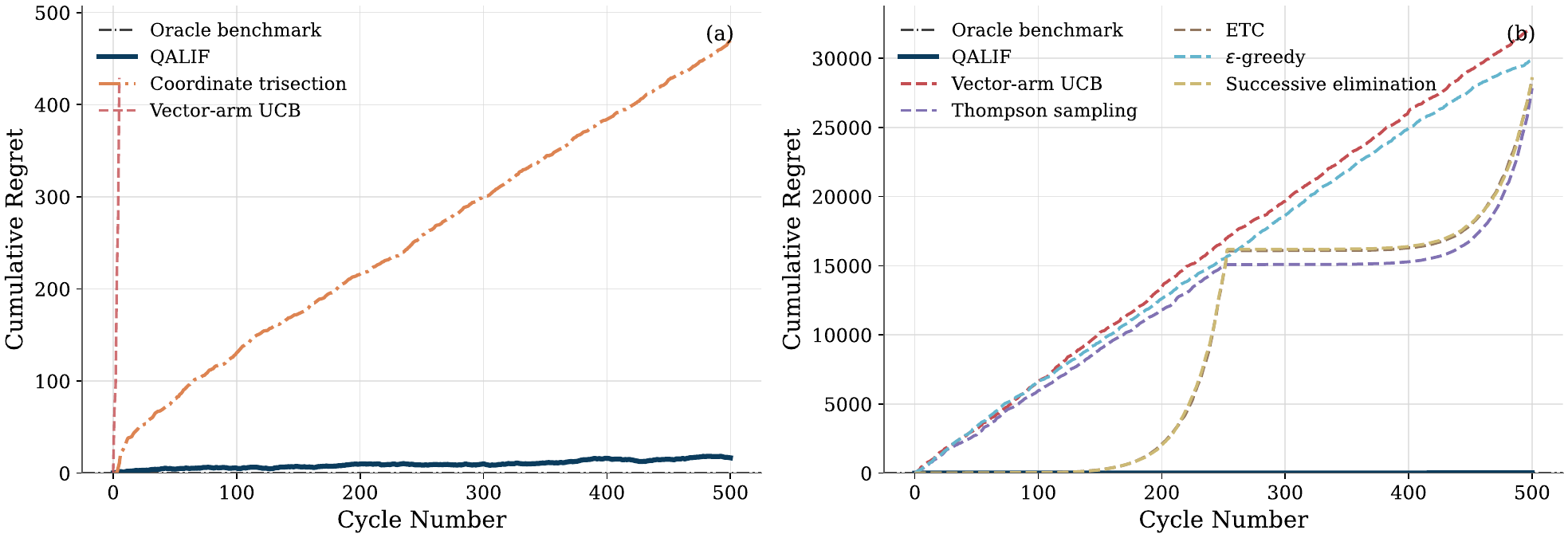}
\caption{Cumulative regret in the three-price experiment with \((p_1,p_2,p_3)=(0.8,1.2,1.8)\), \(K=20\), \(T=500\), and 100 independent sample paths.  Panel (a) compares QALIF with coordinate-wise trisection and the visible initial segment of MAB methods.  Panel (b) displays QALIF and all arm-wise threshold-vector methods on the larger regret scale.}
\label{fig:l-price-regret}
\end{figure}

We implement QALIF with \(c=4\) and compare it with the MAB methods from Section~\ref{subsec:numerics-setup} and with coordinate-wise stochastic trisection. The trisection heuristic alternates between the two threshold coordinates and uses three regenerative cycles per comparison to search for the optimum in each coordinate while holding the other coordinate fixed. We run each algorithm for $T=500$ regenerative cycles and estimate its regret curve using $100$ independent sample paths. Figures~\ref{fig:l-price-thresholds} and~\ref{fig:l-price-regret} present the results.

\paragraph{\textbf{\textcolor{black}{Experimental Results.}}}

Figure~\ref{fig:l-price-thresholds} reports the corresponding QALIF policy trajectories and the exact revenue landscape. From the left panel, we observe that QALIF quickly converges to the optimal thresholds and subsequently fluctuates around them because of exploration.

Figure~\ref{fig:l-price-regret} reports the mean cumulative regret of the different algorithms over \(T=500\) regenerative cycles. Because QALIF and coordinate-wise trisection have \textcolor{black}{much lower regret than} the MAB algorithms, the two panels use different scales. As in Section~\ref{subsec:numerics-learning}, the unstructured MAB methods perform poorly in this setting. \textcolor{black}{The reason is similar: in the three-price case,} there are $253$ candidate threshold vectors but only a budget of $T=500$ cycles. Because of this large number of candidate arms, the MAB methods remain in the exploration phase throughout the $500$ cycles. By contrast, QALIF and the trisection method exploit the full queueing structure and the unimodal structure, respectively, and therefore perform better than the unstructured MAB methods.

\subsection{Relaxing the Tail-Prior Assumption}\label{subsec:numerics-ablation}

\begin{figure}[!b]
\centering
\includegraphics[width=\linewidth]{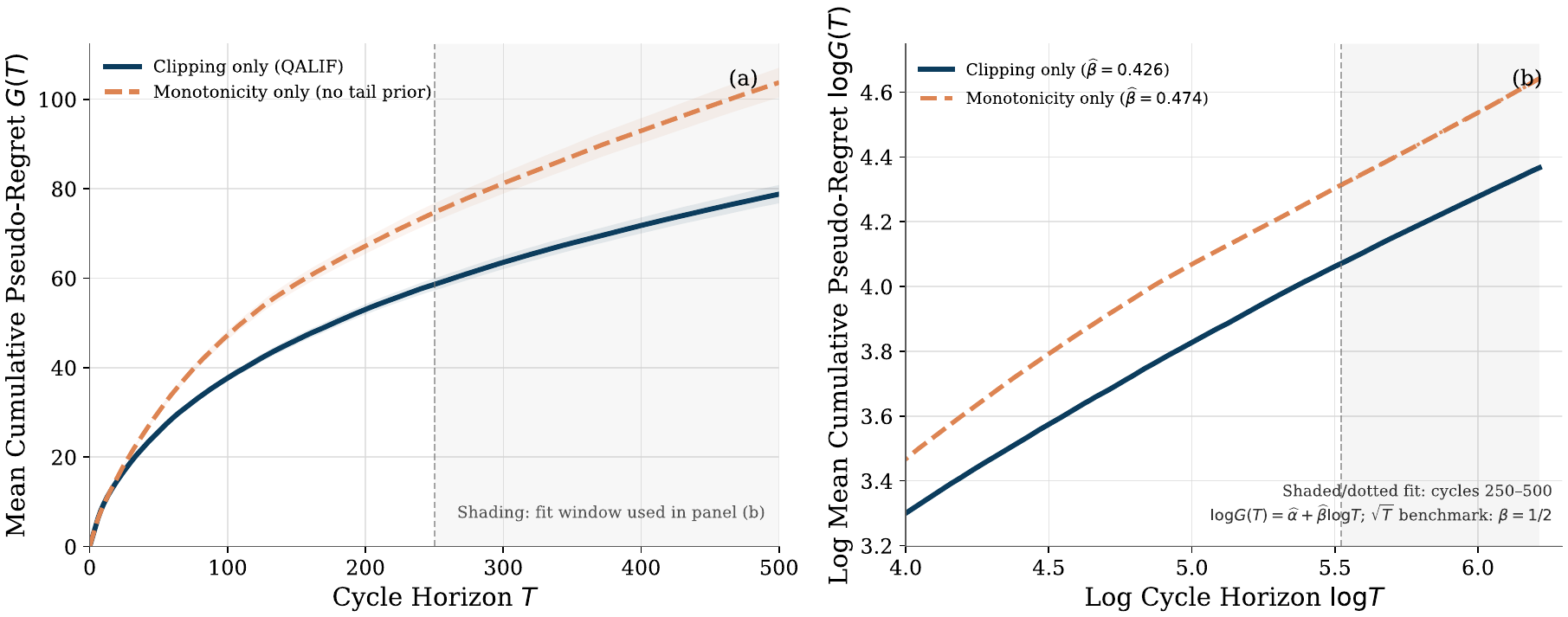}
\caption{Clipping-only QALIF versus the monotonicity-only heuristic over 500 paired sample paths and \(T=500\) cycles.  Panel (a) reports mean cumulative pseudo-regret with 95\% confidence intervals.  Panel (b) gives the log--log trajectories; shading marks the fit window \(t=251,\ldots,500\), and dotted lines give the fitted regressions.  Both methods use \(c=4\).}
\label{fig:l-price-ablation}
\end{figure}

In QALIF, \textcolor{black}{we require the tail-prior information} in Assumption~\ref{ass:prior} for the theoretical analysis. Specifically, this assumption guarantees the stability of the estimated queueing system. In this section, we propose a heuristic variant of QALIF that does not require prior information about the tail. This variant mainly modifies the estimated confidence interval by exploiting the monotonicity of the demand function; all other components remain unchanged. Specifically, we define the monotonically truncated arrival rates in Step~2 as
\begin{equation}\label{eq:monotonicity-only-heuristic}
\bar\lambda_q^{\mathrm{mono},(\ell)}(k)
\equiv
\min_{\substack{0\leq r\leq q\\1\leq m\leq\ell}}
\left\{\bar\lambda_r^{\mathrm{raw},(m)}(k)\right\}\wedge \Lambda.
\end{equation}
The confidence region $\Theta_k$ is then defined using $\bar{\boldsymbol{\lambda}}^{\mathrm{mono}}(k)$ instead of $\bar{\boldsymbol{\lambda}}(k)$.
This monotonically truncated variant does not use the state-dependent cap \(\bar\lambda_q^{(\ell)}\). Its main idea is to exploit monotonicity to better estimate the confidence region.

In Step 3, we only choose thresholds that yield a stable system under the estimated arrival rates, i.e., we choose
$$\boldsymbol{\tau}_{k+1}\in\argmax_{\boldsymbol{\tau}\in\mathcal{T}_{L,K}^\circ(k)}
R\!\left(\boldsymbol{\tau};\bar{\boldsymbol{\lambda}}^{\rm mono}(k)\right),
$$
with
$$\mathcal{T}_{L,K}^\circ(k)\equiv
\left\{
\boldsymbol{\tau}\in\mathcal T_{L,K}:
\text{the system induced by }
\bar{\boldsymbol{\lambda}}^{\mathrm{mono}}(k)
\text{ under }\boldsymbol{\tau}
\text{ is stable}
\right\}.$$
If $\mathcal{T}_{L,K}^\circ(k)$ is empty, we choose a price $p_i\in\mathcal{P}$ at random and use it for the next regenerative cycle. This completes the algorithm.
\paragraph{\textbf{\textcolor{black}{Experimental Settings.}}}
We consider the three-price instance with prices \((0.8,1.0,1.4)\) and the demand function from Section~\ref{subsec:numerics-l-price}:
\[
\lambda_q^{(\ell)}=\frac{4}{(p_\ell+0.02q)^2},
\]
with service rate \(\mu=3\) and \(K=20\). We use the hyperparameter $c=4$ for both methods and evaluate them on $500$ paired sample paths over $T=500$ regenerative cycles, without method-specific tuning. We also present a log--log plot with linear fits to the regret curves over regenerative cycles $251$--$500$ to investigate the regret order of both methods. Figure~\ref{fig:l-price-ablation} presents the results.

\paragraph{\textbf{\textcolor{black}{Experimental Results.}}}
Figure~\ref{fig:l-price-ablation} reports the mean regret trajectories and their log--log transformations. The left panel shows that both methods have sublinear regret and achieve low regret. Prior-clipped QALIF performs better than the monotonicity-only variant, benefiting from the prior information. The right panel shows that both methods have fitted regret exponents slightly below $0.5$, indicating the convergence of both methods.

\section{Implementation of Dinkelbach's Method}
\label{app:computational}
\begingroup
\setlength{\baselineskip}{14pt}
\setlength{\abovedisplayskip}{4pt}
\setlength{\belowdisplayskip}{4pt}
\setlength{\abovedisplayshortskip}{3pt}
\setlength{\belowdisplayshortskip}{3pt}
We next describe how we implement Dinkelbach's method in Section~\ref{subsec:numerics-price-of-information}. First, to make the infinite stationary sums computable, we truncate the state space at $Q$, where $Q\geq\max\{K,H,1\}$ is an integer. Then, for any threshold $\boldsymbol{\tau}$, the truncated objective is
\begin{equation}\label{eq:computational-fractional}
N_Q(\boldsymbol{\tau})=\sum_{q=0}^Qp_{\ell_{\boldsymbol{\tau}}(q)}\widetilde\lambda_q^{\boldsymbol{\tau}} w_q^{\boldsymbol{\tau}},
\qquad D_Q(\boldsymbol{\tau})=\sum_{q=0}^Qw_q^{\boldsymbol{\tau}},\qquad
R_Q(\boldsymbol{\tau})=\frac{N_Q(\boldsymbol{\tau})}{D_Q(\boldsymbol{\tau})},
\end{equation}
where $w_q^{\boldsymbol{\tau}}$ is the unnormalized stationary weight.

Following \citet{Dinkelbach1967}, we define the affine function and its corresponding upper envelope:
\[
f_{\boldsymbol{\tau}}(\gamma)\equiv N_Q(\boldsymbol{\tau})-\gamma D_Q(\boldsymbol{\tau}),\quad F_Q(\gamma)=\max_{\boldsymbol{\tau}\in\mathcal T_{L,K}}f_{\boldsymbol{\tau}}(\gamma).
\]
Then, Dinkelbach's approach can be viewed as Newton's method for solving $F_Q(\gamma)=0$. We outline the procedure below.
\vspace{4pt}
\begin{enumerate}
\setlength{\baselineskip}{14pt}
\setlength{\itemsep}{1pt}
\setlength{\parsep}{0pt}
\setlength{\topsep}{3pt}
    \item [0.] Initialize $\gamma_0=0$ and choose a tolerance $\varepsilon>0$.
    \item [1.] For $j=0,1,2,\ldots$:
        \begin{enumerate}
\setlength{\baselineskip}{14pt}
\setlength{\itemsep}{1pt}
\setlength{\parsep}{0pt}
\setlength{\topsep}{3pt}
            \item [a.] Solve the subproblem $\max_{\boldsymbol{\tau}\in\mathcal{T}_{L,K}}f_{\boldsymbol{\tau}}(\gamma_j)$ exactly and select
            $\boldsymbol{\tau}_j\in\argmax_{\boldsymbol{\tau}\in\mathcal T_{L,K}}f_{\boldsymbol{\tau}}(\gamma_j)$.
            \item [b.] If $F_Q(\gamma_j)\leq\varepsilon$, stop and return
            $\widehat{\boldsymbol{\tau}}_{Q,\varepsilon}=\boldsymbol{\tau}_j$.
            \item [c.] Otherwise, update
            \[
            \gamma_{j+1}=\gamma_j+\frac{F_Q(\gamma_j)}{D_Q(\boldsymbol{\tau}_j)}.
            \]
        \end{enumerate}
\end{enumerate}

To solve the subproblem, note that maximizing $f_{\boldsymbol{\tau}}(\gamma)$ is equivalent to solving the following deterministic dynamic programming problem.
\vspace{4pt}
\begin{itemize}
\setlength{\baselineskip}{14pt}
\setlength{\itemsep}{1pt}
\setlength{\parsep}{0pt}
\setlength{\topsep}{3pt}
    \item \textbf{State:} $(q,m,w)$, where $q$ is the queue state, $m$ is
    the smallest admissible price index, and $w$ is the current unnormalized weight.
    \item \textbf{Action:} choose price $p_\ell$ with $m\leq\ell\leq L$
    at state $q\leq K$. For $q>K$, keep the price selected at state $K$.
    \item \textbf{Transition:} $(q,m,w)\rightarrow(q+1,\ell,w\tilde{\lambda}_q^{(\ell)}/\mu_q)$,
    where $\ell$ is the selected price index.
    \item \textbf{Reward:} $(p_\ell\widetilde\lambda_q^{(\ell)}-\gamma)w$.
    \item \textbf{Termination:} collect the reward at state $Q$ and set
    the continuation value at $Q+1$ to zero.
\end{itemize}

Backward induction gives $F_Q(\gamma)$ exactly and returns a maximizing policy efficiently.

\par\endgroup
\end{document}